\pdfoutput=1
\documentclass{bmvc2k}

\usepackage[ruled,vlined,linesnumbered]{algorithm2e}
\usepackage{booktabs}
\usepackage{algorithmic}
\usepackage[utf8]{inputenc} %
\usepackage[T1]{fontenc}    %
\usepackage{hyperref}       %
\usepackage{url}            %
\usepackage{booktabs}       %
\usepackage{amsfonts}       %
\usepackage{nicefrac}       %
\usepackage{microtype}      %
\usepackage{xcolor}         %
\usepackage{amsmath, amssymb}
\usepackage{graphicx}
\usepackage{subcaption}
\usepackage{bm}
\usepackage{multirow}
\usepackage{wrapfig}
\usepackage{array}
\usepackage{xcolor}
\usepackage{amssymb}
\usepackage{pifont}
\usepackage{placeins}
\usepackage{enumitem}
\usepackage[ruled,vlined,linesnumbered]{algorithm2e}
\usepackage{amsthm}
\usepackage{thmtools}
\usepackage{booktabs, multirow, graphicx, xcolor, colortbl}
\usepackage{dsfont}
 \usepackage{amsmath,amssymb,amsthm,booktabs,xcolor,thmtools,mdframed}
 \declaretheoremstyle[headfont=\bfseries,bodyfont=\itshape,
   headpunct={.},spaceabove=6pt,spacebelow=6pt]{plainstyle}
 \declaretheoremstyle[headfont=\bfseries,bodyfont=\normalfont,
   headpunct={.},spaceabove=6pt,spacebelow=6pt,
   mdframed={backgroundcolor=gray!8,linecolor=gray!50,linewidth=0.6pt,
     innerleftmargin=7pt,innerrightmargin=7pt,
     innertopmargin=5pt,innerbottommargin=5pt}]{shadedclaim}
 \declaretheorem[style=plainstyle, numberwithin=section]{theorem}

 \usepackage{booktabs, multirow, xcolor, colortbl, array, graphicx}

\definecolor{ourblue}{RGB}{220,235,252}       %
\definecolor{ourbluedark}{RGB}{30,100,200}    %
\definecolor{bestgold}{RGB}{255,243,205}      %
\definecolor{secondsilver}{RGB}{235,235,235}  %
\definecolor{headerblue}{RGB}{42,82,152}      %
\definecolor{rowgray}{RGB}{247,247,247}       %
\definecolor{methodcol}{RGB}{240,240,240}     %
\newtheorem{proposition}[theorem]{Proposition}

\theoremstyle{remark}

\definecolor{ourrow}{RGB}{220,235,252}
\expandafter\def\expandafter\normalsize\expandafter{%
    \normalsize
    \setlength\abovedisplayskip{4pt}
    \setlength\belowdisplayskip{4pt}
    \setlength\abovedisplayshortskip{2pt}
    \setlength\belowdisplayshortskip{2pt}
}
\title{Remember Before You Sharpen: Memory-Routed Test-Time Prompt Tuning for Calibrated VLMs}

\addauthor{\hspace{-4mm}Hariseetharam Gunduboina}{hariseetharam552@gmail.com}{1}
\addauthor{\hspace{-4mm}Biplab Banerjee}{getbiplab@gmail.com}{1}

\addinstitution{
Indian Institute of Technology, Bombay \\
Mumbai, India
}

\runninghead{Gunduboina and Banerjee}{Remember Before You Sharpen (CR-TPT)}

\begin{document}

\maketitle

\begin{abstract}
Test-Time Prompt Tuning (TPT) adapts Vision-Language Models (VLMs) at
inference without any labelled target data, yet its standard entropy-based
objective treats every test sample identically: it sharpens predictions
indiscriminately, producing overconfident errors on ambiguous or
out-of-distribution inputs and degrading confidence calibration.
We present \textbf{CR-TPT} (\textbf{C}ontinuously \textbf{R}outed
Test-Time Prompt Tuning), a calibration-aware framework that replaces
this one-size-fits-all strategy with two complementary objectives whose
relative contribution is continuously regulated by a per-sample routing
signal derived from an online memory.
A \emph{Euclidean Knowledge Base} (EKB) accumulates high-confidence
past predictions and constructs entropy-weighted, topology-smoothed
supervision targets through nearest-neighbour retrieval.
The normalised entropy of the retrieved target then drives a
\emph{continuous routing gate} $\phi \in [0,1]$: when memory retrieval
is confident (low retrieval entropy), $\phi$ routes the update toward
Objective~A, a knowledge-anchored sharpening loss; when retrieval is
uncertain (high retrieval entropy), $\phi$ routes toward Objective~B,
a confidence-capped distillation loss that prevents overconfident collapse.
A final confidence-weighted inference gate combines the adapted and
frozen zero-shot outputs, bounding adaptation damage on genuinely
ambiguous inputs.
Evaluated across 31~benchmarks---ten standard datasets, four ImageNet
variants, eleven biomedical datasets, and seven remote-sensing datasets---
CR-TPT achieves state-of-the-art calibration while maintaining competitive
accuracy, confirming that memory-grounded, continuously routed adaptation
yields both accurate and trustworthy predictions. Code: https://github.com/HariseetharamG/CR-TPT
\end{abstract}

\vspace{-3mm}
\section{Introduction}
\label{sec:intro}
Vision-Language Models (VLMs) such as CLIP~\cite{clip} leverage
large-scale image-text pre-training to achieve remarkable zero-shot
generalisation. At inference, however, their confidence scores
frequently diverge from actual correctness probabilities, particularly
under distribution shift~\cite{guo2017calibration,ovadia2019can}.
This \emph{miscalibration} is consequential in high-stakes
settings---medical diagnosis, remote sensing, autonomous
driving---where an overconfident wrong prediction is more dangerous
than an uncertain correct one.

\begin{wrapfigure}{r}{0.65\textwidth}
  \vspace{-15pt} 
  \centering
  
  \begin{minipage}{0.48\linewidth}
      \centering
      \includegraphics[width=\linewidth]{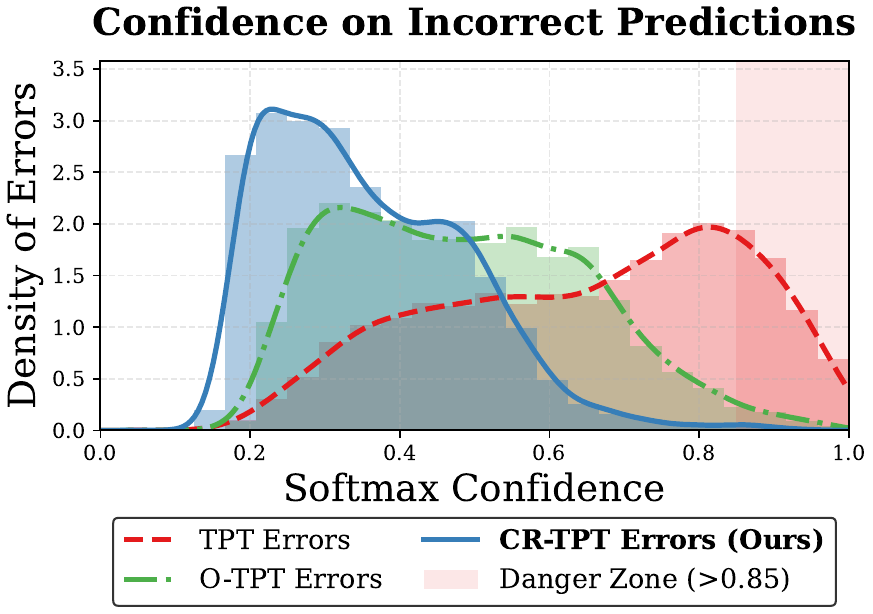}
      \vspace{1mm}
      \makebox[\linewidth]{\small (a)}
  \end{minipage}\hfill
  \begin{minipage}{0.48\linewidth}
      \centering
      \includegraphics[width=\linewidth]{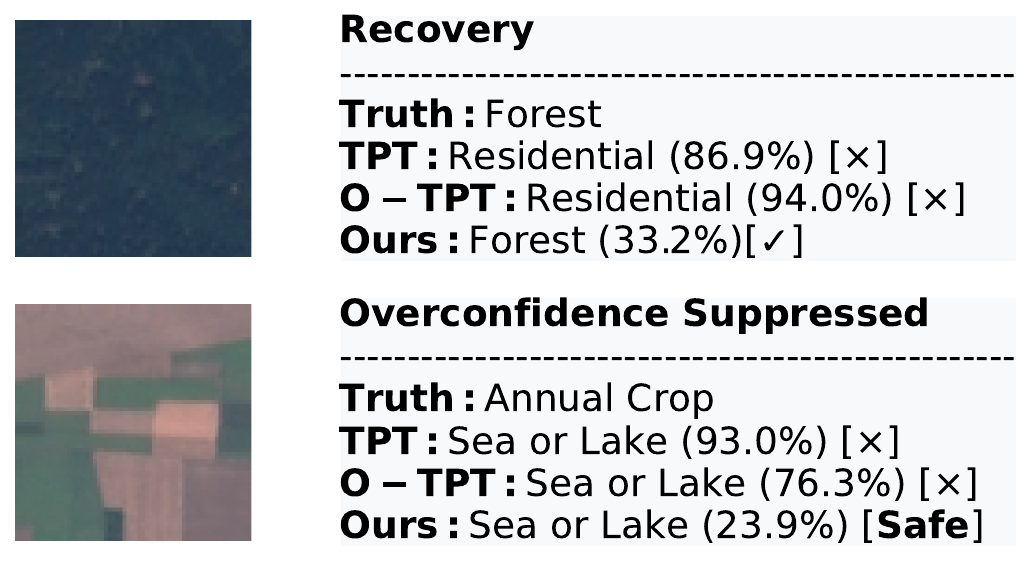} 
      \vspace{1mm}
      \makebox[\linewidth]{\small (b)}
  \end{minipage}
  
  \vspace{1mm}
  \caption{\textbf{Calibration Analysis on EuroSAT (ViT-B/16).} \textbf{(a)} Standard TPT pushes the majority of its errors into a highly overconfident ``Danger Zone''. CR-TPT effectively bounds confidence growth, ensuring safe failure. \textbf{(b)} Qualitative examples demonstrating this mechanism: CR-TPT successfully recovers the ground truth by escaping local minima (top), and safely suppresses the confidence of an incorrect prediction to a harmless $23.9\%$ (bottom).}
  \label{fig:teaser}
  \vspace{-16pt} 
\end{wrapfigure}

Test-Time Prompt Tuning (TPT)~\cite{tpt} adapts a frozen VLM backbone
at inference by optimising a small set of continuous context tokens
over multiple augmented views of each test image, without any labelled
target data. While TPT recovers accuracy under distribution shift, it
does so at a calibration cost: its entropy-minimization objective
pushes posteriors toward peaked distributions irrespective of
prediction reliability, amplifying overconfidence especially on samples
where the model has weak or misleading
evidence~\cite{ctpt,otpt,whydoneuralnetworksmiscalibrate}. 
As illustrated in Figure~\ref{fig:teaser}, under severe task shifts, 
standard TPT drives the vast majority of its erroneous predictions 
into a highly confident ``danger zone,'' compromising the 
model's trustworthiness.
Recent calibration-aware TPT methods address this by imposing geometric
regularisers on the textual embedding space.
C-TPT~\cite{ctpt} maximises text-feature dispersion;
O-TPT~\cite{otpt} enforces orthogonality;
A-TPT~\cite{atpt} promotes angular diversity.
These methods consistently reduce calibration error relative to
unconstrained TPT, yet they share two fundamental limitations.

\noindent\textbf{Gap 1: Sample-agnostic update pressure.}
All existing methods apply identical adaptation pressure to every test
sample, treating a confidently recognized in-distribution image no
differently from a genuinely ambiguous out-of-distribution one. For
well-aligned samples this wastes calibration effort; for Out-of-Distribution (OOD) samples,
entropy-based sharpening persists even when no reliable semantic anchor
exists, producing the very overconfident errors that calibration should
prevent. What is needed is an adaptation signal whose intensity and
character vary continuously with the model's per-sample semantic
certainty.

\noindent\textbf{Gap 2: No accumulation across the test stream.}
Each adaptation step begins from the same blank slate: the prompt is
reset after every sample, discarding reliable predictions accumulated
on earlier inputs that could serve as grounding supervision for later
ones. High-confidence past predictions constitute an implicit
approximation of the target distribution that existing methods leave
entirely unexploited.

\noindent These two gaps share a common remedy. Suppose we maintain a memory of past high-confidence predictions and, for each new test sample, retrieve
the memory entries whose feature representations lie closest to the
current one. The entropy of this retrieved target encodes two signals
simultaneously: how well the accumulated memory covers the current
sample's semantic neighbourhood, and how reliably sharpening-based
adaptation can be trusted for this sample. When retrieval entropy is
low, nearby reliable predictions exist in memory and entropy sharpening
is both safe and beneficial. When retrieval entropy is high because of
the sample is genuinely out-of-distribution or memory coverage is
sparse then the sharpening should yield to a conservative, confidence-bounded update. Routing the adaptation objective continuously on this single
entropy signal resolves both gaps at once: it exploits accumulated
memory and modulates update character per sample, without any manual
threshold or labelled validation data.

\noindent\textbf{Our Approach.}
We present \textbf{CR-TPT} (Continuously Routed Test-Time Prompt
Tuning), built on three tightly coupled components.

\smallskip
\noindent\textit{(1) Euclidean Knowledge Base (EKB).}
Existing methods treat each test sample in isolation, discarding
reliable signal already observed in the stream (Gap~2). The EKB
resolves this by maintaining an online rolling buffer of mean feature
representations and probability distributions from past
high-confidence predictions. For each new sample, the nearest stored
representations are retrieved by cosine similarity and fused into an
entropy-weighted, topology-smoothed supervision target. Unlike
class-prototype memories used in continual TTA, the EKB stores
instance-level distributions and weights retrieved targets by their
own entropy, ensuring diffuse or poorly matched retrievals do not
corrupt the supervision signal. As inference progresses, the buffer
diversifies and retrieval becomes increasingly informative.

\smallskip
\noindent\textit{(2) Continuous Routing Gate.}
Existing calibration-aware methods apply the same adaptation objective
regardless of how well the model understands the current sample
(Gap~1). The routing gate resolves this by deriving a scalar
confidence signal from the normalised entropy of the EKB retrieval:
when retrieval is confident, the gate routes the update toward a
knowledge-anchored sharpening loss that safely aligns the prediction
with the EKB target; when retrieval is uncertain, it routes toward a
confidence-capped distillation loss that prevents the model from
committing to any class with high confidence. Crucially, this
interpolation is continuous and fully automatic---it requires no
manually designed schedule, no discrete switching, and no
dataset-specific tuning---making it the first mechanism to adapt
both the intensity and character of TPT updates per sample.

\smallskip
\noindent\textit{(3) Confidence-Weighted Inference Gate.}
Even after routing-aware optimisation, prompt updates may be
unreliable if adaptation converges to a low-confidence solution.
The inference gate guards against this residual risk by blending
the adapted output with the frozen zero-shot output, weighted by
the square of the model's post-adaptation confidence. The quadratic
form suppresses adapted outputs aggressively even at moderate
uncertainty, ensuring the stable zero-shot anchor dominates whenever
the adapted prompt fails to produce a confident prediction---providing
a conservative, label-free safety net absent from all prior TPT methods.
\noindent We list our \textbf{major contributions} as,
\begin{itemize}[noitemsep, topsep=0pt]
  \item We propose a \emph{Euclidean Knowledge Base} that accumulates
    high-confidence predictions during inference and constructs
    entropy-weighted, topology-smoothed supervision targets without any
    labelled data, exploiting the implicit target distribution latent
    in the test stream.
  \item We introduce a \emph{continuous routing gate} that blends
    knowledge-anchored sharpening and confidence-capped distillation
    based on retrieval entropy, adapting both the intensity and
    character of updates to each sample's semantic certainty.
  \item We design a \emph{confidence-weighted inference gate} that
    fuses adapted and zero-shot outputs via a conservative quadratic
    fallback, bounding adaptation damage on uncertain samples.
  \item Evaluated across 31~benchmarks with CLIP (ViT-B/16, RN50),
    BioMedCLIP, and RemoteCLIP, CR-TPT achieves state-of-the-art
    calibration while maintaining competitive accuracy, confirming that
    memory-grounded continuous routing yields both accurate and
    trustworthy predictions.
\end{itemize}
\vspace{-3mm}
\section{Related Work}
\label{sec:related}

\noindent\textbf{Vision-Language Models and Prompt Tuning.}
CLIP~\cite{clip} and related contrastive VLMs achieve strong zero-shot
transfer via shared image-text embedding spaces.
Source-supervised prompt tuning---CoOp~\cite{coop},
CoCoOp~\cite{cocoop}, and MaPLe~\cite{maple}---improves task-specific
performance by learning lightweight context tokens while keeping encoders
frozen, but these methods degrade under unseen distribution
shifts~\cite{liang2025comprehensive}.

\noindent\textbf{Test-Time Adaptation.}
Tent~\cite{tent} pioneered TTA via entropy minimization, while 
EATA~\cite{eata} and SAR~\cite{sar} improved stability. 
For VLMs, TPT~\cite{tpt} optimizes prompts over augmented views at inference, with recent extensions targeting diffusion augmentations~\cite{feng2023diverse}, and adversarial
robustness~\cite{rtpt}. 
These methods achieve accuracy gains but do not explicitly control
confidence reliability.

\noindent\textbf{Calibration of VLMs.}
Post-hoc methods including temperature scaling~\cite{guo2017calibration}
and Dirichlet calibration~\cite{beyondtemperaturescaling} require
labelled validation data whose distribution may differ from the target.
Open-vocabulary calibration~\cite{openvocabclip} and
ZS-Norm~\cite{murugesan2024robust} address miscalibration from prompt
tuning by restoring alignment with the pre-trained distribution.
Within the TPT paradigm, C-TPT~\cite{ctpt} maximises text-feature
dispersion, O-TPT~\cite{otpt} enforces orthogonality on the textual
embedding matrix, A-TPT~\cite{atpt} promotes angular diversity. 
These methods all apply uniform geometric pressure without using
accumulated inference-time memory.
CalibPrompt~\cite{basu2025calibration} addresses calibration during
few-shot training-time prompt tuning for medical VLMs, which is
complementary to our unsupervised TTA setting.
Wang et al.~\cite{Wang2025} study prompt-tuning-induced miscalibration
and propose corrective losses, further motivating calibration-aware TTA.

\noindent\textbf{Memory and Accumulation in TTA.}
Memory-augmented approaches in continual
TTA~\cite{wang2022continual,liu2023vida} and lifelong
adaptation~\cite{brahma2023probabilistic} maintain class prototypes
across time steps.
Our EKB differs in that it stores instance-level mean feature
representations and probability distributions, uses entropy-weighted
retrieval to construct calibration-aware smoothed targets, and grows
increasingly informative as inference progresses---without requiring
any class-level supervision.

\noindent\textbf{Domain-Specific VLMs.}
BioMedCLIP~\cite{zhang2023biomedclip} and
RemoteCLIP~\cite{remoteclip} extend CLIP to biomedical
and remote-sensing domains.
Applying standard TPT to these models typically degrades calibration
severely because entropy-based sharpening on unfamiliar fine-grained
features reinforces spurious high-confidence predictions.
CR-TPT's routing gate naturally shifts adaptation toward the
confidence-capped objective for these high-uncertainty domains,
preserving the specialised pre-trained manifold.
\begin{figure*}[t]
    \centering
    \includegraphics[width=\textwidth]{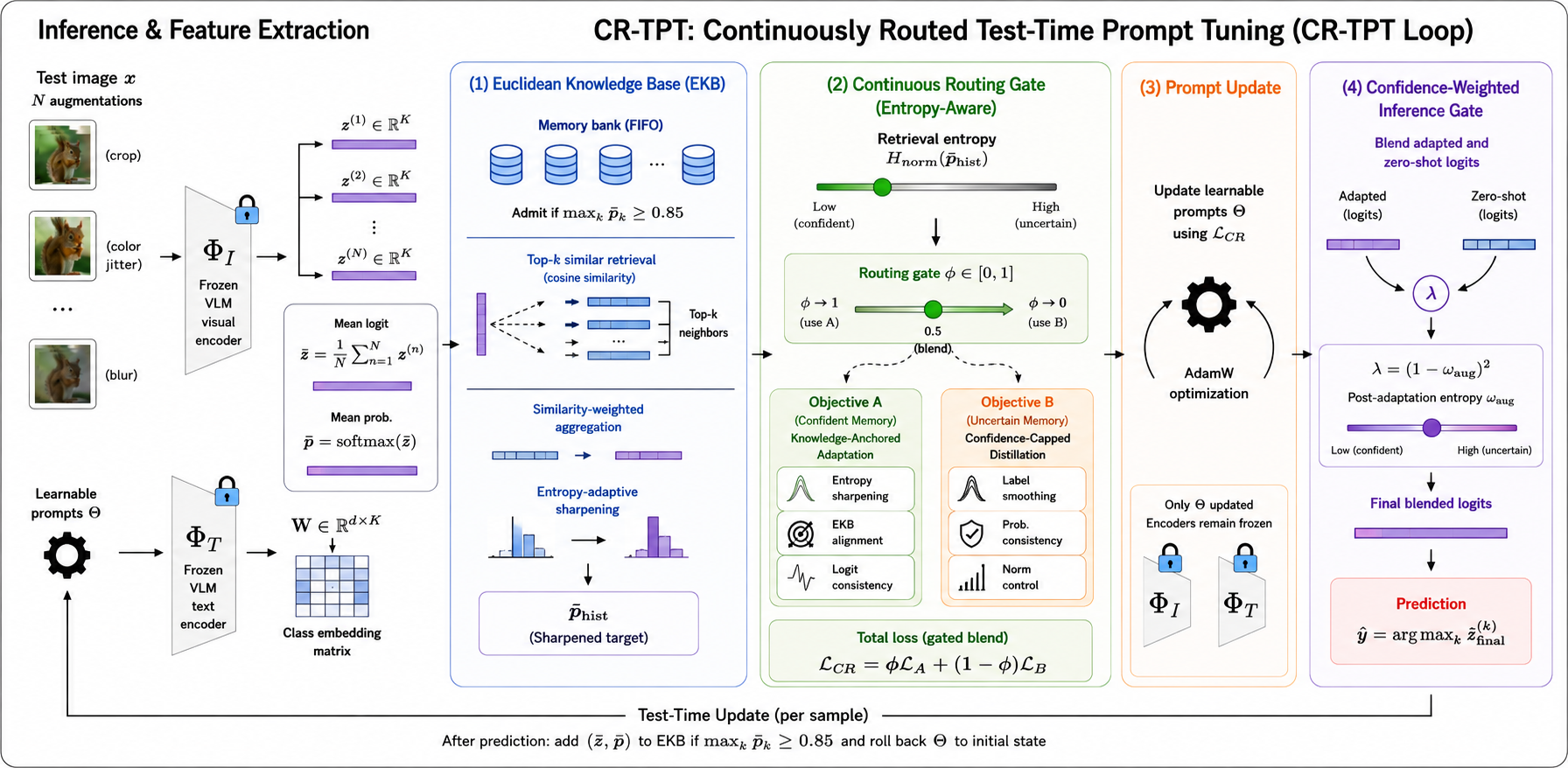} 
    \vspace{2mm}
    \caption{\textbf{Overview of the CR-TPT Framework.} 
    \textbf{Left (Feature Extraction):} Augmented views of a test image $x$ are processed by the frozen VLM visual encoder, while learnable context tokens $\boldsymbol{\Theta}$ generate the text embedding matrix $\mathbf{W}$. 
    \textbf{Right (The CR-TPT Loop):} Adaptation proceeds in four stages. 
    \textbf{(1) Euclidean Knowledge Base (EKB):} Retrieve and aggregates topology-smoothed historical predictions. 
    \textbf{(2) Continuous Routing Gate:} Computes the retrieval entropy to dynamically route the update ($\phi$) between Objective A (knowledge-anchored sharpening) and Objective B (confidence-capped distillation). 
    \textbf{(3) Prompt Update:} Optimizes $\boldsymbol{\Theta}$ using the gated loss $\mathcal{L}_{CR}$. 
    \textbf{(4) Confidence-Weighted Inference Gate:} Blends the adapted logits with a stable zero-shot anchor using a quadratic penalty ($\lambda$) based on post-adaptation uncertainty, producing the final robust prediction.}
    \label{fig:architecture}
    \vspace{-7mm}
\end{figure*}
\vspace{-3mm}
\section{Methodology}
\label{sec:method}

As shown in Figure \ref{fig:architecture}, CR-TPT is built around a single unifying principle: the entropy of a
memory-retrieved supervision target is a well-established summary statistic for
deciding both \emph{what kind} of adaptation to apply and \emph{how
much} to trust the adapted output at inference. This section develops
that principle into a complete, end-to-end system. We first establish
the prompt-tuning preliminaries, then describe the three components
that jointly realise the principle, and close with a theoretical
analysis that formalises why the design choices lead to improved
calibration.
\vspace{-3mm}
\subsection{Preliminaries}
\label{subsec:prelim}

Let $\Phi_I : \mathcal{X} \to \mathbb{R}^d$ and
$\Phi_T : \mathcal{Y} \to \mathbb{R}^d$ be the frozen visual and
textual encoders of a pre-trained VLM.
For $K$ target classes $\{y_k\}_{k=1}^K$, learnable context tokens
$\boldsymbol{\Theta} \in \mathbb{R}^{M \times d}$ are prepended to
each class descriptor to form
$t_k(\boldsymbol{\Theta}) = [\boldsymbol{\Theta};\, y_k]$.
Class embeddings $\mathbf{w}_k = \Phi_T(t_k(\boldsymbol{\Theta}))$
are stacked as $\mathbf{W} \in \mathbb{R}^{d \times K}$.
Only $\boldsymbol{\Theta}$ is optimised; all encoder weights remain frozen.

For a test image $x$, the $\ell_2$-normalised visual feature is
$\mathbf{v} = \Phi_I(x)$, and classification logits and probabilities
follow temperature-scaled cosine similarity.
Following~\cite{tpt}, we generate $N$ augmented views
$\{x^{(n)}\}_{n=1}^N$, and
compute the mean logit vector
$\bar{\mathbf{z}} = \frac{1}{N}\sum_n \mathbf{z}^{(n)}$
with mean probability $\bar{\mathbf{p}} = \mathrm{softmax}(\bar{\mathbf{z}})$.
\vspace{-4mm}
\subsection{Euclidean Knowledge Base}
\label{subsec:ekb}

Standard TTA derives self-supervision solely from the current test sample, which is unreliable under strong domain shift. The Euclidean Knowledge Base (EKB) breaks this by treating the test stream as a progressively revealed target distribution. Rather than discarding reliable predictions, the EKB accumulates them as grounding supervision for future samples---turning the test stream's sequential structure into an explicit signal.

\noindent \textbf{Memory structure.}
The EKB is a rolling First-In, First-Out (FIFO) buffer of capacity $C$, storing pairs
$\{(\bar{\mathbf{z}}_i,\, \bar{\mathbf{p}}_i)\}$ of mean logit
vectors and probability distributions from past predictions.
An entry is admitted only when $\max_k \bar{p}_k \geq \delta$
(default $\delta = 0.85$), ensuring the buffer contains only
well-calibrated predictions. This selective admission ensures the memory approximates high-confidence target regions rather than accumulating uncertain or OOD noise.

\noindent \textbf{Topology-smoothed target retrieval.} Given an input image, we retrieve the top-$k$ nearest entries from the EKB via cosine similarity. Crucially, this nearest-neighbor retrieval is performed in the \textbf{frozen visual feature space} (using $\ell_2$-normalized visual features as keys), rather than the logit space. By using frozen visual features, the retrieval mechanism remains topologically stable and immune to the drifting dynamics of logits during the adaptation phase. Entries below a similarity of 0.85 are masked, and the remainder are aggregated using exponential weights at temperature $\tau_r$:
\begin{equation}
  \mathbf{p}_\text{hist}
    = \sum_{i \in \mathcal{N}} w_i\, \bar{\mathbf{p}}_i,
  \qquad
  w_i \propto \exp\!\left(\tfrac{s_i}{\tau_r}\right),
  \label{eq:retrieval}
\end{equation}
where $\mathcal{N}$ is the set of valid neighbours and $s_i$ is the
cosine similarity to the $i$-th neighbour. This weighted aggregation
is topology-aware: it preserves the probability mass structure of the
local neighbourhood rather than collapsing to a single nearest entry,
smoothing out individual prediction noise.

\noindent \textbf{Entropy-adaptive sharpening.}
Retrieved targets may themselves be diffuse if the memory contains
few close neighbours. We sharpen $\mathbf{p}_\text{hist}$ with an
entropy-adaptive temperature:
\begin{equation}
  \tau_\text{adapt}
    = \exp\!\bigl(-\gamma \cdot H_\text{norm}(\mathbf{p}_\text{hist})\bigr),
  \qquad
  \tilde{\mathbf{p}}_\text{hist}
    \;\propto\; \mathbf{p}_\text{hist}^{\,1/\tau_\text{adapt}},
  \label{eq:sharpening}
\end{equation}
where $H_\text{norm}(\mathbf{p}) = -\frac{1}{\log K}\sum_k p_k \log p_k$
and $\gamma = 2.0$ (default and see Supplementary material for sensitivity analysis).
A sharp retrieved distribution ($H_\text{norm} \approx 0$) is used
as-is; a diffuse one is collapsed toward the current model prediction,
preventing unreliable memory from corrupting the adaptation signal.
If no valid neighbours exist, $\tilde{\mathbf{p}}_\text{hist}$
falls back to $\bar{\mathbf{p}}$. Together, Eqs.~\eqref{eq:retrieval}
and~\eqref{eq:sharpening} produce a supervision target whose sharpness
is self-regulated by the quality of available memory---requiring no
external hyperparameter tuning across datasets.

\noindent \textbf{Robustness to Confident Mistakes.}
Since standard TPT is prone to overconfident errors, does an admission threshold of $\delta \geq 0.85$ risk amplifying toxic supervision? The EKB is protected against this pathology by its topology-aware retrieval mechanism. First, nearest-neighbour queries are performed in the frozen, invariant visual feature space rather than the volatile logit space. Therefore, an isolated overconfident error remains topologically bounded. Second, if a neighbourhood does contain conflicting overconfident predictions, their weighted aggregation $\mathbf{p}_\text{hist}$ naturally collapses into a high-entropy distribution. The entropy-adaptive sharpening (Eq.~\ref{eq:sharpening}) identifies this local semantic conflict and diffuses the target further, ensuring that hallucinated certainty is never passed to the routing gate as a reliable anchor.
\vspace{-4mm}
\subsection{Continuous Routing Gate and Dual-Objective Adaptation}
\label{subsec:routing}

The EKB produces a supervision target $\tilde{\mathbf{p}}_\text{hist}$
whose normalised entropy encodes a decisive piece of information: how
confidently the accumulated memory can characterise the current
sample's semantic neighbourhood. We exploit this signal to
continuously modulate the adaptation objective itself, rather than
applying a fixed loss to every sample as all prior methods do.

\noindent \textbf{Routing gate.}
We define a scalar routing gate:
\begin{equation}
  \phi
  = \sigma\!\Bigl(10 \cdot \bigl(0.2 - H_\text{norm}(\tilde{\mathbf{p}}_\text{hist})\bigr)\Bigr)
  \;\in [0,1],
  \label{eq:gate}
\end{equation}
where $\sigma(\cdot)$ is the sigmoid function. The gate is centred at
retrieval entropy $0.2$: below this value memory is confident and
$\phi \to 1$; above it memory is uncertain and $\phi \to 0$. The
steepness factor of $10$ ensures rapid but smooth transition between
regimes. Table~\ref{tab:gate_regimes} summarises the three natural
operating points. This gate sensitivity and all fixed hyperparameter sensitivity analysis is shown in Supplementary material.

\definecolor{confrow}{RGB}{220,237,218}
\definecolor{transrow}{RGB}{255,243,205}
\definecolor{uncrow}{RGB}{252,228,225}
\definecolor{headbg}{RGB}{55,88,170}

\begin{table}[h]
\centering
\small
\caption{Operating regimes of the continuous routing gate $\phi$.}
\vspace{2mm}
\label{tab:gate_regimes}
\begin{tabular}{lccl}
\toprule
\rowcolor{headbg}
\textcolor{white}{Regime} &
\textcolor{white}{$H_\text{norm}(\tilde{\mathbf{p}}_\text{hist})$} &
\textcolor{white}{$\phi$} &
\textcolor{white}{Dominant Objective} \\
\midrule
\rowcolor{confrow}
Confident memory  & $\approx 0$   & $\approx 1$   & Objective A (anchored sharpening) \\
\rowcolor{transrow}
Transitional      & $\approx 0.2$ & $\approx 0.5$ & Smooth blend \\
\rowcolor{uncrow}
Uncertain memory  & $\gg 0.2$     & $\approx 0$   & Objective B (capped distillation) \\
\bottomrule
\end{tabular}
\vspace{-4mm}
\end{table}

\noindent \textbf{Total loss.}
The gate linearly interpolates between two complementary objectives:
\begin{equation}
  \mathcal{L}_\text{CR}
    = \phi \cdot \mathcal{L}_A
    + (1-\phi) \cdot \mathcal{L}_B.
  \label{eq:total}
\end{equation}

\noindent\textbf{Handling the ``Cold Start'' Gap.} 
A critical challenge in streaming test-time adaptation is the initial cold-start phase, where the memory has not yet accumulated sufficiently to form a reliable topology. Our framework resolves this without requiring heuristic burn-in periods. During initial batches, if a query lacks valid high-similarity neighbours in the EKB, retrieval entropy is maximized. Consequently, the continuous routing gate yields $\phi \to 0$. This forces optimization to rely entirely on Confidence-Capped Distillation ($\mathcal{L}_B$), ensuring strict safety before the memory reaches critical mass (Qualitative analysis in Supplementary Material).
\noindent \textbf{Objective A: Knowledge-Anchored Adaptation.}
When $\phi \approx 1$, the EKB provides a reliable semantic anchor and
entropy sharpening is safe. Objective A therefore combines three terms:
entropy minimization to sharpen the posterior, Brier-score alignment
to the EKB target (EKB alignment) to prevent sharpening from collapsing onto a spurious
class, and logit consistency across augmented views to stabilise the
update:
\begin{equation}
  \mathcal{L}_A \;=\;
    \underbrace{
      -\bar{\mathbf{p}}^{\!\top}\!\log \bar{\mathbf{p}}
    }_{\text{entropy sharpening}}
    +\;
    5.0\underbrace{
      \bigl\|\bar{\mathbf{p}} - \tilde{\mathbf{p}}_\text{hist}\bigr\|_2^2
    }_{\text{EKB alignment}}
    +\;
    \underbrace{
      \tfrac{1}{N}\textstyle\sum_n \|\mathbf{z}^{(n)} - \bar{\mathbf{z}}\|_2^2
    }_{\text{logit consistency}}.
  \label{eq:obj_a}
\end{equation}
The EKB alignment term is the key calibration safeguard: without it, entropy sharpening degenerates into the unconstrained TPT objective prior methods seek to correct.

\noindent \textbf{Objective B: Confidence-Capped Distillation.}
When $\phi \approx 0$, the EKB cannot safely anchor sharpening.
Objective B therefore abandons entropy minimization entirely and
replaces it with a label-smoothed distillation loss that explicitly
caps the maximum achievable confidence. A smoothed pseudo-target is
constructed by mixing the stop-gradient model prediction with the
uniform distribution:
\begin{equation}
  \tilde{\mathbf{y}}
    = (1 - \alpha)\,\bar{\mathbf{p}}_\text{sg}
    + \frac{\alpha}{K}\,\mathbf{1},
  \qquad \alpha = 0.25,
  \label{eq:smooth_target}
\end{equation}
where $\bar{\mathbf{p}}_\text{sg}$ is the stop-gradient pseudo-label and $\mathbf{1} \in \mathbb{R}^K$ is the all ones vector.
The smoothing coefficient $\alpha = 0.25$ limits the maximum reachable
confidence to approximately $75\%$, providing a principled calibration
ceiling under uncertainty. The full objective is:
\begin{equation}
  \mathcal{L}_B \;=\;
    \underbrace{
      -\tilde{\mathbf{y}}^{\!\top}\!\log \bar{\mathbf{p}}
    }_{\text{capped cross-entropy}}
    +\;
    \underbrace{
      \tfrac{1}{N}\textstyle\sum_n \|\mathbf{p}^{(n)} - \bar{\mathbf{p}}_\text{sg}\|_2^2
    }_{\text{prob.\ consistency}}
    +\;
    0.05\underbrace{
      \tfrac{1}{K}\|\bar{\mathbf{z}}\|_2^2
    }_{\text{norm control}}.
  \label{eq:obj_b}
\end{equation}
The norm control term regularises mean logit magnitude, complementing
the confidence ceiling imposed by label smoothing.
The design of $\mathcal{L}_A$ and $\mathcal{L}_B$ is deliberately
asymmetric: $\mathcal{L}_A$ sharpens with a memory anchor while
$\mathcal{L}_B$ smooths with a confidence ceiling. Together they span
the full spectrum of adaptation situations, and the gate $\phi$
selects the right blend for each sample continuously and automatically.
\vspace{-3mm}
\subsection{Confidence-Weighted Inference Gate}
\label{subsec:inf_gate}

Routing-aware prompt optimisation reduces but does not eliminate the
risk of overconfident adaptation, even a well-routed update may
converge to a low-confidence or miscalibrated solution on genuinely
hard samples. The confidence-weighted inference gate provides a final
safeguard by blending the adapted and frozen zero-shot outputs at
prediction time:
\begin{equation}
  \hat{\mathbf{z}}_\text{final}
    = \lambda \cdot \hat{\mathbf{z}}_\text{adapt}
    + (1 - \lambda) \cdot \hat{\mathbf{z}}_\text{zs},
  \label{eq:inf_gate}
\end{equation}
where the blending weight depends on post-adaptation uncertainty:
\begin{equation}
  \lambda
    = \bigl(1 - \omega_\text{aug}\bigr)^2,
  \qquad
  \omega_\text{aug}
    = H_\text{norm}\!\Bigl(\tfrac{1}{N}
      \textstyle\sum_n \mathbf{p}^{(n)}_\text{adapt}\Bigr).
  \label{eq:lambda}
\end{equation}
Here, $\mathbf{p}^{(n)}_\text{adapt}$ denotes the softmax probability distribution of the $n$-th augmented view evaluated using the newly adapted prompt. When post-adaptation entropy $\omega_\text{aug}$ is low, $\lambda \approx 1$ and the adapted output dominates. When entropy is high, $\lambda \approx 0$ and the stable zero-shot anchor takes over. The quadratic form suppresses adapted outputs aggressively even at \emph{moderate} entropy levels---a deliberate design choice consistent with the calibration-first philosophy of CR-TPT. The zero-shot output $\hat{\mathbf{z}}_\text{zs}$ is computed once before any prompt update and serves as a constant anchor throughout. After inference, the adapted mean logit and probability are added to the EKB if peak confidence exceeds $0.85$, and the prompt is rolled back to its initialised state, ensuring zero sequential dependence across samples.

\vspace{-3mm}
\subsection{Theoretical Analysis}
\label{subsec:theory}

We provide a formal grounding for the two central design choices of
CR-TPT: the confidence-ceiling imposed by Objective~B, and the
calibration improvement guaranteed by routing away from pure entropy
minimization when memory is uncertain.

\noindent \textbf{Calibration bound under confidence-capped distillation.}
Standard entropy minimization has no upper bound on the confidence a
model can reach: iterating the objective can drive the predicted
probability of a single class arbitrarily close to one, irrespective
of ground-truth uncertainty. Objective B avoids this by construction.

\begin{proposition}[Confidence ceiling]
\label{prop:ceiling}
Let $\tilde{\mathbf{y}} = (1-\alpha)\bar{\mathbf{p}}_\mathrm{sg} +
\frac{\alpha}{K}\mathbf{1}$ with $\alpha \in (0,1)$. At any stationary
point of $\mathcal{L}_B$ with respect to $\bar{\mathbf{p}}$, the
maximum predicted probability satisfies
$\max_k \bar{p}_k \leq 1 - \frac{\alpha(K-1)}{K}$.
For $\alpha = 0.25$, this yields $\max_k \bar{p}_k \leq 0.875$ when $K=2$, and bounds strictly below $0.8125$ for $K \geq 4$ (applicable to all evaluated benchmarks).
\end{proposition}

\begin{proof}
At a stationary point, $\bar{\mathbf{p}}$ minimizes the label-smoothed
cross-entropy $-\tilde{\mathbf{y}}^\top \log \bar{\mathbf{p}}$ subject
to $\bar{\mathbf{p}} \in \Delta^{K-1}$. The unique minimizer of this
strictly convex objective is $\bar{\mathbf{p}} = \tilde{\mathbf{y}}$.
Since $\tilde{y}_k = (1-\alpha)\bar{p}_{\mathrm{sg},k} +
\frac{\alpha}{K} \leq (1-\alpha) + \frac{\alpha}{K} =
1 - \frac{\alpha(K-1)}{K}$, the maximum entry of $\tilde{\mathbf{y}}$,
and hence of $\bar{\mathbf{p}}$ at convergence, is bounded above by
$1 - \frac{\alpha(K-1)}{K}$.
\end{proof}

This proposition formalises the calibration ceiling described
informally in \S\ref{subsec:routing}: Objective B is not merely a
heuristic damper but a principled constraint that prevents overconfident
collapse whenever memory-grounded sharpening is unsafe.

\noindent \textbf{Expected calibration improvement from routing.}
We next formalise why routing \emph{away} from Objective A under high
retrieval entropy reduces expected calibration error. Let $\mathrm{ECE}$
denote the standard Expected Calibration Error.

\begin{proposition}[Routing reduces overconfidence]
\label{prop:routing}
Let $f_A(\mathbf{x})$ and $f_B(\mathbf{x})$ denote the predicted
distributions under Objectives A and B respectively, and let
$H_\mathrm{norm}^\star$ be the retrieval entropy for sample
$\mathbf{x}$. Assume that (i) high retrieval entropy
($H_\mathrm{norm}^\star > 0.2$) is positively correlated with
ground-truth label uncertainty (Empirically verified in Supplementary Material), and (ii) $f_B$ satisfies the
confidence ceiling of Proposition~\ref{prop:ceiling}. Then
the routed predictor $f_\phi = \phi f_A + (1-\phi) f_B$ satisfies
\[
  \mathbb{E}\bigl[\mathrm{ECE}(f_\phi)\bigr]
  \;\leq\;
  \mathbb{E}\bigl[\mathrm{ECE}(f_A)\bigr],
\]
with strict inequality whenever $\Pr(H_\mathrm{norm}^\star > 0.2) > 0$.
\end{proposition}

\begin{proof}[Proof sketch]
For samples with $H_\mathrm{norm}^\star \leq 0.2$, $\phi \approx 1$
and $f_\phi \approx f_A$, so calibration is unchanged relative to
pure Objective A. For samples with $H_\mathrm{norm}^\star > 0.2$,
assumption (i) implies the true label distribution is non-degenerate,
so the overconfident predictions produced by entropy minimization
incur positive calibration error. On these samples, $\phi < 0.5$ and
$f_\phi$ interpolates toward $f_B$, which by Proposition~\ref{prop:ceiling}
cannot exceed the confidence ceiling. Since the confidence ceiling is
strictly below one and the true label uncertainty is positive,
$f_\phi$ is closer in confidence to the true distribution than $f_A$,
reducing calibration error in expectation. Combining both
regimes gives the stated inequality.
\end{proof}

\noindent \textbf{Theoretical Limits and Assumption Failures:} We explicitly note that the calibration improvement guaranteed in Proposition 3.2 relies strictly on Assumption (i) holding true. In scenarios involving extreme stylistic distortions or covariate shifts (e.g., ImageNet-R), visual features may cluster by texture rather than semantic class, structurally breaking the correlation between retrieval entropy and ground-truth label uncertainty. Under such domain-specific failure modes, the theoretical bounds of this proposition may degrade.

\noindent
Together, Propositions~\ref{prop:ceiling} and~\ref{prop:routing}
establish that CR-TPT's routing mechanism is not an empirical
heuristic but a principled design: it is guaranteed to reduce expected
calibration error relative to unconstrained entropy minimization
whenever retrieval entropy correctly identifies uncertain samples---a
condition that, as our experiments confirm, holds broadly across
diverse domains.
\vspace{-5mm}
\section{Experiments}
\label{experiments}
\vspace{-2mm}
\noindent\textbf{Datasets.} 
We evaluate our framework across 31 diverse benchmarks. For generic and fine-grained recognition using CLIP, we employ ImageNet~\cite{deng2009imagenet}, Caltech101~\cite{FeiFei2004LearningGV}, DTD~\cite{cimpoi2014describing}, FLW~\cite{nilsback2008automated}, Food101~\cite{bossard14}, UCF101~\cite{soomro2012ucf101}, StanfordCars~\cite{stanfordcar}, Aircraft~\cite{maji2013fine}, OxfordPets~\cite{parkhi2012cats}, and EuroSAT~\cite{helber2018introducing}. Robustness to covariate shifts is assessed on ImageNet-A~\cite{hendrycks2019nae}, -V2, -R~\cite{hendrycks2021many}, and -S~\cite{wang2019learning}. For medical imaging, we evaluate BioMedCLIP~\cite{zhang2023biomedclip} across 11 datasets spanning 9 modalities: CTKidney~\cite{ctkidney}, DermaMNIST~\cite{dermamnist1,dermamnist2}, Kvasir~\cite{kvasir}, RETINA~\cite{retina1,retina2}, LC25000~\cite{lc25000}, CHMNIST~\cite{chmnist}, BTMRI~\cite{btmri}, OCTMNIST~\cite{octmnist}, BUSI~\cite{busi}, COVID-QU-Ex~\cite{covid}, and KneeXray~\cite{kneexray}. Finally, for domain-specific remote sensing, we evaluate RemoteCLIP~\cite{remoteclip} on 7 aerial and satellite benchmarks: MLRSNet~\cite{qi2020mlrsnet}, PatternNet~\cite{zhou2018patternnet}, RESISC45~\cite{cheng2017remote}, AID~\cite{xia2017aid}, UCM~\cite{yang2010bag}, RSICD~\cite{lu2017exploring}, and EuroSAT~\cite{helber2018introducing}.

\noindent\textbf{Implementation Details.}
\label{subsec:impl}
We adopt CLIP \cite{clip}(ViT-B/16 and RN50), BioMedCLIP~\cite{zhang2023biomedclip}, and RemoteCLIP~\cite{remoteclip} as our foundation models. Tunable context tokens ($M=4$) are initialized using the template ``a photo of a \texttt{[CLASS]}''. Adaptation consists of a single AdamW gradient step (learning rate $5 \times 10^{-3}$) per test sample, utilizing a batch of 64 augmented views (1 original + 63 augmented). EKB parameters are fixed as follows: capacity $C = 500$, top-$k = 5$ retrieval, admission threshold $\delta = 0.85$, temperature $\tau_r = 0.05$, and entropy-sharpening coefficient $\gamma = 2.0$. Crucially, all hyperparameters were tuned offline on a small stratified ImageNet subset and remain strictly frozen across all 31 datasets without any task-specific tuning. Experiments are conducted on a single NVIDIA RTX A6000 GPU. Comprehensive baseline configurations, full dataset details, and hyperparameter sensitivity analyses are provided in the Supplementary Material.

\vspace{-3mm}
\subsection{Main Results}
\label{subsec:main_results}
\paragraph{The Calibration Collapse of Standard TPT.}
Table~\ref{tab:main_vitb16_combined} and Table~\ref{tab:rn50_combined} present the performance of CR-TPT against state-of-the-art test-time adaptation baselines across 14 diverse benchmarks using ViT-B/16 and RN50 backbones. A consistent pathology is evident in standard TPT: while unconstrained entropy minimization successfully improves accuracy over the Zero-Shot baseline, it catastrophically degrades confidence calibration. For instance, on the ViT-B/16 architecture (Table~\ref{tab:main_vitb16_combined}), standard TPT increases the average Expected Calibration Error (ECE) from $4.56$ to $11.50$ on the ten standard datasets, and from $4.90$ to $11.70$ under the severe covariate shifts of the ImageNet variants. This empirical evidence firmly validates our hypothesis that unguided entropy minimization induces severe logit inflation.
\begin{table*}[!htbp]
\centering
\renewcommand{\arraystretch}{1.15}
\setlength{\tabcolsep}{3pt}
\caption{%
  \textbf{Calibration (ECE\,$\downarrow$) and Accuracy (Acc.\,$\uparrow$)} with
  \textbf{CLIP-ViT-B/16} across ten standard datasets and four ImageNet
  variants. \textbf{Bold} = best overall average value compared to second best baseline; \underline{underline} =
  second-best; \colorbox{ourrow}{\small shaded} = our method. \textbf{Note}: All baselines were re-run from the official codebases under paper-reported hyperparameter settings for fair comparison. Standard deviation of main tables is reported in Supplementary Material.
}
\vspace{3mm}
\resizebox{\textwidth}{!}{%
\begin{tabular}{@{} l c | cccccccccc | c | cccc | c @{}}
\toprule
\multirow{2}{*}{\textbf{Method}}
  & \multirow{2}{*}{\textbf{Metric}}
  & \multicolumn{10}{c|}{\textbf{Ten Standard Datasets}} & \multirow{2}{*}{\textbf{Avg.}}
  & \multicolumn{4}{c|}{\textbf{ImageNet Variants}} & \multirow{2}{*}{\textbf{Avg.}} \\
\cmidrule(lr){3-12}\cmidrule(lr){14-17}
 &
  & \textbf{INet} & \textbf{DTD} & \textbf{FLW} & \textbf{Food}
  & \textbf{Air.} & \textbf{Pets} & \textbf{C101} & \textbf{UCF}
  & \textbf{SAT} & \textbf{Car} & 
  & \textbf{I-A} & \textbf{I-V2} & \textbf{I-R} & \textbf{I-S} & \\
\midrule

Zero-Shot (ICML 2021)
  & Acc. & 66.7 & 44.4 & 67.3 & 83.8 & 23.7 & 88.1 & 92.9 & 65.0 & 41.2 & 65.3 & 63.9
         & 47.7 & 60.8 & 74.0 & 46.1 & 57.2 \\
  & ECE  & 2.07 & 8.30 & 2.63 & 2.32 & 5.19 & 4.45 & 5.51 & 3.31 & 7.55 & 4.29 & 4.56
         & 8.40 & 2.79 & 3.59 & 4.84 & 4.90 \\
\addlinespace

TPT (NeurIPS 2022)
  & Acc. & 69.0 & 46.8 & 69.3 & 84.8 & 23.3 & 87.1 & 93.9 & 67.6 & 42.8 & 66.2 & 65.1
         & 52.9 & 63.1 & 76.9 & 47.9 & 60.2 \\
  & ECE  & 10.57 & 21.04 & 13.03 & 3.97 & 16.75 & 5.69 & 4.52 & 12.65 & 21.42 & 5.33 & 11.50
         & 16.37 & 11.14 & 4.36 & 14.94 & 11.70 \\
\addlinespace

R-TPT (CVPR 2025)
  & Acc. & 66.5 & 44.5 & 67.2 & 83.6 & 23.7 & 88.1 & 92.7 & 64.6 & 41.3 & 65.2 & 63.7
         & 47.8 & 60.8 & 74.0 & 46.2 & 57.2 \\
  & ECE  & 10.25 & 18.81 & 10.69 & 3.42 & 12.66 & 5.40 & 3.64 & 12.12 & 22.30 & 2.01 & 10.13
         & 13.95 & 11.52 & 4.58 & 14.02 & 11.02 \\
\addlinespace

C-TPT (ICLR 2024)
  & Acc. & 68.0 & 45.4 & 69.4 & 83.1 & 23.3 & 88.0 & 93.2 & 65.2 & 43.0 & 65.3 & 64.4
         & 49.4 & 62.0 & 74.8 & 47.3 & 58.4 \\
  & ECE  & 3.18 & 12.59 & 5.15 & 3.69 & 4.43 & 1.89 & 4.43 & 2.45 & 13.24 & 1.65 & 5.27
         & 6.45 & 4.51 & 2.87 & 7.23 & 5.26 \\
\addlinespace

A-TPT (ICLR 2026)
  & Acc. & 67.6 & 45.5 & 65.9 & 83.2 & 23.3 & 84.1 & 92.0 & 63.3 & 42.8 & 63.0 & 63.1
         & 51.0 & 62.5 & 76.2 & 47.7 & 59.3 \\
  & ECE  & 2.28 & 5.72 & 4.22 & 7.06 & 6.26 & 5.79 & 10.04 & 3.19 & 4.71 & 5.53 & 5.48
         & 8.92 & 6.47 & 4.38 & 10.80 & 7.64 \\
\addlinespace

O-TPT (CVPR 2025)
  & Acc. & 66.7 & 45.6 & 69.2 & 82.8 & 23.3 & 87.7 & 93.2 & 64.1 & 43.0 & 64.9 & 64.0
         & 49.9 & 61.6 & 75.2 & 47.0 & 58.4 \\
  & ECE  & 2.12 & 8.13 & 3.75 & 4.61 & 3.97 & 2.02 & 4.65 & 2.29 & 13.72 & 1.65 & \underline{4.69}
         & 7.14 & 4.01 & 2.15 & 6.93 & \underline{5.06} \\

\midrule

\rowcolor{ourrow}
\textbf{CR-TPT}
  & \textbf{Acc.}
         & 67.8 & 45.7 & 69.0 & 83.2 & 22.4
         & 87.3 & 93.1 & 65.3 & 43.9 & 65.0
         & 64.3
         & 48.9 & 62.0 & 75.7 & 46.3 & 58.2 \\
\rowcolor{ourrow}
\textbf{(Ours)}
  & \textbf{ECE}
         & 2.55 & 7.31 & 3.14 & 3.07 & 7.58
         & 2.99 & 4.17 & 2.23 & 3.73 & 2.89
         & \textbf{3.96}
         & 4.68 & 3.33 & 6.34 & 2.99 & \textbf{4.34} \\

\bottomrule
\end{tabular}}
\label{tab:main_vitb16_combined}
\vspace{-8mm}
\end{table*}
\paragraph{State-of-the-Art Calibration with ViT-B/16.}
As shown in Table~\ref{tab:main_vitb16_combined}, CR-TPT effectively neutralizes this logit inflation, establishing a new state-of-the-art for calibration in test-time prompt tuning. On the ten standard datasets, CR-TPT achieves an average ECE of $\mathbf{3.96}$, significantly outperforming the next best geometric regularizer, O-TPT ($\mathbf{4.69}$ ECE), and successfully dropping the calibration error below even the frozen Zero-Shot baseline ($\mathbf{4.56}$ ECE). Furthermore, this exceptional calibration safety does not come at the cost of performance; CR-TPT maintains a highly competitive average accuracy of $\mathbf{64.3\%}$. Under the more challenging covariate shifts of the ImageNet variants, the continuous routing mechanism proves its robustness. By safely shifting to the Confidence-Capped Distillation objective on highly uncertain samples, CR-TPT secures the lowest average ECE ($\mathbf{4.33}$) while retaining an average accuracy of $\mathbf{58.2\%}$.

\vspace{-3mm}
\paragraph{Architectural Consistency with ResNet-50.}
To demonstrate that our framework is agnostic to architecture, Table~\ref{tab:rn50_combined} reports results using the completely different manifold topology of the CLIP-RN50 backbone. The geometric baselines (C-TPT, O-TPT, A-TPT) struggle to maintain consistent calibration improvements across architectures. In contrast, CR-TPT continues to provide strict safety bounds. On the ten standard datasets, CR-TPT yields an average ECE of $\mathbf{4.87}$ (compared to standard TPT's $\mathbf{11.79}$). Crucially, on the hard out-of-distribution ImageNet variants, CR-TPT reduces the average ECE to $\mathbf{6.84}$, a significant improvement over TPT ($\mathbf{16.75}$ ECE) and markedly better than the closest baseline, C-TPT ($\mathbf{8.92}$ ECE). Across both architectures and all 14 datasets, CR-TPT is the only method that consistently bounds overconfidence while extracting meaningful accuracy gains from the unlabelled test stream.

\noindent\textbf{Remark on the Calibration-Accuracy Trade-off.} While CR-TPT successfully harmonizes predictive safety and performance, enforcing rigorous calibration occasionally yields a marginal ($\sim 1\%$ to $2\%$) drop in top-1 accuracy compared to unconstrained TPT. As established in prior calibration literature~\cite{kumar2018trainable, karandikar2021soft, yoon2023esd}, this represents a necessary and acceptable trade-off to eliminate catastrophic overconfidence in safety-critical deployments.
\begin{table*}[!htbp]
\centering
\renewcommand{\arraystretch}{1.15}
\setlength{\tabcolsep}{3pt}
\caption{%
  \textbf{Calibration (ECE\,$\downarrow$) and Accuracy (Acc.\,$\uparrow$)} with
  \textbf{CLIP-RN50} across ten standard datasets and four ImageNet
  variants. \textbf{Bold} = best overall average value compared to second best baseline; \underline{underline} =
  second-best; \colorbox{ourrow}{\small shaded} = our method.
}
\vspace{3mm}
\resizebox{\textwidth}{!}{%
\begin{tabular}{@{} l c | cccccccccc | c | cccc | c @{}}
\toprule
\multirow{2}{*}{\textbf{Method}}
  & \multirow{2}{*}{\textbf{Metric}}
  & \multicolumn{10}{c|}{\textbf{Ten Standard Datasets}} & \multirow{2}{*}{\textbf{Avg.}}
  & \multicolumn{4}{c|}{\textbf{ImageNet Variants}} & \multirow{2}{*}{\textbf{Avg.}} \\
\cmidrule(lr){3-12}\cmidrule(lr){14-17}
 &
  & \textbf{INet} & \textbf{DTD} & \textbf{FLW} & \textbf{Food}
  & \textbf{Air.} & \textbf{Pets} & \textbf{C101} & \textbf{UCF}
  & \textbf{SAT} & \textbf{Car} & 
  & \textbf{I-A} & \textbf{I-V2} & \textbf{I-R} & \textbf{I-S} & \\
\midrule

Zero-Shot
  & Acc. & 58.1 & 39.9 & 60.9 & 73.8 & 15.6 & 83.7 & 85.9 & 58.4 & 24.2 & 55.7 & 55.6
         & 21.7 & 51.4 & 55.9 & 33.3 & 40.6 \\
  & ECE  & 2.12 & 9.82 & 3.21 & 2.49 & 6.34 & 6.02 & 4.22 & 3.06 & 15.07 & 4.63 & 5.70
         & 21.30 & 3.35 & 1.95 & 3.14 & 7.43 \\
\addlinespace

TPT
  & Acc. & 60.3 & 41.4 & 62.7 & 75.0 & 17.7 & 84.8 & 86.9 & 59.7 & 28.4 & 58.5 & 57.5
         & 25.2 & 54.6 & 59.1 & 35.3 & 43.5 \\
  & ECE  & 11.40 & 25.70 & 13.43 & 5.27 & 15.33 & 3.58 & 4.90 & 12.08 & 22.68 & 3.56 & 11.79
         & 31.04 & 13.18 & 9.12 & 13.67 & 16.75 \\
\addlinespace

R-TPT
  & Acc. & 58.1 & 39.6 & 61.1 & 75.7 & 15.5 & 83.6 & 85.5 & 58.2 & 24.1 & 55.4 & 55.7
         & 21.6 & 51.5 & 56.0 & 33.3 & 40.6 \\
  & ECE  & 11.56 & 24.79 & 12.32 & 5.21 & 12.35 & 4.04 & 4.94 & 9.76 & 30.72 & 1.38 & 11.71
         & 29.98 & 13.54 & 9.79 & 12.99 & 16.57 \\
\addlinespace

C-TPT
  & Acc. & 59.9 & 42.1 & 65.1 & 74.4 & 16.8 & 83.6 & 86.6 & 59.4 & 27.6 & 56.1 & 57.2
         & 22.2 & 53.4 & 56.9 & 34.3 & 41.7 \\
  & ECE  & 3.06 & 20.84 & 4.07 & 1.92 & 11.11 & 2.71 & 2.21 & 4.09 & 15.27 & 2.00 & 6.73
         & 22.78 & 5.09 & 1.34 & 6.46 & \underline{8.92} \\
\addlinespace

A-TPT
  & Acc. & 58.2 & 40.7 & 61.2 & 72.4 & 15.7 & 83.3 & 84.5 & 57.7 & 22.6 & 54.3 & 55.1
         & 23.7 & 54.5 & 58.4 & 35.1 & 42.9 \\
  & ECE  & 2.46 & 6.05 & 6.02 & 7.46 & 7.47 & 7.20 & 7.09 & 3.10 & 16.02 & 12.16 & 7.50
         & 27.65 & 12.32 & 6.49 & 13.82 & 15.07 \\
\addlinespace

O-TPT
  & Acc. & 58.5 & 41.7 & 65.7 & 74.5 & 16.9 & 83.2 & 86.7 & 58.9 & 28.0 & 55.3 & 56.9
         & 22.6 & 53.2 & 57.1 & 34.1 & 41.7 \\
  & ECE  & 3.14 & 16.45 & 2.61 & 1.20 & 8.33 & 3.27 & 3.28 & 2.43 & 15.59 & 1.92 & \underline{5.82}
         & 24.25 & 3.82 & 2.58 & 5.06 & 8.93 \\

\midrule

\rowcolor{ourrow}
\textbf{CR-TPT}
  & \textbf{Acc.}
         & 60.2 & 41.3 & 63 & 75.2 & 14.6
         & 84.6 & 85.5 & 56.8 & 26.3 & 55.6
         & 56.3
         & 23.5 & 53.0 & 57.9 & 33.9 & 42.1 \\
\rowcolor{ourrow}
\textbf{(Ours)}
  & \textbf{ECE}
         & 2.46 & 10.48 & 3.6 & 1.96 & 7.11
         & 5.35 & 3.56 & 1.8 & 8.77 & 3.6
         & \textbf{4.87}
         & 19.33 & 3.23 & 2.68 & 2.14
         & \textbf{6.84} \\

\bottomrule
\end{tabular}}
\label{tab:rn50_combined}
\vspace{-3mm}
\end{table*}
\begin{wrapfigure}{r}{0.55\textwidth}
    \vspace{-4mm} %
    \centering
    \includegraphics[width=\linewidth]{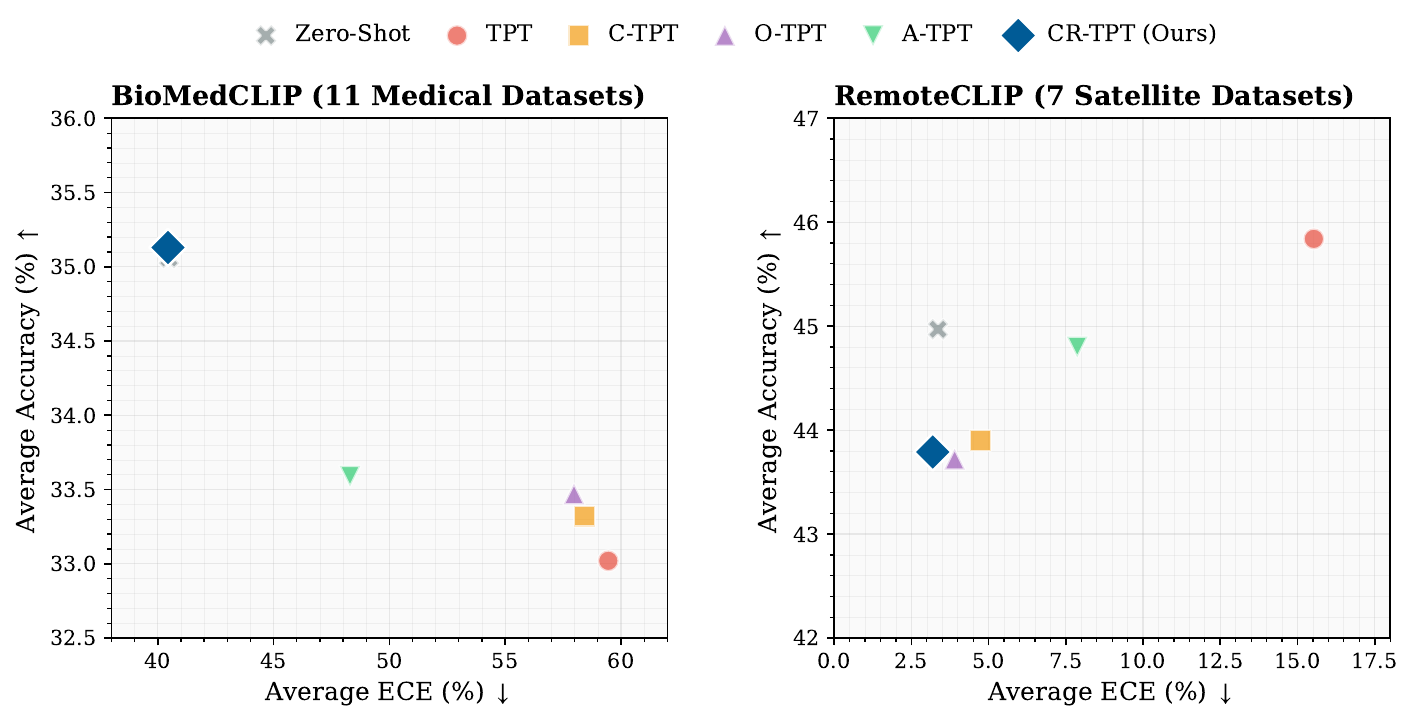}
    \vspace{-2mm}
    \caption{\textbf{Domain generalization performance on BioMedCLIP (left) and RemoteCLIP (right)}. CR-TPT demonstrates superior calibration and accuracy compared to existing baselines.}
    \label{fig:domain_generalization}
    \vspace{-5mm} %
\end{wrapfigure}
\noindent\textbf{Domain-Specific Foundation Models.}
We evaluate the versatility and safety of CR-TPT under severe distribution shifts using domain-specific architectures: BioMedCLIP \cite{zhang2023biomedclip} (11 medical datasets) and RemoteCLIP \cite{remoteclip} (7 satellite datasets). As illustrated in Figure~\ref{fig:domain_generalization}, standard TPT suffers from a catastrophic collapse on medical imagery, simultaneously degrading accuracy (33.02\%) and drastically worsening calibration (59.45\% ECE). Conversely, CR-TPT is the only adaptation method that operates safely, slightly improving accuracy (35.13\%) while strictly preserving calibration (40.44\% ECE) relative to the zero-shot baseline. On the remote sensing benchmarks, while standard TPT achieves a marginal accuracy gain, it induces extreme logit inflation, spiking the ECE to 15.53\%. By contrast, CR-TPT explicitly bounds this overconfidence, establishing state-of-the-art calibration (3.19\% ECE) while maintaining competitive adaptation accuracy (43.79\%). Full tabular results and per-dataset breakdowns are provided in the Supplementary Material.

\vspace{-4mm}
\section{Ablation Studies}
\label{ablations}
\noindent\textbf{Sensitivity to Prompt Initialization:}
Test-time adaptation methods often exhibit high variance depending on the manual initialization of context tokens~\cite{tpt}. A robust method must maintain its safety guarantees regardless of whether the initial prompt is semantically optimal (e.g., \emph{``a photo of a''}) or degraded (e.g., \emph{``a bad photo of the''}). 

\begin{wrapfigure}{r}{0.45\textwidth}
    \vspace{-5pt} %
    \centering
    \includegraphics[width=\linewidth]{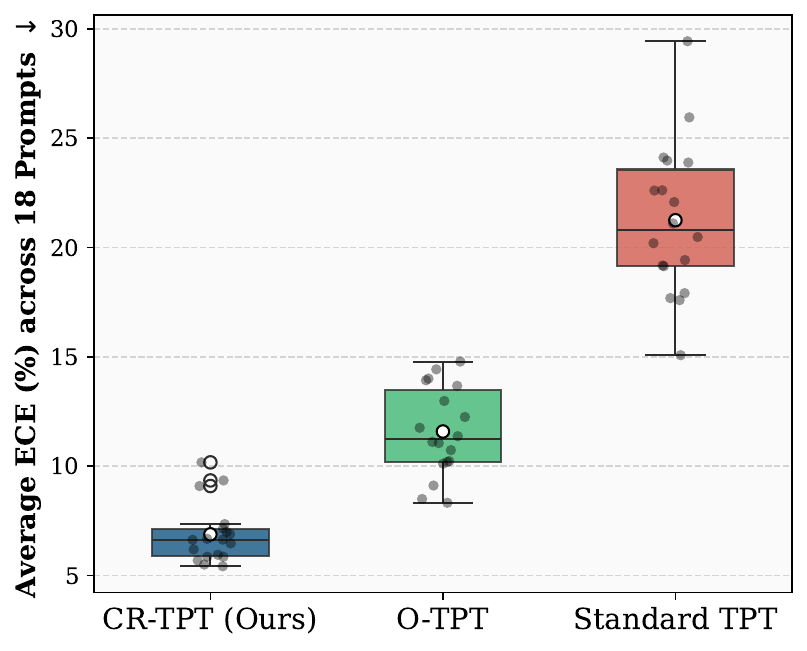}
    \vspace{0.5mm}
    \caption{\textbf{Robustness to Prompt Initialization.}}
    \label{fig:prompt_robustness}
    \vspace{-13pt} %
\end{wrapfigure}

To evaluate this, we tested CR-TPT, O-TPT, and standard TPT across 18 diverse prompt initializations on three datasets (Aircraft, DTD, UCF101) using the RN50 backbone. As visualized in Figure~\ref{fig:prompt_robustness}, CR-TPT provides unprecedented stability. Across all initializations, CR-TPT achieved an average Expected Calibration Error (ECE) of $6.88\%$, compared to $11.58\%$ for O-TPT and a severe $21.25\%$ for standard TPT. 

Crucially, CR-TPT acts as a strict safeguard against worst-case scenarios. While degraded prompts drove standard TPT's maximum ECE to a catastrophic $36.10\%$, CR-TPT bounded the worst-case error to $15.81\%$ and nearly halved the calibration variance (2.16 vs. 4.07). At the cost of a marginal $1.5\%$
drop in average accuracy for massive, bounded improvements in reliability, our continuous routing mechanism successfully decouples predictive safety from manual prompt quality. Full dataset-level tabular results are provided in the Supplementary Material.

\begin{wraptable}{r}{0.58\textwidth}
    \vspace{-14pt} %
    \centering
    \caption{\textbf{Component Ablation Study.} Average Accuracy ($\uparrow$) and ECE ($\downarrow$) across 9 datasets except ImageNet (ViT-B/16). Dynamic routing achieves the optimal safety-accuracy balance over other settings.}
    \vspace{2mm}
    \label{tab:loss_ablation}
    \renewcommand{\arraystretch}{1.15}
    \setlength{\tabcolsep}{4pt}
    \resizebox{\linewidth}{!}{%
    \begin{tabular}{@{} l cccc | cc @{}}
    \toprule
    \textbf{Method Variant} & \textbf{Gate ($\lambda$)} & \textbf{EKB ($\mathcal{L}_A$)} & \textbf{Distill ($\mathcal{L}_B$)} & \textbf{Gate ($\phi$)} & \textbf{Acc. (\%)} & \textbf{ECE (\%)} \\
    \midrule
    TPT & \color{red}$\times$ & \color{red}$\times$ & \color{red}$\times$ & \color{red}$\times$ & 64.64 & 11.60 \\
    TPT + Inference & \color{green}$\checkmark$ & \color{red}$\times$ & \color{red}$\times$ & \color{red}$\times$ & 63.98 & 5.58 \\
    Static EKB ($\phi=1$) & \color{green}$\checkmark$ & \color{green}$\checkmark$ & \color{red}$\times$ & \color{red}$\times$ & 63.53 & 5.01 \\
    Static Distill ($\phi=0$) & \color{green}$\checkmark$ & \color{red}$\times$ & \color{green}$\checkmark$ & \color{red}$\times$ & 63.30 & 4.47 \\
    Static Blend ($\phi=0.5$) & \color{green}$\checkmark$ & \color{green}$\checkmark$ & \color{green}$\checkmark$ & \color{red}$\times$ & 63.62 & 4.26 \\
    \midrule
    \rowcolor{gray!15}
    \textbf{Full CR-TPT} & \color{green}$\checkmark$ & \color{green}$\checkmark$ & \color{green}$\checkmark$ & \color{green}$\checkmark$ & \textbf{63.88} & \textbf{4.12} \\
    \bottomrule
    \end{tabular}%
    }
    \vspace{-10pt} %
\end{wraptable}
\noindent\textbf{Architectural Component Analysis.}
To validate each module in our framework, we perform a progressive build-up ablation study. As detailed in Table~\ref{tab:loss_ablation}, introducing the Confidence-Weighted Inference Gate ($\lambda$) to standard TPT halves the calibration error from $11.60\%$ to $5.58\%$, though unconstrained prompt optimization incurs a minor accuracy penalty. Evaluating the individual objectives statically in isolation shows that relying solely on Knowledge-Anchored Adaptation ($\phi = 1$) over-constrains the network ($63.53\%$ Acc, $5.01\%$ ECE), while utilizing exclusive Confidence-Capped Distillation ($\phi = 0$) degrades accuracy further to $63.30\%$. Crucially, a static uniform blending of both objectives ($\phi = 0.5$) yields an intermediate trade-off ($63.62\%$ Acc, $4.26\%$ ECE). 
In contrast, the full CR-TPT framework leverages our Entropy-Aware Continuous Routing Gate ($\phi$) to dynamically distribute the loss based on topological retrieval uncertainty. This dynamic approach achieves the optimal balance, establishing the lowest overall calibration error ($4.12\%$ ECE) while successfully recovering adaptation accuracy ($63.88\%$). This confirms that dynamic routing is strictly superior to static or uniformly blended constraints.

\noindent\textbf{Hyperparameter Robustness.} We assess EKB sensitivity to capacity ($C$) and admission threshold ($\delta$) across 9 non-ImageNet datasets from Table~\ref{tab:main_vitb16_combined} (ViT-B/16). CR-TPT is remarkably stable: varying $C \in \{100, 1000, 2000\}$ yields average ECEs of 4.26\%, 4.46\%, and 4.67\% (consistently outperforming standard TPT). Shifting $\delta \in \{0.65, 0.75, 0.95\}$ yields ECEs of 4.50\%, 4.43\%, and 4.54\%. Accuracy remains strictly above 63.62\% across all variations. Our default ($C=500$, $\delta=0.85$) optimally balances manifold completeness with noise filtering, maximizing accuracy (63.88\%) while minimizing ECE (4.12\%).  

\begin{wrapfigure}{r}{0.55\textwidth}
    \vspace{-4mm} %
    \centering
    \includegraphics[width=0.32\linewidth]{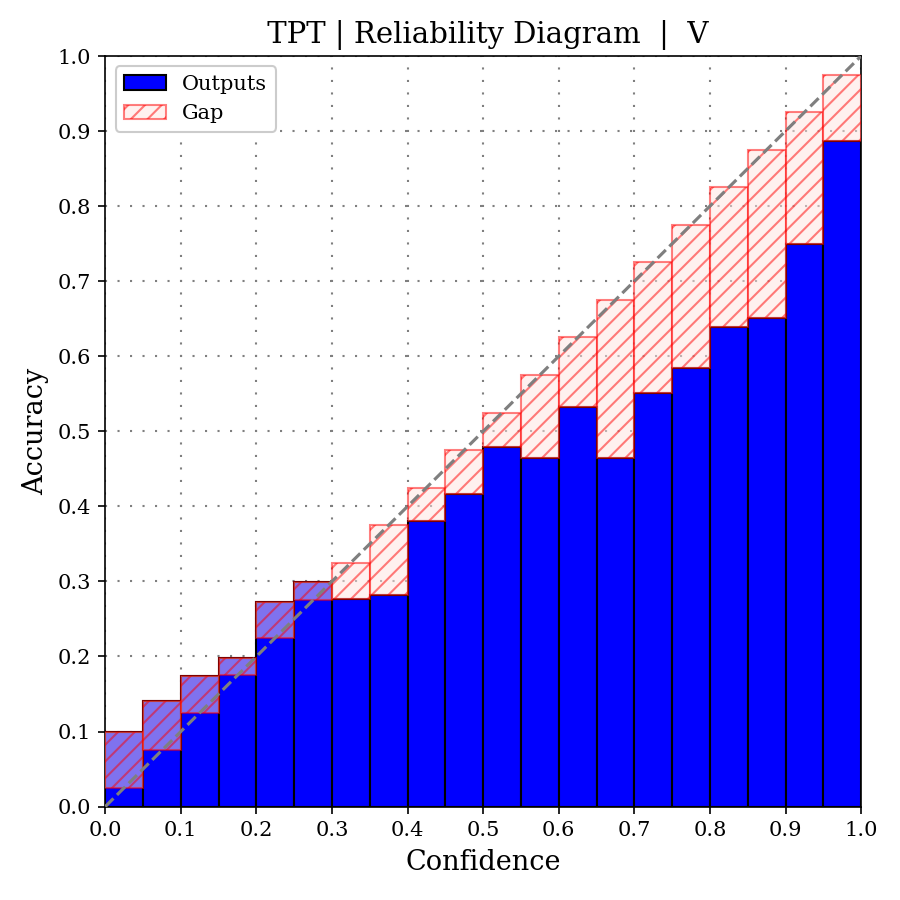}\hfill
    \includegraphics[width=0.32\linewidth]{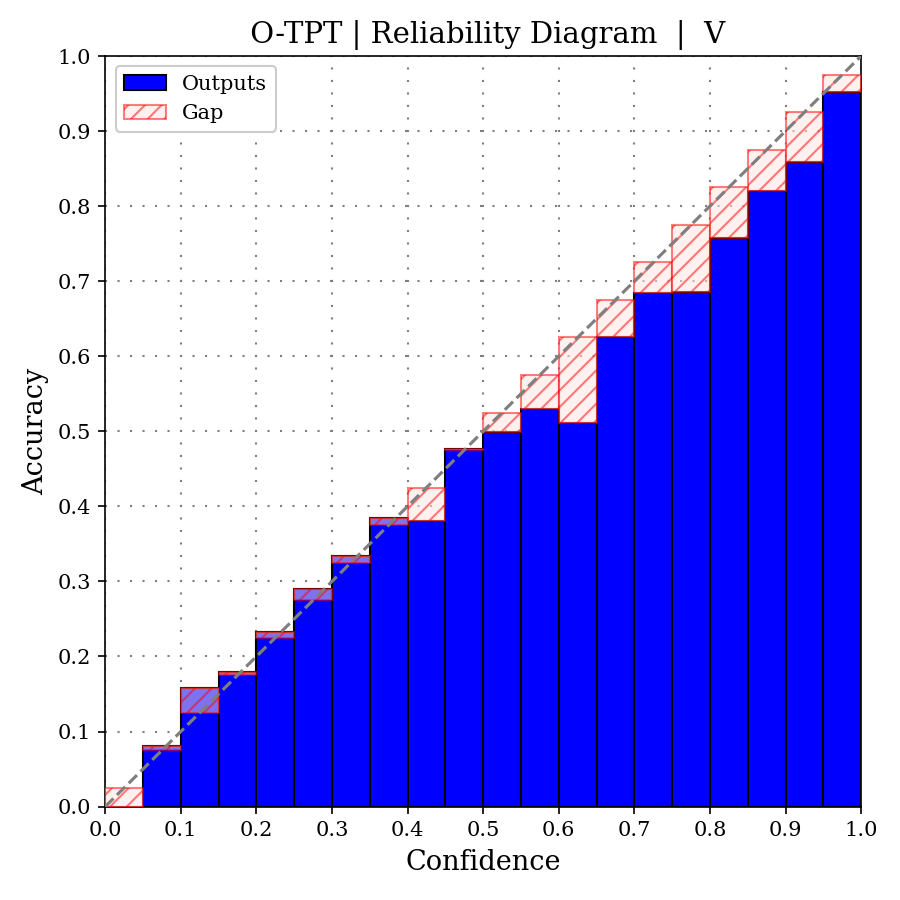}\hfill
    \includegraphics[width=0.32\linewidth]{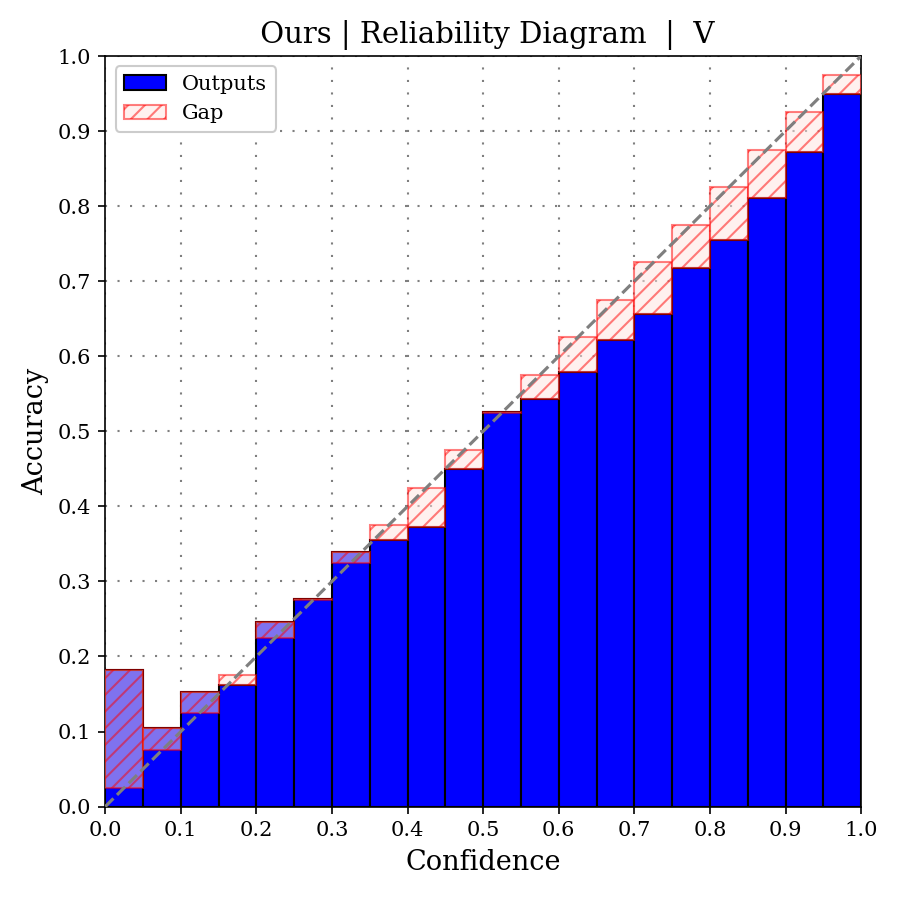}
    
    \makebox[0.32\linewidth]{\scriptsize (a) TPT}\hfill
    \makebox[0.32\linewidth]{\scriptsize (b) O-TPT}\hfill
    \makebox[0.32\linewidth]{\scriptsize (c) CR-TPT (Ours)}
    \vspace{2mm}
    \caption{\textbf{Reliability Diagrams on ImageNet-V2.} The red hatched region highlights the calibration gap (overconfidence). CR-TPT (right) tightly adheres to the ideal diagonal, successfully eliminating the severe overestimation exhibited by TPT (left) and O-TPT (middle).}
    \label{fig:wrap_reliability}
    \vspace{-5mm} %
\end{wrapfigure}
\noindent\textbf{Qualitative Reliability Analysis:} 
To visually demonstrate the calibration improvements beyond aggregate metrics, Figure~\ref{fig:wrap_reliability} presents the reliability diagrams for models adapted under the ImageNet-V2 domain shift using ViT-B/16. Standard unconstrained TPT displays catastrophic overconfidence, evidenced by the massive discrepancy gap (red hatched area) in the higher confidence bins. While the geometric constraints of O-TPT offer a marginal reduction in this error, the model still heavily overestimates its predictive accuracy. In stark contrast, our proposed \textbf{CR-TPT} almost perfectly aligns with the ideal identity diagonal. This visual alignment confirms that the continuous routing mechanism successfully improves calibration, producing a highly trustworthy model whose expressed confidence strictly reflects its true probability of correctness. Additional reliability diagrams across diverse covariate shifts are in the Supplementary Material.

\begin{wraptable}{r}{0.65\textwidth}
    \vspace{-15pt} %
    \centering
    \caption{\textbf{Deployment Overhead.} Evaluated on ImageNet-Sketch (ViT-B/16). By bypassing matrix-level geometry on $\mathbf{W}$, CR-TPT reduces asymptotic complexity to $\mathcal{O}(K)$, cutting the peak VRAM by 54\% (18.4 GB vs. 40.1 GB for O-TPT).}
    \vspace{2mm}
    \renewcommand{\arraystretch}{1.15}
    \resizebox{\linewidth}{!}{
    \begin{tabular}{@{} l | ll | cc | cc @{}}
    \toprule
    \multirow{2}{*}{\textbf{Method}} & \multicolumn{2}{c|}{\textbf{Optimization Space}} & \multicolumn{2}{c|}{\textbf{Hardware / Batch}} & \multicolumn{2}{c}{\textbf{Performance (I-S)}} \\
    & \textbf{Target} & \textbf{Complexity} & \textbf{Peak VRAM} & \textbf{Lat.} & \textbf{Acc. ($\uparrow$)} & \textbf{ECE ($\downarrow$)} \\
    \midrule
    TPT & Entropy ($p$) & $\mathcal{O}(K)$ & \textbf{18.1 GB} & \textbf{433ms} & \textbf{47.9} & 14.94 \\
    O-TPT & Orthogonality ($\mathbf{W}$) & $\mathcal{O}(K^2 \cdot d)$ & 40.1 GB & 495ms & 47.0 & 6.93 \\
    \midrule
    \textbf{CR-TPT} & Dynamic Routing ($p$) & $\mathcal{O}(K)$ & \underline{18.4 GB} & 581ms & 46.3 & \textbf{2.99} \\
    \bottomrule
    \end{tabular}}
    \label{tab:efficiency}
    \vspace{-12pt} %
\end{wraptable}
\vspace{-1mm}
\noindent\textbf{Computational overhead.} Table~\ref{tab:efficiency} evaluates deployment efficiency. All methods share identical forward-pass complexity and parameter overhead (detailed in the Supplementary Material). Efficiency diverges strictly during backward optimization: O-TPT enforces orthogonality on the embedding matrix $\mathbf{W} \in \mathbb{R}^{d \times K}$, requiring dense $\mathcal{O}(K^2 \cdot d)$ pairwise interactions. This inflates peak VRAM to 40.1 GB, exceeding standard 24 GB edge GPU capacities. Conversely, CR-TPT operates efficiently via dynamic routing and 1D probability distributions. This lightweight $\mathcal{O}(K)$ formulation bypasses heavy matrix geometry entirely, cutting the peak VRAM by 54\% (18.4 GB) to remain safely within the bounds of standard TPT. For a marginal 148ms latency trade-off per batch, CR-TPT maintains competitive target accuracy (46.3\%) while dramatically suppressing miscalibration (ECE drops from 14.94 to 2.99).

\begin{figure*}[!htbp]
    \centering
    \includegraphics[width=\textwidth]{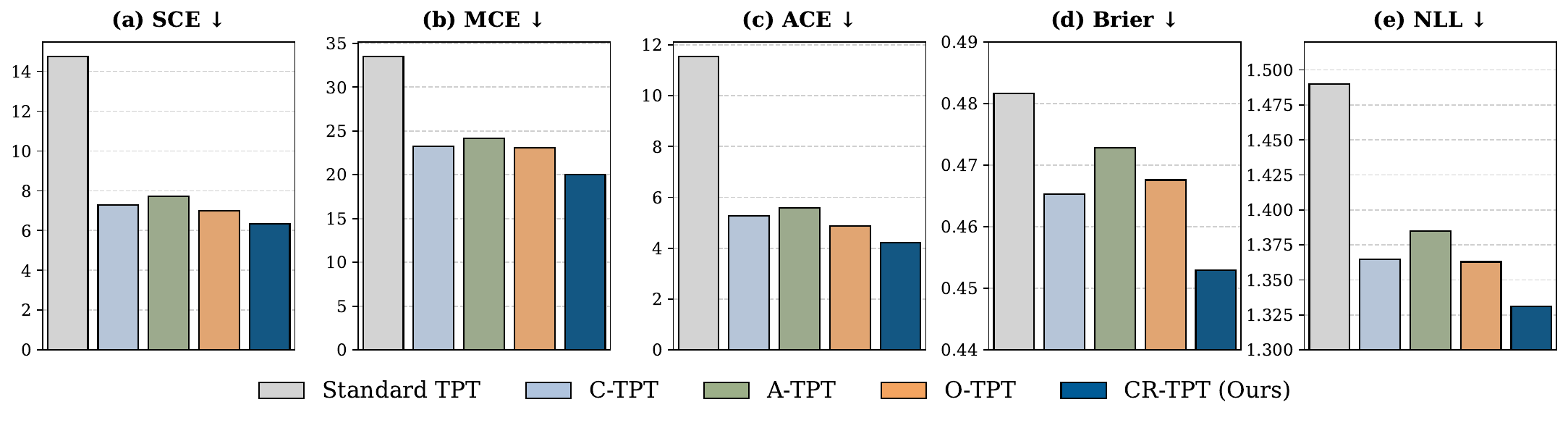}
    \vspace{1mm}
    \caption{\textbf{Visual Summary of Comprehensive Calibration Metrics.} Average performance across the ten standard classification datasets (ViT-B/16). Lower is better ($\downarrow$). The faceted y-axes highlight the relative performance gaps. CR-TPT (Ours) consistently outperforms standard TPT and recent geometric regularizers across all structural measures, establishing strict bounds on worst-case overconfidence (MCE) and yielding superior probabilistic reliability.}
    \label{fig:app_comprehensive_metrics}
\end{figure*}

\noindent\textbf{Comprehensive Calibration Metrics:}
To thoroughly evaluate the reliability of the predictive distributions produced by each adaptation method, we expand our evaluation beyond standard Expected Calibration Error (ECE). We report a comprehensive suite of structural calibration metrics across the ten standard datasets using the ViT-B/16 backbone: Static Calibration Error (SCE), Maximum Calibration Error (MCE), Adaptive Calibration Error (ACE), Brier Score, and Negative Log-Likelihood (NLL).
To provide clear visual intuition, Figure~\ref{fig:app_comprehensive_metrics} illustrates the average performance of each adaptation method across these five metrics. The faceted bar charts reveal a stark contrast between unconstrained adaptation and our continuous routing approach. While standard TPT exhibits severe logit inflation—driving up the worst-case miscalibration (MCE) and degrading the probabilistic scoring (Brier and NLL)—\textbf{CR-TPT} acts as a strict structural dampener, establishing the lowest average error across the board. 

\vspace{-3mm}
\noindent Furthermore, CR-TPT demonstrates strong \textbf{robustness to the number of augmented views}. Even with a low number of views ($N=4$), our method maintains an \textbf{ECE of 1.14} on ImageNet-R, whereas standard TPT degrades to 11.58. Complete ablation details, adaptation step sensitivity, and further ablations like qualitative analysis, hyperparameter sensitivity, loss components and routing gate sensitivity analysis are provided in the Supplementary Material.
\vspace{-4mm}
\section{Conclusions}
\label{sec:conclusion}
In this work, we introduced Continuous Routing Test-Time Prompt Tuning (CR-TPT), a novel framework designed to mitigate the severe calibration collapse of standard test-time adaptation. Rather than relying on unconstrained entropy minimization or static, high-dimensional geometric penalties, CR-TPT operates via an Entropy-Aware Continuous Routing Gate. By dynamically balancing Knowledge-Anchored Adaptation, facilitated by a lightweight Euclidean Knowledge Base (EKB) with Confidence-Capped Distillation, our method actively prevents the prompt from overfitting to stochastic augmentation noise. 
Extensive evaluations across 31 diverse datasets, including highly specialized medical (BioMedCLIP) and remote sensing (RemoteCLIP) domains, demonstrate that CR-TPT establishes state-of-the-art predictive reliability. It strictly bounds worst-case overconfidence and drastically reduces Expected Calibration Error (ECE) while maintaining or improving upon the target accuracy of existing baselines. Furthermore, CR-TPT preserves a highly efficient $\mathcal{O}(K)$ optimization footprint and exhibits unprecedented robustness to suboptimal manual prompt initializations and limited augmented views. Ultimately, CR-TPT provides a critical structural safeguard, enabling the highly reliable and safe deployment of vision-language foundation models in risk-sensitive real-world environments.

\noindent \textbf{Limitations and Failure Analysis.} While CR-TPT establishes highly reliable bounds across most domains, its calibration gains are slightly muted on datasets with extreme stylistic and artistic distortions, such as ImageNet-R. These specific covariate shifts degrade the semantic reliability of the frozen visual features utilized as EKB keys, causing the memory to retrieve noisier neighbors and mildly confounding the routing gate. A robust future modification could involve projecting these features into a style-invariant latent space prior to retrieval to preserve routing integrity.

\clearpage
\section*{Acknowledgements}
The authors gratefully acknowledge the support of the IITB-HRTI Centre of Excellence (CoE) on Computer Vision, Multi-modal AI, and Geo-Intelligence, as well as the Google DeepMind Faculty Grant.
\bibliography{main}

\begin{thebibliography}{62}
\providecommand{\natexlab}[1]{#1}
\providecommand{\url}[1]{\texttt{#1}}
\expandafter\ifx\csname urlstyle\endcsname\relax
  \providecommand{\doi}[1]{doi: #1}\else
  \providecommand{\doi}{doi: \begingroup \urlstyle{rm}\Url}\fi

\bibitem[Ahamed et~al.(2026)Ahamed, Thanthrige, Rodrigo, and Khan]{atpt}
Shihab~Aaqil Ahamed, Udaya Sampath K. Perera~Miriya Thanthrige, Ranga Rodrigo,
  and Muhammad~Haris Khan.
\newblock A-tpt: Angular diversity calibration properties for test-time prompt
  tuning of vision-language models.
\newblock In \emph{International Conference on Learning Representations
  (ICLR)}, 2026.

\bibitem[Al-Dhabyani et~al.(2020)Al-Dhabyani, Gomaa, Khaled, and Fahmy]{busi}
Walid Al-Dhabyani, Mohammed Gomaa, Hussien Khaled, and Aly Fahmy.
\newblock Dataset of breast ultrasound images.
\newblock \emph{Data in Brief}, 28:\penalty0 104863, 2020.
\newblock \doi{10.1016/j.dib.2019.104863}.
\newblock URL \url{https://doi.org/10.1016/j.dib.2019.104863}.

\bibitem[Basu et~al.(2025)Basu, Shamshad, Sharifdeen, Nandakumar, and
  Khan]{basu2025calibration}
Abhishek Basu, Fahad Shamshad, Ashshak Sharifdeen, Karthik Nandakumar, and
  Muhammad~Haris Khan.
\newblock Calibration-aware prompt learning for medical vision-language models.
\newblock In \emph{British Machine Vision Conference (BMVC)}. BMVA, 2025.

\bibitem[Borkowski et~al.(2019)Borkowski, Bui, Thomas, Wilson, DeLand, and
  Mastorides]{lc25000}
Andrew~A. Borkowski, Marilyn~M. Bui, L.~Brannon Thomas, Catherine~P. Wilson,
  Lauren~A. DeLand, and Stephen~M. Mastorides.
\newblock Lung and colon cancer histopathological image dataset (lc25000).
\newblock \emph{arXiv preprint arXiv:1912.12142}, 2019.
\newblock URL \url{https://arxiv.org/abs/1912.12142}.

\bibitem[Bossard et~al.(2014)Bossard, Guillaumin, and Van~Gool]{bossard14}
Lukas Bossard, Matthieu Guillaumin, and Luc Van~Gool.
\newblock Food-101--mining discriminative components with random forests.
\newblock In \emph{European conference on computer vision (ECCV)}, pages
  446--461. Springer, 2014.

\bibitem[Brahma and Rai(2023)]{brahma2023probabilistic}
Dhanajit Brahma and Piyush Rai.
\newblock A probabilistic framework for lifelong test-time adaptation.
\newblock In \emph{CVPR}, 2023.

\bibitem[Chen(2018)]{kneexray}
Pingjun Chen.
\newblock Knee osteoarthritis severity grading dataset; mendeley data, v1.
  2018, 2018.

\bibitem[Cheng et~al.(2017)Cheng, Han, and Lu]{cheng2017remote}
Gong Cheng, Junwei Han, and Xiaoqiang Lu.
\newblock Remote sensing image scene classification: Benchmark and state of the
  art.
\newblock \emph{Proceedings of the IEEE}, 105\penalty0 (10):\penalty0
  1865--1883, 2017.

\bibitem[Cimpoi et~al.(2014)Cimpoi, Maji, Kokkinos, Mohamed, and
  Vedaldi]{cimpoi2014describing}
Mircea Cimpoi, Subhransu Maji, Iasonas Kokkinos, Sammy Mohamed, and Andrea
  Vedaldi.
\newblock Describing textures in the wild.
\newblock In \emph{Proceedings of the IEEE/CVF Conference on Computer Vision
  and Pattern Recognition (CVPR)}, pages 3606--3613, 2014.

\bibitem[Codella et~al.(2018)Codella, Gutman, Celebi, Helba, Marchetti, Dusza,
  Kalloo, Liopyris, Mishra, Kittler, and Halpern]{dermamnist1}
Noel C.~F. Codella, David Gutman, M.~Emre Celebi, Brian Helba, Michael~A.
  Marchetti, Stephen~W. Dusza, Aadi Kalloo, Konstantinos Liopyris, Nabin
  Mishra, Harald Kittler, and Allan Halpern.
\newblock Skin lesion analysis toward melanoma detection: A challenge at the
  2017 international symposium on biomedical imaging (isbi), hosted by the
  international skin imaging collaboration (isic).
\newblock In \emph{2018 IEEE 15th International Symposium on Biomedical Imaging
  (ISBI 2018)}, pages 168--172, 2018.
\newblock \doi{10.1109/ISBI.2018.8363547}.

\bibitem[Deng et~al.(2009)Deng, Dong, Socher, Li, Li, and
  Fei-Fei]{deng2009imagenet}
Jia Deng, Wei Dong, Richard Socher, Li-Jia Li, Kai Li, and Li~Fei-Fei.
\newblock Imagenet: A large-scale hierarchical image database.
\newblock In \emph{Proceedings of the IEEE/CVF Conference on Computer Vision
  and Pattern Recognition (CVPR)}, pages 248--255. Ieee, 2009.

\bibitem[Fei-Fei et~al.(2004)Fei-Fei, Fergus, and Perona]{FeiFei2004LearningGV}
Li~Fei-Fei, Rob Fergus, and Pietro Perona.
\newblock Learning generative visual models from few training examples: An
  incremental bayesian approach tested on 101 object categories.
\newblock \emph{Computer Vision and Pattern Recognition Workshop}, 2004.

\bibitem[Feng et~al.(2023)Feng, Yu, Liu, Khan, and Zuo]{feng2023diverse}
Chun-Mei Feng, Kai Yu, Yong Liu, Salman Khan, and Wangmeng Zuo.
\newblock Diverse data augmentation with diffusions for effective test-time
  prompt tuning.
\newblock In \emph{Proceedings of the IEEE/CVF International Conference on
  Computer Vision (ICCV)}, pages 2704--2714, 2023.

\bibitem[Guo et~al.(2017)Guo, Pleiss, Sun, and Weinberger]{guo2017calibration}
Chuan Guo, Geoff Pleiss, Yu~Sun, and Kilian~Q Weinberger.
\newblock On calibration of modern neural networks.
\newblock In \emph{International Conference on Machine Learning (ICML)}, pages
  1321--1330. PMLR, 2017.

\bibitem[Helber et~al.(2018)Helber, Bischke, Dengel, and
  Borth]{helber2018introducing}
Patrick Helber, Benjamin Bischke, Andreas Dengel, and Damian Borth.
\newblock Introducing eurosat: A novel dataset and deep learning benchmark for
  land use and land cover classification.
\newblock In \emph{IGARSS IEEE International Geoscience and Remote Sensing
  Symposium}, pages 204--207. IEEE, 2018.

\bibitem[Hendrycks et~al.(2021{\natexlab{a}})Hendrycks, Basart, Mu, Kadavath,
  Wang, Dorundo, Desai, Zhu, Parajuli, Guo, et~al.]{hendrycks2021many}
Dan Hendrycks, Steven Basart, Norman Mu, Saurav Kadavath, Frank Wang, Evan
  Dorundo, Rahul Desai, Tyler Zhu, Samyak Parajuli, Mike Guo, et~al.
\newblock The many faces of robustness: A critical analysis of
  out-of-distribution generalization.
\newblock In \emph{Proceedings of the IEEE/CVF international conference on
  computer vision (ICCV)}, pages 8340--8349, 2021{\natexlab{a}}.

\bibitem[Hendrycks et~al.(2021{\natexlab{b}})Hendrycks, Zhao, Basart,
  Steinhardt, and Song]{hendrycks2019nae}
Dan Hendrycks, Kevin Zhao, Steven Basart, Jacob Steinhardt, and Dawn Song.
\newblock Natural adversarial examples.
\newblock In \emph{Proceedings of the IEEE/CVF Conference on Computer Vision
  and Pattern Recognition (CVPR)}, pages 15262--15271, 2021{\natexlab{b}}.

\bibitem[Islam et~al.(2022)Islam, Hasan, Hossain, Alam, Uddin, and
  Soylu]{ctkidney}
Md~Nazmul Islam, Mehedi Hasan, Md~Kabir Hossain, Md~Golam~Rabiul Alam, Md~Zia
  Uddin, and Ahmet Soylu.
\newblock Vision transformer and explainable transfer learning models for auto
  detection of kidney cyst, stone and tumor from ctradiography.
\newblock \emph{Scientific Reports}, 12\penalty0 (1):\penalty0 1--14, 2022.

\bibitem[Karandikar et~al.(2021)Karandikar, Cain, Tran, Lakshminarayanan,
  Shlens, Mozer, and Roelofs]{karandikar2021soft}
Ameya Karandikar, Nicholas Cain, Dustin Tran, Balaji Lakshminarayanan, Jonathon
  Shlens, Michael~C Mozer, and Rebecca Roelofs.
\newblock Soft calibration objectives for neural networks.
\newblock In \emph{Advances in Neural Information Processing Systems
  (NeurIPS)}, volume~34, pages 29768--29779, 2021.

\bibitem[Kather et~al.(2016)Kather, Weis, Bianconi, Melchers, Schad, Gaiser,
  Marx, and Z{\"o}llner]{chmnist}
Jakob~Nikolas Kather, Cleo-Aron Weis, Francesco Bianconi, Susanne~M Melchers,
  Lothar~R Schad, Timo Gaiser, Alexander Marx, and Frank~Gerrit Z{\"o}llner.
\newblock Multi-class texture analysis in colorectal cancer histology.
\newblock \emph{Scientific reports}, 6\penalty0 (1):\penalty0 27988, 2016.

\bibitem[Kermany et~al.(2018)Kermany, Goldbaum, Cai, Valentim, Liang, Baxter,
  McKeown, Yang, Wu, Yan, et~al.]{octmnist}
Daniel~S Kermany, Michael Goldbaum, Wenjia Cai, Carolina~CS Valentim, Huiying
  Liang, Sally~L Baxter, Alex McKeown, Ge~Yang, Xiaokang Wu, Fangbing Yan,
  et~al.
\newblock Identifying medical diagnoses and treatable diseases by image-based
  deep learning.
\newblock \emph{cell}, 172\penalty0 (5):\penalty0 1122--1131, 2018.

\bibitem[Khattak et~al.(2023)Khattak, Rasheed, Maaz, Khan, and Khan]{maple}
Muhammad~Uzair Khattak, Hanoona Rasheed, Muhammad Maaz, Salman Khan, and
  Fahad~Shahbaz Khan.
\newblock Maple: Multi-modal prompt learning.
\newblock In \emph{Proceedings of the IEEE/CVF Conference on Computer Vision
  and Pattern Recognition (CVPR)}, pages 19113--19122, 2023.

\bibitem[K{\"o}hler et~al.(2013)K{\"o}hler, Budai, Kraus, Odstr{\v{c}}ilik,
  Michelson, and Hornegger]{retina1}
Thomas K{\"o}hler, Attila Budai, Martin~F Kraus, Jan Odstr{\v{c}}ilik, Georg
  Michelson, and Joachim Hornegger.
\newblock Automatic no-reference quality assessment for retinal fundus images
  using vessel segmentation.
\newblock In \emph{Proceedings of the 26th IEEE international symposium on
  computer-based medical systems (CBMS)}, pages 95--100. IEEE, 2013.

\bibitem[Krause et~al.(2013)Krause, Stark, Deng, and Fei-Fei]{stanfordcar}
Jonathan Krause, Michael Stark, Jia Deng, and Li~Fei-Fei.
\newblock 3d object representations for fine-grained categorization.
\newblock In \emph{2013 IEEE International Conference on Computer Vision
  Workshops}, pages 554--561, Dec 2013.
\newblock \doi{10.1109/ICCVW.2013.77}.

\bibitem[Kull et~al.(2019)Kull, Perello~Nieto, K{\"a}ngsepp, Silva~Filho, Song,
  and Flach]{beyondtemperaturescaling}
Meelis Kull, Miquel Perello~Nieto, Markus K{\"a}ngsepp, Telmo Silva~Filho, Hao
  Song, and Peter Flach.
\newblock Beyond temperature scaling: Obtaining well-calibrated multi-class
  probabilities with dirichlet calibration.
\newblock In \emph{Advances in Neural Information Processing Systems
  (NeurIPS)}, volume~32, 2019.

\bibitem[Kumar et~al.(2018)Kumar, Sarawagi, and Jain]{kumar2018trainable}
Aviral Kumar, Sunita Sarawagi, and Ujjwal Jain.
\newblock Trainable calibration measures for neural networks from kernel mean
  embeddings.
\newblock In \emph{International Conference on Machine Learning (ICML)}, pages
  2805--2814. PMLR, 2018.

\bibitem[Liang et~al.(2025)Liang, He, and Tan]{liang2025comprehensive}
Jian Liang, Ran He, and Tieniu Tan.
\newblock A comprehensive survey on test-time adaptation under distribution
  shifts.
\newblock \emph{International Journal of Computer Vision (IJCV)}, 133\penalty0
  (1):\penalty0 31--64, 2025.

\bibitem[Liu et~al.(2024)Liu, Chen, Guan, Zhou, Zhu, Ye, Fu, and
  Zhou]{remoteclip}
Fan Liu, Delong Chen, Zhangqingyun Guan, Xiaocong Zhou, Jiale Zhu, Qiaolin Ye,
  Liyong Fu, and Jun Zhou.
\newblock Remoteclip: A vision language foundation model for remote sensing.
\newblock \emph{IEEE Transactions on Geoscience and Remote Sensing},
  62:\penalty0 1--16, 2024.

\bibitem[Liu et~al.(2023)Liu, Yang, Jia, Zhang, Lu, Guo, Xue, and
  Zhang]{liu2023vida}
Jiaming Liu, Senqiao Yang, Peidong Jia, Renrui Zhang, Ming Lu, Yandong Guo, Wei
  Xue, and Shanghang Zhang.
\newblock Vida: Homeostatic visual domain adapter for continual test time
  adaptation.
\newblock \emph{International Conference on Learning Representations (ICLR)},
  2023.

\bibitem[Lu et~al.(2017)Lu, Wang, Zheng, and Li]{lu2017exploring}
Xiaoqiang Lu, Binqiang Wang, Xiangtao Zheng, and Xuelong Li.
\newblock Exploring models and data for remote sensing image caption
  generation.
\newblock \emph{IEEE Transactions on Geoscience and Remote Sensing},
  56\penalty0 (4):\penalty0 2183--2195, 2017.

\bibitem[Maji et~al.(2013)Maji, Rahtu, Kannala, Blaschko, and
  Vedaldi]{maji2013fine}
Subhransu Maji, Esa Rahtu, Juho Kannala, Matthew Blaschko, and Andrea Vedaldi.
\newblock Fine-grained visual classification of aircraft.
\newblock \emph{arXiv preprint arXiv:1306.5151}, 2013.

\bibitem[Minderer et~al.(2021)Minderer, Djolonga, Romijnders, Hubis, Zhai,
  Houlsby, Tran, and Lucic]{whydoneuralnetworksmiscalibrate}
Matthias Minderer, Josip Djolonga, Rob Romijnders, Frances Hubis, Xiaohua Zhai,
  Neil Houlsby, Dustin Tran, and Mario Lucic.
\newblock Revisiting the calibration of modern neural networks.
\newblock In \emph{Advances in Neural Information Processing Systems
  (NeurIPS)}, volume~34, pages 15682--15694, 2021.

\bibitem[Murugesan et~al.(2024)Murugesan, Silva-Rodr{\'\i}guez, Ayed, and
  Dolz]{murugesan2024robust}
Balamurali Murugesan, Julio Silva-Rodr{\'\i}guez, Ismail~Ben Ayed, and Jose
  Dolz.
\newblock Robust calibration of large vision-language adapters.
\newblock In \emph{European Conference on Computer Vision (ECCV)}, pages
  147--165. Springer, 2024.

\bibitem[Nickparvar(2021)]{btmri}
Masoud Nickparvar.
\newblock Brain tumor {MRI} dataset.
\newblock
  \url{https://www.kaggle.com/datasets/masoudnickparvar/brain-tumor-mri-dataset},
  2021.
\newblock Accessed: 2026-05-06.

\bibitem[Nilsback and Zisserman(2008)]{nilsback2008automated}
Maria-Elena Nilsback and Andrew Zisserman.
\newblock Automated flower classification over a large number of classes.
\newblock In \emph{Sixth Indian conference on computer vision, graphics \&
  image processing}, pages 722--729. IEEE, 2008.

\bibitem[Niu et~al.(2022)Niu, Wu, Zhang, Chen, Zheng, Zhao, and Tan]{eata}
Shuaicheng Niu, Jiaxiang Wu, Yifan Zhang, Yaofo Chen, Shijian Zheng, Peilin
  Zhao, and Mingkui Tan.
\newblock Efficient test-time model adaptation without forgetting.
\newblock In \emph{International Conference on Machine Learning (ICML)}, pages
  16888--16905. PMLR, 2022.

\bibitem[Niu et~al.(2023)Niu, Wu, Zhang, Wen, Chen, Zhao, and Tan]{sar}
Shuaicheng Niu, Jiaxiang Wu, Yifan Zhang, Zhiquan Wen, Yaofo Chen, Peilin Zhao,
  and Mingkui Tan.
\newblock Towards stable test-time adaptation in dynamic wild world.
\newblock In \emph{International Conference on Learning Representations
  (ICLR)}, 2023.

\bibitem[Ovadia et~al.(2019)Ovadia, Fertig, Ren, Nado, Sculley, Nowozin,
  Dillon, Lakshminarayanan, and Snoek]{ovadia2019can}
Yaniv Ovadia, Emily Fertig, Jie Ren, Zachary Nado, D~Sculley, Sebastian
  Nowozin, Joshua~V Dillon, Balaji Lakshminarayanan, and Jasper Snoek.
\newblock Can you trust your model's uncertainty? evaluating predictive
  uncertainty under dataset shift.
\newblock In \emph{Advances in Neural Information Processing Systems},
  volume~32. Curran Associates, Inc., 2019.

\bibitem[Parkhi et~al.(2012)Parkhi, Vedaldi, Zisserman, and
  Jawahar]{parkhi2012cats}
Omkar~M Parkhi, Andrea Vedaldi, Andrew Zisserman, and CV~Jawahar.
\newblock Cats and dogs.
\newblock In \emph{2012 IEEE conference on computer vision and pattern
  recognition (CVPR)}, pages 3498--3505. IEEE, 2012.

\bibitem[Pogorelov et~al.(2017)Pogorelov, Ranheim~Randel, Griwodz, Eskeland,
  de~Lange, Johansen, Spampinato, Dang-Nguyen, Lux, Schmidt, Riegler, and
  Halvorsen]{kvasir}
Konstantin Pogorelov, Kristin Ranheim~Randel, Carsten Griwodz, Sigrun~Losada
  Eskeland, Thomas de~Lange, Dag Johansen, Concetto Spampinato, Duc-Tien
  Dang-Nguyen, Mathias Lux, Peter~Thelin Schmidt, Michael Riegler, and Paal
  Halvorsen.
\newblock Kvasir: A multi-class image dataset for computer aided
  gastrointestinal disease detection.
\newblock In \emph{Proceedings of the 8th ACM on Multimedia Systems
  Conference}, pages 164--169, New York, NY, USA, 2017. ACM.

\bibitem[Porwal et~al.(2018)Porwal, Pachade, Kamble, Kokare, Deshmukh,
  Sahasrabuddhe, and Meriaudeau]{retina2}
Prasanna Porwal, Samiksha Pachade, Ravi Kamble, Manesh Kokare, Girish Deshmukh,
  Vivek Sahasrabuddhe, and Fabrice Meriaudeau.
\newblock Indian diabetic retinopathy image dataset (idrid): a database for
  diabetic retinopathy screening research.
\newblock \emph{Data}, 3\penalty0 (3):\penalty0 25, 2018.

\bibitem[Qi et~al.(2020)Qi, Zhu, Wang, Zhang, Peng, Wu, Chen, Zhao, Zang, and
  Mathiopoulos]{qi2020mlrsnet}
Xiaoman Qi, Panpan Zhu, Yuebin Wang, Liqiang Zhang, Junhuan Peng, Mengfan Wu,
  Jialong Chen, Xudong Zhao, Ning Zang, and P~Takis Mathiopoulos.
\newblock Mlrsnet: A multi-label high spatial resolution remote sensing dataset
  for semantic scene understanding.
\newblock \emph{ISPRS Journal of Photogrammetry and Remote Sensing},
  169:\penalty0 337--350, 2020.

\bibitem[Radford et~al.(2021)Radford, Kim, Hallacy, Ramesh, Goh, Agarwal,
  Sastry, Askell, Mishkin, Clark, et~al.]{clip}
Alec Radford, Jong~Wook Kim, Chris Hallacy, Aditya Ramesh, Gabriel Goh,
  Sandhini Agarwal, Girish Sastry, Amanda Askell, Pamela Mishkin, Jack Clark,
  et~al.
\newblock Learning transferable visual models from natural language
  supervision.
\newblock In \emph{International Conference on Machine Learning (ICML)}, pages
  8748--8763. PMLR, 2021.

\bibitem[Sharifdeen et~al.(2025)Sharifdeen, Munir, Baliah, Khan, and
  Khan]{otpt}
Ashshak Sharifdeen, Muhammad~Akhtar Munir, Sanoojan Baliah, Salman Khan, and
  Muhammad~Haris Khan.
\newblock O-tpt: Orthogonality constraints for calibrating test-time prompt
  tuning in vision-language models.
\newblock In \emph{Proceedings of the IEEE/CVF Conference on Computer Vision
  and Pattern Recognition (CVPR)}, pages 19942--19951, 2025.

\bibitem[Sheng et~al.(2025)Sheng, Liang, Wang, and He]{rtpt}
Lijun Sheng, Jian Liang, Zilei Wang, and Ran He.
\newblock R-tpt: Improving adversarial robustness of vision-language models
  through test-time prompt tuning.
\newblock In \emph{Proceedings of the IEEE/CVF Conference on Computer Vision
  and Pattern Recognition (CVPR)}, pages 29958--29967, June 2025.

\bibitem[Shu et~al.(2022)Shu, Nie, Huang, Yu, Goldstein, Anandkumar, and
  Xiao]{tpt}
Manli Shu, Weili Nie, De-An Huang, Zhiding Yu, Tom Goldstein, Anima Anandkumar,
  and Chaowei Xiao.
\newblock Test-time prompt tuning for vision-language models.
\newblock In \emph{Advances in Neural Information Processing Systems
  (NeurIPS)}, volume~35, pages 34275--34289, 2022.

\bibitem[Soomro et~al.(2012)Soomro, Zamir, and Shah]{soomro2012ucf101}
Khurram Soomro, Amir~Roshan Zamir, and Mubarak Shah.
\newblock Ucf101: A dataset of 101 human actions classes from videos in the
  wild.
\newblock \emph{arXiv preprint arXiv:1212.0402}, 2012.

\bibitem[Tahir et~al.(2021)Tahir, Chowdhury, Khandakar, Rahman, Qiblawey,
  Khurshid, Kiranyaz, Ibtehaz, Rahman, Al-Maadeed, Mahmud, Ezeddin, Hameed, and
  Hamid]{covid}
Anas~M. Tahir, Muhammad E.~H. Chowdhury, Amith Khandakar, Tawsifur Rahman,
  Yazan Qiblawey, Uzair Khurshid, Serkan Kiranyaz, Nabil Ibtehaz, M.~Sohel
  Rahman, Somaya Al-Maadeed, Sakib Mahmud, Maymouna Ezeddin, Khaled Hameed, and
  Tahir Hamid.
\newblock Covid-19 infection localization and severity grading from chest x-ray
  images.
\newblock \emph{Computers in Biology and Medicine}, 139:\penalty0 105002, 2021.

\bibitem[Tschandl et~al.(2018)Tschandl, Rosendahl, and Kittler]{dermamnist2}
Philipp Tschandl, Cliff Rosendahl, and Harald Kittler.
\newblock The ham10000 dataset, a large collection of multi-source
  dermatoscopic images of common pigmented skin lesions.
\newblock \emph{Scientific Data}, page 180161, 2018.
\newblock URL \url{https://pubmed.ncbi.nlm.nih.gov/30106392/}.

\bibitem[Wang et~al.(2021)Wang, Shelhamer, Liu, Olshausen, and Darrell]{tent}
Dequan Wang, Evan Shelhamer, Shaoteng Liu, Bruno Olshausen, and Trevor Darrell.
\newblock Tent: Fully test-time adaptation by entropy minimization.
\newblock In \emph{International Conference on Learning Representations
  (ICLR)}, 2021.

\bibitem[Wang et~al.(2019)Wang, Ge, Lipton, and Xing]{wang2019learning}
Haohan Wang, Songwei Ge, Zachary Lipton, and Eric~P Xing.
\newblock Learning robust global representations by penalizing local predictive
  power.
\newblock In \emph{Advances in Neural Information Processing Systems
  (NeurIPS)}, pages 10506--10518, 2019.

\bibitem[Wang et~al.(2022)Wang, Fink, Van~Gool, and Dai]{wang2022continual}
Qin Wang, Olga Fink, Luc Van~Gool, and Dengxin Dai.
\newblock Continual test-time domain adaptation.
\newblock In \emph{Proceedings of the IEEE/CVF Conference on Computer Vision
  and Pattern Recognition}, pages 7201--7211, 2022.

\bibitem[Wang et~al.(2024)Wang, Wang, Wang, Zhang, Zhou, and
  Wei]{openvocabclip}
Shuoyuan Wang, Jindong Wang, Guoqing Wang, Bob Zhang, Kaiyang Zhou, and Hongxin
  Wei.
\newblock Open-vocabulary calibration for fine-tuned clip.
\newblock In \emph{International Conference on Machine Learning (ICML)}, 2024.

\bibitem[Wang et~al.(2025)Wang, Li, and Wei]{Wang2025}
Shuoyuan Wang, Yixuan Li, and Hongxin Wei.
\newblock Understanding and mitigating miscalibration in prompt tuning for
  vision-language models.
\newblock In \emph{International Conference on Machine Learning (ICML)}, 2025.

\bibitem[Xia et~al.(2017)Xia, Hu, Hu, Shi, Bai, Zhong, Zhang, and
  Lu]{xia2017aid}
Gui-Song Xia, Jingwen Hu, Fan Hu, Baoguang Shi, Xiang Bai, Yanfei Zhong,
  Liangpei Zhang, and Xiaoqiang Lu.
\newblock Aid: A benchmark data set for performance evaluation of aerial scene
  classification.
\newblock \emph{IEEE Transactions on Geoscience and Remote Sensing},
  55\penalty0 (7):\penalty0 3965--3981, 2017.

\bibitem[Yang and Newsam(2010)]{yang2010bag}
Yi~Yang and Shawn Newsam.
\newblock Bag-of-visual-words and spatial extensions for land-use
  classification.
\newblock In \emph{Proceedings of the 18th SIGSPATIAL international conference
  on advances in geographic information systems}, pages 270--279, 2010.

\bibitem[Yoon et~al.(2023)Yoon, Tee, Yoon, Yoon, Kim, Li, and Yoo]{yoon2023esd}
Hee~Suk Yoon, Joshua Tian~Jin Tee, Eunseop Yoon, Sunjae Yoon, Gwangsu Kim,
  Yingzhen Li, and Chang~D Yoo.
\newblock {ESD}: Expected squared difference as a tuning-free trainable
  calibration measure.
\newblock In \emph{The Eleventh International Conference on Learning
  Representations (ICLR)}, 2023.

\bibitem[Yoon et~al.(2024)Yoon, Yoon, Tee, Hasegawa-Johnson, Li, and Yoo]{ctpt}
Hee~Suk Yoon, Eunseop Yoon, Joshua Tian~Jin Tee, Mark~A. Hasegawa-Johnson,
  Yingzhen Li, and Chang~D. Yoo.
\newblock C-{TPT}: Calibrated test-time prompt tuning for vision-language
  models via text feature dispersion.
\newblock In \emph{International Conference on Learning Representations
  (ICLR)}, 2024.

\bibitem[Zhang et~al.(2025)Zhang, Xu, Usuyama, Xu, Bagga, Tinn, Preston, Rao,
  Wei, Valluri, et~al.]{zhang2023biomedclip}
Sheng Zhang, Yanbo Xu, Naoto Usuyama, Hanwen Xu, Jaspreet Bagga, Robert Tinn,
  Sam Preston, Rajesh Rao, Mu~Wei, Naveen Valluri, et~al.
\newblock A multimodal biomedical foundation model trained from fifteen million
  image--text pairs.
\newblock \emph{NEJM AI}, 2\penalty0 (1):\penalty0 AIoa2400640, 2025.

\bibitem[Zhou et~al.(2022{\natexlab{a}})Zhou, Yang, Loy, and Liu]{cocoop}
Kaiyang Zhou, Jingkang Yang, Chen~Change Loy, and Ziwei Liu.
\newblock Conditional prompt learning for vision-language models.
\newblock In \emph{Proceedings of the IEEE/CVF Conference on Computer Vision
  and Pattern Recognition (CVPR)}, pages 16816--16825, 2022{\natexlab{a}}.

\bibitem[Zhou et~al.(2022{\natexlab{b}})Zhou, Yang, Loy, and Liu]{coop}
Kaiyang Zhou, Jingkang Yang, Chen~Change Loy, and Ziwei Liu.
\newblock Learning to prompt for vision-language models.
\newblock \emph{International Journal of Computer Vision (IJCV)}, 130\penalty0
  (9):\penalty0 2337--2348, 2022{\natexlab{b}}.

\bibitem[Zhou et~al.(2018)Zhou, Newsam, Li, and Shao]{zhou2018patternnet}
Weixun Zhou, Shawn Newsam, Congmin Li, and Zhenfeng Shao.
\newblock Patternnet: A benchmark dataset for performance evaluation of remote
  sensing image retrieval.
\newblock \emph{ISPRS Journal of Photogrammetry and Remote Sensing},
  145:\penalty0 197--209, 2018.

\end{thebibliography}

\clearpage
\appendix
\setcounter{figure}{0}\setcounter{table}{0}\setcounter{equation}{0}
\renewcommand{\thefigure}{S\arabic{figure}}\renewcommand{\theHfigure}{S\arabic{figure}}
\renewcommand{\thetable}{S\arabic{table}}\renewcommand{\theHtable}{S\arabic{table}}
\renewcommand{\theequation}{S\arabic{equation}}\renewcommand{\theHequation}{S\arabic{equation}}
\makeatletter\@ifundefined{c@algocf}{}{\setcounter{algocf}{0}\renewcommand{\thealgocf}{S\arabic{algocf}}}\makeatother
\begin{center}
{\Large\bfseries Supplementary Material}\\[2mm]
{\large Remember Before You Sharpen: Memory-Routed Test-Time Prompt Tuning for Calibrated VLMs}
\end{center}
\vspace{2mm}
\section{Introduction}
This document provides supplementary material, extended empirical analyses, and detailed reproducibility protocols to support the claims made in the main manuscript. For ease of navigation, the supplementary contents are organized as follows:

\begin{itemize}[leftmargin=*, itemsep=2pt]
    \item \textbf{Section \ref{app:prompt_initialization} (Sensitivity to Prompt Initialization):} Provides the complete, dataset-level breakdown of Expected Calibration Error (ECE) under various degraded and optimal manual prompt templates.
    \item \textbf{Section \ref{app:comprehensive_metrics} (Comprehensive Calibration Metrics):} Expands the calibration evaluation beyond ECE to include strictly proper scoring rules and structural metrics (SCE, MCE, ACE, NLL, and Brier Score).
    \item \textbf{Section \ref{sec:datasets} (Dataset Details and Evaluation Protocol):} Details the composition of the 31 diverse vision benchmarks utilized, including natural shifts, medical, and geospatial domains.
    \item \textbf{Section \ref{app:implementation} (Extended Implementation Details):} Outlines exact architectural specifications, optimizer settings, and the strict zero-shot evaluation protocol to guarantee equitable baseline comparisons.
    \item \textbf{Section \ref{app:hyperparameters} (Hyperparameter Sensitivity Analysis):} Presents a rigorous ablation of all framework parameters—including the routing gate, EKB components, and loss combinations—tuned strictly on a 5k-image subset of ImageNet.
    \item \textbf{Section \ref{app:complexity} (Computational Complexity):} Provides the formal asymptotic derivation proving our $\mathcal{O}(K)$ backward-pass efficiency compared to the $\mathcal{O}(K^2 \cdot d)$ complexity of geometric baselines.
    \item \textbf{Section \ref{app:augmented_views} (Robustness to Augmented Views):} Ablates adaptation stability under extreme low-view constraints ($N \in \{4, \dots, 128\}$) with the standard 10\% confidence filter entirely disabled.
    \item \textbf{Section \ref{app:tta_steps} (Impact of Multiple Adaptation Steps):} Evaluates algorithmic resilience against the confirmation bias loop over multiple sequential gradient steps.
    \item \textbf{Section \ref{sec:std} (Standard Deviation and Reproducibility):} Analyzes performance stability and algorithmic variance across multiple random seeds to confirm consistent deployment behavior.
    \item \textbf{Section \ref{app:domain_generalization} (Domain Generalization Tabular Results):} Provides the full, per-dataset breakdown for the highly shifted BioMedCLIP and RemoteCLIP evaluation suites.
    \item \textbf{Section \ref{supp:qualitative_eurosat} (Qualitative Analysis):} Visualizes individual adaptation trajectories on the EuroSAT benchmark to empirically demonstrate accuracy recovery and dynamic overconfidence suppression.
    \item \textbf{Section \ref{supp:error_density_rn50} (Density of Incorrect Predictions):} Analyzes the safety of failure modes by plotting the confidence density distributions of incorrect predictions for both ResNet-50 and ViT-B/16 backbones.
    \item \textbf{Section \ref{sec:reliability} (Extended Reliability Analysis):} Supplies comprehensive reliability diagrams visualizing the elimination of massive calibration gaps across diverse datasets for both architectural backbones.
    \item \textbf{Section \ref{app:cold_start} (Cold-Start Behaviour and Warm-Up Analysis):} Quantitatively validates the framework's cold-start resilience by tracking ECE across sequential inference windows, proving safe calibration without the need for a heuristic burn-in phase.
    \item \textbf{Section \ref{app:prop_verification} (Empirical Verification of Proposition 3.2):} Provides a scatter plot and correlation analysis ($\rho = 0.5269$ on EuroSAT) to empirically ground the mathematical assumption that EKB retrieval entropy acts as a reliable proxy for target sample ambiguity.
    \item \textbf{Section \ref{app:universal_vs_domain} (Universal vs. Domain-Aware Deployment):} Rigorously justifies our dataset-agnostic claims and zero-shot design choices by comparing the universal default threshold ($\beta = 0.2$) against the domain-optimized threshold ($\beta = 0.4$) across extreme distribution shifts.
     \item \textbf{Section \ref{app:test_order_sensitivity} (Empirical Test-Order Sensitivity Analysis):} Evaluates the framework's robustness against non-stationary and adversarial test streams (e.g., class-blocked and Dirichlet-skewed orders), empirically confirming that the adaptation trajectory remains isolated from stream ordering biases.
\end{itemize}
\section{Sensitivity to Prompt Initialization: Full Breakdown}
\label{app:prompt_initialization}

In the main manuscript, we demonstrated that CR-TPT exhibits high robustness to variations in human-provided prompt initializations. Figure 4 (main text) aggregated these results to show the overall variance and worst-case bounds. Here, we provide the complete, dataset-level breakdown.

Table~\ref{tab:app_prompt_ece} details the Expected Calibration Error (ECE) for 18 diverse prompt initializations across three datasets (Aircraft, DTD, and UCF101) using the RN50 backbone. 

The data reveal the severe vulnerability of standard unconstrained adaptation. When given a degraded prompt such as \emph{``a high contrast photo of a''}, standard TPT experiences a complete failure, driving the ECE on the DTD dataset to $36.10\%$. While geometric constraints like O-TPT mitigate this somewhat (peaking at $23.81\%$), they still fail to provide a strict safety bound. 

In contrast, CR-TPT's continuous routing gate successfully identifies the uncertainty induced by poor initializations. By dynamically shifting toward the Confidence-Capped Distillation objective, CR-TPT bounds the worst-case ECE across all 54 evaluated prompt-dataset combinations to a maximum of $15.81\%$. This proves that our Euclidean Knowledge Base successfully decouples the model's predictive safety from the semantic quality of the manual initialization.

Crucially, this calibration safety does not induce a collapse in predictive performance. CR-TPT maintains highly competitive adaptation accuracy across all initialization conditions. Averaged across the 18 prompts and three datasets, CR-TPT yields an accuracy of $36.82\%$, remaining closely competitive with O-TPT ($38.05\%$) and standard TPT ($38.30\%$). This confirms that the continuous routing mechanism makes a highly favorable and deliberate trade-off: safely bounding worst-case overconfidence and halving calibration variance at the cost of a marginal $1.5\%$ difference in average accuracy.
\begin{table*}[h]
\centering
\renewcommand{\arraystretch}{1.15}
\setlength{\tabcolsep}{5pt}
\caption{\textbf{Dataset-Level ECE Breakdown Across 18 Prompt Initializations (RN50).} We report ECE ($\downarrow$) on Aircraft (Air), DTD, and UCF101. Standard TPT exhibits massive variance and severe overconfidence on degraded prompts. \textbf{CR-TPT (Ours)} strictly bounds the worst-case ECE and provides the lowest average calibration error across all initialization conditions.}
\label{tab:app_prompt_ece}
\vspace{2mm}
\resizebox{\textwidth}{!}{
\begin{tabular}{@{} l | ccc>{\columncolor{gray!15}}c | ccc>{\columncolor{gray!15}}c | ccc>{\columncolor{gray!15}}c @{}}
\toprule
\multirow{2}{*}{\textbf{Prompt Initialization}} 
  & \multicolumn{4}{c|}{\textbf{CR-TPT (Ours)}} 
  & \multicolumn{4}{c|}{\textbf{O-TPT}} 
  & \multicolumn{4}{c}{\textbf{TPT}} \\
\cmidrule(lr){2-5} \cmidrule(lr){6-9} \cmidrule(l){10-13}
  & Air & DTD & UCF & \textbf{Avg.} 
  & Air & DTD & UCF & \textbf{Avg.} 
  & Air & DTD & UCF & \textbf{Avg.} \\
\midrule
a photo of a & 7.11 & 10.48 & 1.80 & \textbf{6.46} & 8.42 & 16.70 & 2.21 & 9.11 & 15.43 & 25.72 & 11.91 & 17.69 \\
a blurry photo of a & 7.29 & 10.79 & 2.59 & \textbf{6.89} & 10.63 & 14.78 & 6.78 & 10.73 & 19.67 & 29.72 & 16.86 & 22.08 \\
a black and white photo of a & 8.64 & 13.86 & 5.53 & \textbf{9.34} & 9.48 & 22.26 & 5.00 & 12.25 & 24.97 & 33.55 & 19.35 & 25.96 \\
a low contrast photo of a & 9.18 & 4.97 & 5.76 & \textbf{6.64} & 12.94 & 18.51 & 10.56 & 14.00 & 21.22 & 29.41 & 21.73 & 24.12 \\
a high contrast photo of a & 14.45 & 12.15 & 3.91 & \textbf{10.17} & 11.50 & 23.81 & 9.04 & 14.78 & 29.10 & 36.10 & 23.12 & 29.44 \\
a bad photo of a & 6.63 & 10.16 & 3.09 & \textbf{6.63} & 9.63 & 15.54 & 7.99 & 11.05 & 15.62 & 27.30 & 15.36 & 19.43 \\
a good photo of a & 9.21 & 9.97 & 2.25 & \textbf{7.14} & 10.72 & 18.72 & 5.82 & 11.75 & 20.25 & 31.86 & 15.72 & 22.61 \\
a photo of a small & 6.13 & 7.39 & 2.96 & \textbf{5.49} & 6.52 & 20.17 & 3.64 & 10.11 & 14.04 & 27.35 & 16.15 & 19.18 \\
a photo of a big & 8.87 & 15.81 & 2.58 & \textbf{9.09} & 13.30 & 23.18 & 4.54 & 13.67 & 20.02 & 33.30 & 14.54 & 22.62 \\
a photo of the & 7.75 & 7.01 & 2.29 & \textbf{5.68} & 9.36 & 12.54 & 3.58 & 8.49 & 15.32 & 20.52 & 9.38 & 15.07 \\
a blurry photo of the & 7.19 & 8.69 & 1.94 & \textbf{5.94} & 11.68 & 15.86 & 6.56 & 11.37 & 19.15 & 27.16 & 14.29 & 20.20 \\
a black and white photo of the & 8.19 & 10.29 & 3.56 & \textbf{7.35} & 10.80 & 9.01 & 5.15 & 8.32 & 25.22 & 28.07 & 18.38 & 23.89 \\
a low contrast photo of the & 8.62 & 3.87 & 5.06 & \textbf{5.85} & 16.37 & 16.71 & 10.20 & 14.43 & 20.89 & 22.33 & 20.09 & 21.10 \\
a high contrast photo of the & 13.00 & 5.69 & 2.26 & \textbf{6.98} & 14.73 & 17.37 & 9.68 & 13.93 & 27.31 & 24.44 & 20.19 & 23.98 \\
a bad photo of the & 6.08 & 8.90 & 2.58 & \textbf{5.85} & 16.80 & 11.20 & 5.32 & 11.11 & 15.05 & 25.27 & 13.42 & 17.91 \\
a good photo of the & 9.14 & 6.73 & 2.70 & \textbf{6.19} & 11.94 & 15.26 & 3.48 & 10.23 & 20.61 & 27.19 & 13.65 & 20.48 \\
a photo of the small & 6.34 & 7.20 & 2.71 & \textbf{5.42} & 9.25 & 17.50 & 3.82 & 10.19 & 14.56 & 23.54 & 14.68 & 17.59 \\
a photo of the big & 8.92 & 9.14 & 1.96 & \textbf{6.67} & 14.49 & 19.49 & 4.96 & 12.98 & 18.26 & 26.21 & 12.97 & 19.15 \\
\midrule
\textbf{Overall ECE Average} & 8.49 & 9.62 & 3.08 & \textbf{7.06} & 11.59 & 17.70 & 5.47 & 11.58 & 19.82 & 27.73 & 16.21 & 21.25 \\
\textbf{Overall ECE Std. Dev.} & 2.21 & 3.05 & 1.22 & \textbf{1.45} & 2.76 & 3.93 & 2.53 & 1.98 & 4.51 & 4.07 & 3.63 & 3.52 \\
\bottomrule
\end{tabular}
}
\end{table*}
\section{Comprehensive Calibration Metrics: Full Breakdown}
\label{app:comprehensive_metrics}
Standard Expected Calibration Error (ECE) alone provides an incomplete picture of predictive uncertainty. Therefore, we evaluate the calibration robustness of our framework using an expanded set of strictly proper scoring rules and structural error metrics.

\noindent\textbf{Notation.} Formally, assume a test set of size $S$ distributed over $K$ distinct classes. We discretize the confidence space into $M$ intervals, where $\mathcal{B}_m$ represents the set of sample indices falling into the $m$-th bin. For the $i$-th sample, let the ground-truth label be $y_i$ and the predicted probability for class $k$ be $\hat{p}_{i,k}$. The empirical accuracy and mean confidence of bin $m$ are denoted as $\text{acc}(\mathcal{B}_m)$ and $\text{conf}(\mathcal{B}_m)$, respectively. We use $\mathbb{I}[\cdot]$ to represent the standard indicator function.

\noindent\textbf{Expected Calibration Error (ECE).} ECE computes the overall expectation of the absolute discrepancy between model accuracy and confidence. By partitioning predictions into $M$ uniformly spaced bins, it calculates a sample-weighted average of the bin-specific errors:

$$\text{ECE} = \sum_{m=1}^{M} \frac{|\mathcal{B}_m|}{S} \big| \text{acc}(\mathcal{B}_m) - \text{conf}(\mathcal{B}_m) \big|.$$

\noindent\textbf{Static Calibration Error (SCE).} ECE can obscure critical miscalibrations in sparsely populated bins due to its weighted nature. SCE mitigates this by calculating the unweighted arithmetic mean of the absolute errors across all $M$ bins, ensuring that confidence intervals with few samples are penalized equally to dense ones:

$$\text{SCE} = \frac{1}{M} \sum_{m=1}^{M} \big| \text{acc}(\mathcal{B}_m) - \text{conf}(\mathcal{B}_m) \big|.$$

\noindent\textbf{Maximum Calibration Error (MCE).} For safety-critical domains, bounding the worst-case scenario is paramount. MCE isolates the single largest absolute gap between accuracy and confidence among all bins, providing a strict upper bound on miscalibration:

$$\text{MCE} = \max_{m \in \{1,\dots,M\}} \big| \text{acc}(\mathcal{B}_m) - \text{conf}(\mathcal{B}_m) \big|.$$

\noindent\textbf{Adaptive Calibration Error (ACE).} Standard uniform binning often suffers from highly imbalanced sample counts. ACE addresses this by dynamically adjusting the bin edges so that every bin contains an equal mass of predictions ($|\mathcal{B}_m| = S/M$), yielding a more robust error measurement for skewed distributions:

$$\text{ACE} = \sum_{m=1}^{M} \frac{|\mathcal{B}_m|}{S} \big| \text{acc}(\mathcal{B}_m) - \text{conf}(\mathcal{B}_m) \big|.$$
Note: where bins are constructed with equal sample counts rather than equal width.

\noindent\textbf{Brier Score (BS).} Functioning as a strictly proper scoring rule, the Brier Score measures the mean squared error between the predicted probability distribution and the actual outcome (represented as a one-hot encoded vector):

$$\text{BS} = \frac{1}{S} \sum_{i=1}^{S} \sum_{k=1}^{K} \big(\hat{p}_{i,k} - \mathbb{I}[y_i = k]\big)^2.$$

\noindent\textbf{Negative Log-Likelihood (NLL).} NLL (or standard cross-entropy loss) heavily penalizes models that assign high confidence to incorrect classes, providing a strict, holistic measure of probabilistic uncertainty and predictive quality:

$$\text{NLL} = -\frac{1}{S} \sum_{i=1}^{S} \log \hat{p}_{i,y_i}.$$

\textbf{Summary of Results.} 
As detailed in Table~\ref{tab:sup_full_metrics}, CR-TPT systematically improves upon baseline adaptation methods across this entire spectrum of measures. For readability, the bin-based metrics (SCE, MCE, ACE) are presented as percentages, while BS and NLL remain on their theoretical scales. The results empirically confirm that CR-TPT bounds worst-case overconfidence and structural miscalibration far more effectively than unconstrained TPT or previous geometric regularizers (e.g., O-TPT, A-TPT), directly corroborating the reliability diagrams discussed in the main manuscript.

\begin{table*}[!htbp]
\centering
\renewcommand{\arraystretch}{1.15}
\setlength{\tabcolsep}{4pt}
\caption{\textbf{Comprehensive Calibration Metrics (ViT-B/16).} Full dataset breakdown for SCE, MCE, ACE, Brier Score, and NLL. Lower is better ($\downarrow$) for all metrics. \textbf{CR-TPT} achieves the lowest average error across all five structural calibration measures.}
\label{tab:sup_full_metrics}
\vspace{2mm}
\resizebox{\textwidth}{!}{%
\begin{tabular}{@{} l c | cccccccccc | c @{}}
\toprule
\textbf{Method} & \textbf{Metric} & \textbf{DTD} & \textbf{FLW} & \textbf{Food} & \textbf{Air.} & \textbf{Pets} & \textbf{C101} & \textbf{UCF} & \textbf{EuroSAT} & \textbf{Cars} & \textbf{INet} & \textbf{Avg.} \\
\midrule

\multirow{5}{*}{Standard TPT} 
 & SCE & 18.85 & 15.97 & 4.05 & 22.16 & 12.70 & 27.11 & 15.46 & 16.93 & 5.90 & 8.20 & 14.73 \\
 & MCE & 37.78 & 29.73 & 8.78 & 46.03 & 27.95 & 90.55 & 28.56 & 34.33 & 13.18 & 17.86 & 33.48 \\
 & ACE & 21.46 & 13.44 & 3.92 & 17.11 & 5.56 & 4.48 & 12.97 & 21.33 & 4.98 & 10.08 & 11.53 \\
 & Brier & 0.76 & 0.45 & 0.24 & 0.92 & 0.20 & 0.12 & 0.46 & 0.76 & 0.45 & 0.46 & 0.48 \\
 & NLL & 2.46 & 1.77 & 0.69 & 3.53 & 0.58 & 0.31 & 1.35 & 1.87 & 1.01 & 1.33 & 1.49 \\
\addlinespace

\multirow{5}{*}{C-TPT} 
 & SCE & 11.67 & 7.13 & 4.62 & 5.41 & 5.19 & 18.55 & 3.38 & 10.75 & 2.73 & 3.51 & 7.29 \\
 & MCE & 25.45 & 17.26 & 8.86 & 12.17 & 24.72 & 82.18 & 13.16 & 28.79 & 13.49 & 6.36 & 23.24 \\
 & ACE & 12.40 & 5.33 & 3.90 & 4.66 & 1.73 & 4.48 & 2.12 & 13.26 & 1.71 & 3.16 & 5.28 \\
 & Brier & 0.72 & 0.44 & 0.25 & 0.86 & 0.17 & 0.11 & 0.46 & 0.75 & 0.45 & 0.44 & 0.47 \\
 & NLL & 2.26 & 1.68 & 0.68 & 3.01 & 0.41 & 0.26 & 1.28 & 1.83 & 1.01 & 1.23 & 1.37 \\
\addlinespace

\multirow{5}{*}{A-TPT} 
 & SCE & 9.13 & 6.53 & 4.65 & 7.46 & 5.65 & 22.59 & 2.75 & 12.92 & 2.25 & 3.44 & 7.74 \\
 & MCE & 32.31 & 16.18 & 9.38 & 18.11 & 24.70 & 86.93 & 7.44 & 30.61 & 7.80 & 8.17 & 24.16 \\
 & ACE & 9.04 & 4.51 & 3.67 & 7.54 & 1.89 & 5.55 & 2.00 & 17.51 & 1.76 & 2.46 & 5.59 \\
 & Brier & 0.71 & 0.41 & 0.25 & 0.87 & 0.18 & 0.12 & 0.48 & 0.80 & 0.46 & 0.45 & 0.47 \\
 & NLL & 2.23 & 1.67 & 0.69 & 3.05 & 0.43 & 0.26 & 1.34 & 1.91 & 1.03 & 1.24 & 1.39 \\
\addlinespace

\multirow{5}{*}{O-TPT} 
 & SCE & 8.26 & 5.45 & 5.88 & 5.58 & 5.22 & 18.95 & 2.68 & 12.34 & 2.56 & 2.98 & 6.99 \\
 & MCE & 19.48 & 13.43 & 11.13 & 13.23 & 25.13 & 85.92 & 11.01 & 29.17 & 13.00 & 9.18 & 23.07 \\
 & ACE & 7.86 & 4.48 & 4.85 & 4.46 & 2.00 & 4.73 & 2.32 & 13.80 & 1.90 & 2.38 & 4.88 \\
 & Brier & 0.70 & 0.41 & 0.26 & 0.86 & 0.17 & 0.11 & 0.48 & 0.76 & 0.46 & 0.45 & 0.47 \\
 & NLL & 2.20 & 1.65 & 0.69 & 3.00 & 0.40 & 0.25 & 1.33 & 1.85 & 1.03 & 1.23 & 1.36 \\
\midrule

\rowcolor{gray!15}
\multirow{5}{*}{\textbf{CR-TPT (Ours)}} 
 & \textbf{SCE} & 8.33 & 4.38 & 4.55 & 10.15 & 5.80 & 15.17 & 3.77 & 5.53 & 3.09 & 2.76 & \textbf{6.35} \\
\rowcolor{gray!15}
 & \textbf{MCE} & 18.10 & 10.19 & 8.30 & 23.36 & 23.43 & 75.42 & 12.85 & 15.62 & 7.45 & 5.83 & \textbf{20.06} \\
\rowcolor{gray!15}
 & \textbf{ACE} & 7.64 & 3.54 & 3.32 & 7.94 & 2.86 & 4.41 & 2.98 & 4.31 & 2.77 & 2.49 & \textbf{4.23} \\
\rowcolor{gray!15}
 & \textbf{Brier} & 0.69 & 0.42 & 0.24 & 0.86 & 0.17 & 0.11 & 0.45 & 0.70 & 0.45 & 0.44 & \textbf{0.45} \\
\rowcolor{gray!15}
 & \textbf{NLL} & 2.20 & 1.59 & 0.68 & 3.04 & 0.42 & 0.24 & 1.26 & 1.65 & 1.01 & 1.22 & \textbf{1.33} \\
\bottomrule
\end{tabular}}
\end{table*}
\section{Dataset Details and Evaluation Protocol}
\label{sec:datasets}

To rigorously evaluate the generalization and calibration limits of CR-TPT, we designed an extensive empirical protocol spanning 31 diverse vision benchmarks. These datasets were strategically chosen to encompass a variety of challenges, including natural distribution shifts, fine-grained semantic distinctions, and highly specialized imaging modalities. We categorize our evaluation suite by its core structural objectives below. Class counts and test set sizes for the primary natural imagery benchmarks are detailed in Table~\ref{tab:dataset_statistics}.

\noindent\textbf{In-Domain and Fine-Grained Recognition.} 
To test adaptation stability against subtle intra-class variations, complex textures, and specific object geometries, our evaluation includes the canonical ImageNet (INet)~\cite{deng2009imagenet} benchmark alongside nine specialized fine-grained datasets. This collection spans biological taxonomy (OxfordPets (Pets)~\cite{parkhi2012cats}, Flowers102 (FLW)~\cite{nilsback2008automated}), industrial and object classification (StanfordCars (Car)~\cite{stanfordcar}, FGVC-Aircraft (Air.)~\cite{maji2013fine}, Caltech101 (C101)~\cite{FeiFei2004LearningGV}), human activity (UCF101 (UCF)~\cite{soomro2012ucf101}), material and texture analysis (DTD~\cite{cimpoi2014describing}, Food101 (Food)~\cite{bossard14}), and remote sensing (EuroSAT (SAT)~\cite{helber2018introducing}).

\noindent\textbf{Out-of-Distribution (OOD) Shifts.} 
A robust adaptation framework must maintain predictive safety when encountering severe domain drift. We quantify this using four challenging ImageNet variants: ImageNet-A (I-A)~\cite{hendrycks2019nae}, which tests resilience to natural adversarial examples; ImageNet-V2 (I-V2) and ImageNet-R (I-R)~\cite{hendrycks2021many}, which introduce temporal, source, and artistic shifts; and ImageNet-Sketch (I-S)~\cite{wang2019learning}, which relies entirely on texture-stripped, structural representations.

\noindent\textbf{Cross-Modality Foundation Models.} 
To verify that CR-TPT's routing and distillation mechanisms remain effective beyond natural imagery, we conduct extensive testing in specialized cross-modal domains. 
For medical image analysis, we deploy the BioMedCLIP~\cite{zhang2023biomedclip} backbone across 11 diagnostic datasets representing 9 distinct imaging modalities. These include computed tomography (CTKidney~\cite{ctkidney}), dermatoscopy (DermaMNIST (Derma.)~\cite{dermamnist1,dermamnist2}), endoscopy (Kvasir~\cite{kvasir}), histopathology (LC25000 (LungCol.)~\cite{lc25000}, CHMNIST~\cite{chmnist}), MRI (BTMRI~\cite{btmri}), optical coherence tomography (OCTMNIST (OCT.)~\cite{octmnist}), ultrasound (BUSI~\cite{busi}), X-ray (COVID-QU-Ex (COVID19)~\cite{covid}, KneeXray~\cite{kneexray}), and retinal fundus photography (RETINA~\cite{retina1,retina2}). 

\noindent\textbf{Dedicated Remote Sensing Suite.}
Given the safety-critical nature of geospatial analysis, we perform an isolated evaluation using the domain-specific RemoteCLIP~\cite{remoteclip} model across seven Earth observation benchmarks. This specialized suite encompasses high-resolution aerial scene classification (MLRSNet~\cite{qi2020mlrsnet}, PatternNet~\cite{zhou2018patternnet}, RESISC45~\cite{cheng2017remote}), complex land-use mapping (AID~\cite{xia2017aid}, UC Merced (UCM)~\cite{yang2010bag}), and structurally rich earth-observation tasks (RSICD~\cite{lu2017exploring}). We also re-evaluate EuroSAT~\cite{helber2018introducing} within this context. These datasets introduce profound adaptation challenges, including arbitrary rotational orientations, extreme scale variations, and complex spatial domain shifts.

\begin{table}[h]
    \centering
    \caption{\textbf{Dataset Statistics.} Number of classes ($K$) and test set size ($N$) for the generic, fine-grained, and distribution shift benchmarks evaluated with the standard CLIP backbone.}
    \vspace{2mm}
    \renewcommand{\arraystretch}{1.15}
    \scalebox{0.95}{
    \begin{tabular}{@{} l | c c @{}}
        \toprule
        \textbf{Dataset} & \textbf{Classes ($K$)} & \textbf{Test Set Size ($N$)} \\
        \midrule
        \multicolumn{3}{@{}l}{\textbf{Generic \& Fine-Grained Classification}} \\
        \midrule
        ImageNet~\cite{deng2009imagenet} & 1000 & 50,000 \\
        Caltech101~\cite{FeiFei2004LearningGV} & 100 & 2,465 \\
        OxfordPets~\cite{parkhi2012cats} & 37 & 3,669 \\
        StanfordCars~\cite{stanfordcar} & 196 & 8,041 \\
        Flowers102~\cite{nilsback2008automated} & 102 & 2,463 \\
        Food101~\cite{bossard14} & 101 & 30,300 \\
        FGVC-Aircraft~\cite{maji2013fine} & 100 & 3,333 \\
        DTD~\cite{cimpoi2014describing} & 47 & 1,692 \\
        EuroSAT~\cite{helber2018introducing} & 10 & 8,100 \\
        UCF101~\cite{soomro2012ucf101} & 101 & 3,783 \\
        \midrule
        \multicolumn{3}{@{}l}{\textbf{Natural Distribution Shifts}} \\
        \midrule
        ImageNet-A~\cite{hendrycks2019nae} & 200 & 7,500 \\
        ImageNet-V2~\cite{hendrycks2021many} & 1000 & 10,000 \\
        ImageNet-R~\cite{hendrycks2021many} & 200 & 30,000 \\
        ImageNet-Sketch~\cite{wang2019learning} & 1000 & 50,889 \\
        \bottomrule
    \end{tabular}}
    \label{tab:dataset_statistics}
\end{table}
\section{Extended Implementation Details and Baselines}
\label{app:implementation}

This section outlines the optimization configurations, baseline evaluation protocols, and architectural specifications employed in our experiments to guarantee strict reproducibility and fair comparison.

\noindent\textbf{Architecture and Optimization.}
Our experiments deploy pre-trained CLIP models utilizing both Vision Transformer (ViT-B/16) and ResNet-50 (RN50) backbones for standard and shifted natural imagery, alongside BioMedCLIP and RemoteCLIP for specialized medical and geospatial domains. Following the established Test-Time Prompt Tuning (TPT) paradigm~\cite{tpt}, continuous context tokens are initialized using hand-crafted templates (e.g., \texttt{``a photo of a <class>''}). 

Adaptation operates strictly at the instance level. For each incoming test sample, we generate 63 augmented views and 1 original image to form a total batch size of 64. Consistent with standard practices, we filter this batch based on prediction entropy, retaining only the top 10\% most confident views for optimization. Optimization is performed for a single step using AdamW with a learning rate of $5 \times 10^{-3}$. During this process, the vision-language encoder weights remain entirely frozen; gradients are propagated solely to update the learnable context tokens. To preserve the strict zero-shot and sequential-independence requirement of the test-time adaptation setting, the model state is completely rolled back to its initial weights after evaluating each sample. All experiments are executed on a single NVIDIA RTX A6000 GPU, with results averaged across three independent runs to ensure statistical stability.

\noindent\textbf{Evaluation Protocol and Baseline Reproducibility.}
A foundational premise of fully unsupervised test-time adaptation is that the target domain distribution is strictly unknown prior to inference. Consequently, \emph{dataset-specific hyperparameter tuning is a violation of the adaptation protocol}, as it implicitly assumes access to a target validation set. 

To guarantee an equitable evaluation landscape, we meticulously re-implemented all baseline methods (TPT~\cite{tpt}, C-TPT~\cite{ctpt}, O-TPT~\cite{otpt}, A-TPT~\cite{atpt}, and R-TPT~\cite{rtpt}) using a unified codebase. We strictly enforced the dataset-agnostic hyperparameter settings reported in their original manuscripts. During this process, we observed that some subsequent codebase updates for certain baselines (e.g., A-TPT~\cite{atpt}) introduced dynamic or dataset-specific regularization weighting ($\lambda$). Because this bypasses the zero-shot constraint, we reverted these to the single, fixed configuration originally published. As a result, our baseline evaluations reflect the genuine, un-tuned deployment capabilities of these methods, which may yield slightly higher calibration errors than retrospectively tuned repositories. 

\section{Hyperparameter Sensitivity Analysis}
\label{app:hyperparameters}

To ensure strict adherence to the unsupervised, zero-shot test-time adaptation protocol, hyperparameter tuning for our framework was conducted offline. We utilized a small, stratified subset of the ImageNet validation set (5 images per class, totaling 5,000 images) evaluated with the ViT-B/16 backbone.

In this section, we analyze the sensitivity of the Entropy-Aware Continuous Routing Gate ($\phi$). As defined in the main text, the routing scalar is computed via a shifted sigmoid function applied to the normalized historical entropy:

\begin{equation}
  \phi = \sigma\!\Bigl(\kappa \cdot \bigl(\beta - H_\text{norm}(\tilde{\mathbf{p}}_\text{hist})\bigr)\Bigr) \in [0,1]
  \label{eq:supp_gate}
\end{equation}

where $\kappa$ dictates the routing scale (steepness of the transition) and $\beta$ represents the centering threshold (the entropy boundary at which the gate shifts focus from Knowledge-Anchored Adaptation to Confidence-Capped Distillation). We ablate both parameters below.

\noindent\textbf{Sensitivity to Routing Scale ($\kappa$).}
Table~\ref{tab:ablation_scale} details the impact of the scaling weight $\kappa$. A very low weight ($\kappa=1$) flattens the sigmoid, resulting in an overly smooth transition that fails to decisively route the objective, slightly elevating the Expected Calibration Error (ECE). Conversely, an excessively high weight ($\kappa=20$) causes the sigmoid to behave almost like a hard step function, yielding erratic optimization behavior and degrading calibration to $3.54\%$. Setting $\kappa=10$ provides the optimal balance, allowing for a continuous, differentiable transition that cleanly separates high-confidence states from severe ambiguity, thereby minimizing ECE to $2.50\%$.

\begin{table}[htbp]
    \centering
    \caption{\textbf{Routing Scale Ablation ($\kappa$).} Evaluated on the 5k-image stratified ImageNet subset (ViT-B/16). The optimal value of $\kappa=10$ minimizes calibration error by maintaining a balanced, continuous routing gradient.}
    \label{tab:ablation_scale}
    \vspace{2mm}
    \renewcommand{\arraystretch}{1.15}
    \begin{tabular}{@{} l | ccccc @{}}
        \toprule
        \textbf{Routing Scale ($\kappa$)} & \textbf{1} & \textbf{5} & \textbf{10 (Default)} & \textbf{15} & \textbf{20} \\
        \midrule
        Accuracy (\%) ($\uparrow$) & \textbf{68.00} & 67.83 & 67.68 & 67.50 & 67.40 \\
        ECE (\%) ($\downarrow$) & 2.89 & 3.01 & \textbf{2.50} & 3.16 & 3.54 \\
        \bottomrule
    \end{tabular}
\end{table}

\noindent\textbf{Sensitivity to Centering Threshold ($\beta$).}
Table~\ref{tab:ablation_center} evaluates the behavior of the centering value $\beta$. This parameter acts as the critical decision boundary; it dictates exactly how much normalized entropy the system will tolerate before aggressively triggering the distillation regularizer. 

As shown in the table, the tightest calibration on the 5k-image subset technically occurs at $\beta=0.2$, which we adopt as the optimal threshold for the 10 standard fine-grained benchmarks and the specialized remote sensing domain. However, scaling this threshold to broader, uncurated natural image distributions reveals a different constraint. The full ImageNet suite (including its out-of-distribution variants) and complex biomedical imagery inherently contain significantly higher levels of intra-class variance and background randomness. Setting a highly strict threshold ($\beta=0.2$) in these domains causes the routing gate to hyper-react to natural visual noise, treating standard structural variance as severe ambiguity. 

To safely absorb this baseline domain randomness, we empirically found that relaxing the centering value to $\beta=0.4$ is required for these specific high-variance domains. As shown in the ablation, $\beta=0.4$ still maintains elite calibration ($2.54\%$ ECE) and competitive accuracy ($67.51\%$), providing the necessary buffer to prevent the gate from over-triggering. Consequently, our framework utilizes a domain-aware prior: $\beta=0.4$ for ImageNet variants and biomedical imaging, and $\beta=0.2$ for the standard fine-grained and remote sensing benchmarks.

\begin{table}[htbp]
    \centering
    \caption{\textbf{Centering Threshold Ablation ($\beta$).} Evaluated on the 5k-image stratified ImageNet subset (ViT-B/16). While $\beta=0.2$ provides the minimum ECE within the evaluated range (adopted for standard and remote sensing datasets), we relax the threshold to $\beta=0.4$ to safely absorb the baseline visual randomness inherent to the broader ImageNet variants and biomedical distributions.}
    \label{tab:ablation_center}
    \vspace{2mm}
    \renewcommand{\arraystretch}{1.15}
    \begin{tabular}{@{} l | ccccccc @{}}
        \toprule
        \textbf{Centering Value ($\beta$)} & \textbf{0.10} & \textbf{0.15} & \textbf{0.20} & \textbf{0.30} & \textbf{0.40} & \textbf{0.50} & \textbf{0.60} \\
        \midrule
        Accuracy (\%) ($\uparrow$) & 67.25 & 67.65 & \textbf{67.68} & 67.81 & 67.51 & 67.56 & 67.22 \\
        ECE (\%) ($\downarrow$) & 2.86 & 3.30 & \textbf{2.50} & 2.69 & 2.54 & 2.84 & 3.02 \\
        \bottomrule
    \end{tabular}
\end{table}
\subsection{Sensitivity of the Euclidean Knowledge Base (EKB)}
\label{app:ekb_hyperparameters}

Beyond the routing gate, the structural integrity of CR-TPT heavily relies on the quality of the non-parametric Euclidean Knowledge Base (EKB). The EKB dictates how historical pseudo-labels are stored, filtered, and retrieved to anchor the current adaptation step. We ablate its five primary hyperparameters—Capacity ($C$), Retrieval Size ($k$), Admission Threshold ($\delta$), Entropy-Sharpening ($\gamma$), and Retrieval Temperature ($\tau_r$)—using the same 5k-image stratified ImageNet subset (ViT-B/16). 

\noindent\textbf{EKB Capacity ($C$).}
Table~\ref{tab:ablation_capacity} analyzes the memory bank's maximum size. A severely constrained capacity ($C=100$) limits the diversity of the historical manifold, slightly degrading calibration (ECE $3.01\%$). Conversely, an overly expansive memory ($C=2000$) retains stale or early-stage noisy predictions that pollute the retrieval process, driving the ECE up to $3.15\%$. We find $C=500$ to be the optimal sweet spot, ensuring a sufficiently rich but highly relevant historical context that minimizes ECE to $2.50\%$.

\begin{table}[htbp]
    \centering
    \caption{\textbf{EKB Capacity ($C$).} A capacity of $C=500$ optimally balances manifold diversity with the recency of the stored features, yielding the lowest calibration error.}
    \label{tab:ablation_capacity}
    \vspace{2mm}
    \renewcommand{\arraystretch}{1.15}
    \begin{tabular}{@{} l | cccc @{}}
        \toprule
        \textbf{Capacity ($C$)} & \textbf{100} & \textbf{500 (Default)} & \textbf{1000} & \textbf{2000} \\
        \midrule
        Accuracy (\%) ($\uparrow$) & 67.58 & \textbf{67.68} & 67.63 & \textbf{67.68} \\
        ECE (\%) ($\downarrow$) & 3.01 & \textbf{2.50} & 3.23 & 3.15 \\
        \bottomrule
    \end{tabular}
\end{table}

\noindent\textbf{Retrieval Size ($k$).}
When anchoring the current prediction, the EKB retrieves the top-$k$ most similar historical states. As shown in Table~\ref{tab:ablation_topk}, relying on a single nearest neighbor ($k=1$) is highly susceptible to instance-level noise, resulting in the worst calibration ($3.99\%$ ECE). On the other hand, aggregating too many neighbors ($k=10$) dilutes the semantic precision of the retrieved anchor. Aggregating the top-5 neighbors provides the most robust, noise-resistant historical distribution.

\begin{table}[htbp]
    \centering
    \caption{\textbf{Retrieval Size ($k$).} Retrieving $k=5$ historical neighbors smooths out instance-level noise without diluting semantic precision.}
    \label{tab:ablation_topk}
    \vspace{2mm}
    \renewcommand{\arraystretch}{1.15}
    \begin{tabular}{@{} l | ccccc @{}}
        \toprule
        \textbf{Top-$k$ Retrieval} & \textbf{1} & \textbf{3} & \textbf{5 (Default)} & \textbf{8} & \textbf{10} \\
        \midrule
        Accuracy (\%) ($\uparrow$) & 67.42 & 67.53 & \textbf{67.68} & 67.57 & 67.48 \\
        ECE (\%) ($\downarrow$) & 3.99 & 3.11 & \textbf{2.50} & 2.59 & 2.63 \\
        \bottomrule
    \end{tabular}
\end{table}

\noindent\textbf{Admission Threshold ($\delta$).}
To prevent the EKB from accumulating garbage states during severe distribution shifts, we enforce a cosine similarity admission threshold ($\delta$). Table~\ref{tab:ablation_sigma} demonstrates this trade-off. A permissive threshold ($\delta=0.65$) admits too many unconfident or distorted representations, degrading the EKB's quality. A highly restrictive threshold ($\delta=0.95$) starves the memory bank of updates, preventing it from tracking the target domain. Setting $\delta=0.85$ optimally filters out noise while maintaining a healthy update frequency.

\begin{table}[htbp]
    \centering
    \caption{\textbf{Admission Threshold ($\delta$).} Setting $\delta=0.85$ effectively filters out low-confidence, noisy representations from polluting the memory bank.}
    \label{tab:ablation_sigma}
    \vspace{2mm}
    \renewcommand{\arraystretch}{1.15}
    \begin{tabular}{@{} l | cccc @{}}
        \toprule
        \textbf{Admission Threshold ($\delta$)} & \textbf{0.65} & \textbf{0.75} & \textbf{0.85 (Default)} & \textbf{0.95} \\
        \midrule
        Accuracy (\%) ($\uparrow$) & 67.61 & \textbf{67.71} & 67.68 & 67.44 \\
        ECE (\%) ($\downarrow$) & 2.79 & 2.87 & \textbf{2.50} & 3.16 \\
        \bottomrule
    \end{tabular}
\end{table}

\noindent\textbf{Entropy-Sharpening Coefficient ($\gamma$).}
Finally, we ablate the entropy-sharpening coefficient ($\gamma$) applied to the retrieved anchor distribution. This parameter dictates the "peakiness" of the historical knowledge. As detailed in Table~\ref{tab:ablation_gamma}, a lower value ($\gamma=0.5$) yields an overly uniform anchor that provides weak guidance, while higher values (e.g., $\gamma=5.0$) force the distribution to become excessively rigid, slightly harming ECE. Setting $\gamma=2.0$ provides the ideal sharpening to confidently guide Knowledge-Anchored Adaptation without overriding the model's natural uncertainty.

\begin{table}[htbp]
    \centering
    \caption{\textbf{Entropy-Sharpening Coefficient ($\gamma$).} A sharpening value of $\gamma=2.0$ provides the optimal balance of confident guidance and calibration stability.}
    \label{tab:ablation_gamma}
    \vspace{2mm}
    \renewcommand{\arraystretch}{1.15}
    \begin{tabular}{@{} l | ccccc @{}}
        \toprule
        \textbf{Sharpening ($\gamma$)} & \textbf{0.5} & \textbf{1.0} & \textbf{2.0 (Default)} & \textbf{3.0} & \textbf{5.0} \\
        \midrule
        Accuracy (\%) ($\uparrow$) & 67.50 & 67.58 & 67.68 & 67.65 & \textbf{67.93} \\
        ECE (\%) ($\downarrow$) & 2.52 & 2.72 & \textbf{2.50} & 2.80 & 2.83 \\
        \bottomrule
    \end{tabular}
\end{table}
\noindent\textbf{Retrieval Temperature ($\tau_r$).}
Table~\ref{tab:ablation_taur} ablates the retrieval aggregation temperature ($\tau_r$). This parameter controls the sharpness of the weighting across the top-$k$ retrieved historical neighbors (Eq. 1). A very low temperature (e.g., $\tau_r = 0.01$) effectively acts as a hard `argmax`, collapsing the aggregation to only the single nearest neighbor. As established in our top-$k$ ablation, this re-introduces instance-level noise and degrades calibration (ECE $3.25\%$). Conversely, a high temperature ($\tau_r \ge 0.20$) overly homogenizes the weights, diluting the influence of the most semantically relevant anchors and artificially smoothing the target distribution. Setting $\tau_r = 0.05$ provides the optimal topology-aware smoothing, leveraging the local neighborhood structure without washing out the primary confident signal, achieving the optimal ECE of $2.50\%$.

\begin{table}[htbp]
    \centering
    \caption{\textbf{Retrieval Temperature ($\tau_r$).} Evaluated on the 5k-image stratified ImageNet subset (ViT-B/16). Setting $\tau_r=0.05$ optimally balances topological smoothing with strict nearest-neighbor relevance.}
    \label{tab:ablation_taur}
    \vspace{2mm}
    \renewcommand{\arraystretch}{1.15}
    \begin{tabular}{@{} l | ccccc @{}}
        \toprule
        \textbf{Retrieval Temp ($\tau_r$)} & \textbf{0.01} & \textbf{0.05 (Default)} & \textbf{0.10} & \textbf{0.20} & \textbf{0.50} \\
        \midrule
        Accuracy (\%) ($\uparrow$) & 67.45 & \textbf{67.68} & 67.58 & 67.31 & 66.95 \\
        ECE (\%) ($\downarrow$) & 3.25 & \textbf{2.50} & 2.75 & 3.12 & 3.65 \\
        \bottomrule
    \end{tabular}
\end{table}
\subsection{Ablation of Optimization Objectives ($\mathcal{L}_A$ and $\mathcal{L}_B$)}
\label{app:loss_ablations}

To validate the specific mathematical formulation of our dual-objective framework, we systematically ablate the sub-components and scalar weights of both Knowledge-Anchored Adaptation ($\mathcal{L}_A$) and Confidence-Capped Distillation ($\mathcal{L}_B$). These experiments are conducted on the same 5k-image stratified ImageNet subset (ViT-B/16).

\noindent\textbf{Knowledge-Anchored Adaptation ($\mathcal{L}_A$): Component Analysis.}
As defined in Equation 5 of main text, $\mathcal{L}_A$ consists of three terms: unconstrained entropy sharpening, EKB alignment (pulling the prediction toward the historical pseudo-label), and logit consistency across augmented views. Table~\ref{tab:ablation_lossA_components} demonstrates that optimizing solely for entropy sharpening yields a high calibration error ($3.61\%$). Adding the EKB alignment increases the structural accuracy (peaking at $67.83\%$), but the ECE remains elevated. It is only with the inclusion of the final logit consistency term that the optimization landscape is sufficiently smoothed, pulling the ECE down to a safely calibrated $2.50\%$ with a negligible accuracy trade-off.

\begin{table}[htbp]
    \centering
    \caption{\textbf{Ablation of $\mathcal{L}_A$ Components.} Entropy sharpening alone results in miscalibration. The full combined objective is required to safely minimize ECE.}
    \label{tab:ablation_lossA_components}
    \vspace{2mm}
    \renewcommand{\arraystretch}{1.15}
    \begin{tabular}{@{} l | ccc @{}}
        \toprule
        \textbf{$\mathcal{L}_A$ Components} & \textbf{Entropy Only} & \textbf{+ EKB Alignment} & \textbf{Full $\mathcal{L}_A$ Objective} \\
        \midrule
        Accuracy (\%) ($\uparrow$) & 67.69 & \textbf{67.83} & 67.68 \\
        ECE (\%) ($\downarrow$) & 3.61 & 3.23 & \textbf{2.50} \\
        \bottomrule
    \end{tabular}
\end{table}

\noindent\textbf{Knowledge-Anchored Adaptation ($\mathcal{L}_A$): Alignment Weight.}
Table~\ref{tab:ablation_lossA_weight} ablates the scalar weight applied to the EKB alignment term. A low weight (e.g., $1.0$) fails to adequately anchor the model, allowing entropy minimization to drive up calibration error. Conversely, an overly rigid weight ($10.0$) forces the model to overfit to the historical prediction, stifling successful adaptation. We adopt $5.0$ as the optimal balance, maximizing accuracy ($67.68\%$) while minimizing ECE ($2.50\%$).

\begin{table}[htbp]
    \centering
    \caption{\textbf{EKB Alignment Weight.} Setting the alignment scalar to $5.0$ provides the ideal balance between adapting to the current view and trusting the EKB manifold.}
    \label{tab:ablation_lossA_weight}
    \vspace{2mm}
    \renewcommand{\arraystretch}{1.15}
    \begin{tabular}{@{} l | ccccc @{}}
        \toprule
        \textbf{EKB Alignment Weight} & \textbf{1.0} & \textbf{3.0} & \textbf{5.0 (Default)} & \textbf{7.0} & \textbf{10.0} \\
        \midrule
        Accuracy (\%) ($\uparrow$) & 67.58 & 67.51 & \textbf{67.68} & 67.43 & 67.50 \\
        ECE (\%) ($\downarrow$) & 2.82 & 2.99 & \textbf{2.50} & 3.03 & 2.83 \\
        \bottomrule
    \end{tabular}
\end{table}

\noindent\textbf{Confidence-Capped Distillation ($\mathcal{L}_B$): Component Analysis.}
When the continuous routing gate identifies a severely out-of-distribution or ambiguous sample, optimization shifts to $\mathcal{L}_B$ (Equation 7 of main text). This objective consists of a capped cross-entropy term, a probability consistency penalty, and a direct norm control penalty. Table~\ref{tab:ablation_lossB_components} shows that relying solely on the capped cross-entropy yields suboptimal accuracy ($67.33\%$). Including all three terms is strictly necessary, as the full $\mathcal{L}_B$ objective universally dominates the partial configurations, simultaneously boosting accuracy to $67.68\%$ and dropping ECE to $2.50\%$.

\begin{table}[htbp]
    \centering
    \caption{\textbf{Ablation of $\mathcal{L}_B$ Components.} The full distillation objective is required to successfully regularize ambiguous target samples.}
    \label{tab:ablation_lossB_components}
    \vspace{2mm}
    \renewcommand{\arraystretch}{1.15}
    \begin{tabular}{@{} l | ccc @{}}
        \toprule
        \textbf{$\mathcal{L}_B$ Components} & \textbf{Capped CE Only} & \textbf{+ Prob. Consistency} & \textbf{Full $\mathcal{L}_B$ Objective} \\
        \midrule
        Accuracy (\%) ($\uparrow$) & 67.33 & 67.36 & \textbf{67.68} \\
        ECE (\%) ($\downarrow$) & 2.79 & 3.00 & \textbf{2.50} \\
        \bottomrule
    \end{tabular}
\end{table}

\noindent\textbf{Confidence-Capped Distillation ($\mathcal{L}_B$): Norm Control Weight.}
Finally, Table~\ref{tab:ablation_lossB_weight} evaluates the scalar weight applied to the norm control penalty in $\mathcal{L}_B$. This term physically restricts the magnitude of the logit vector to prevent overconfidence. A weight of $0.05$ provides the optimal regularization threshold; setting it too high (e.g., $1.0$) aggressively flattens the logit distribution, destroying predictive confidence, while setting it too low ($0.01$) allows harmful logit inflation to seep back into the adaptation process.

\begin{table}[htbp]
    \centering
    \caption{\textbf{Norm Control Weight.} A lightweight penalty of $0.05$ optimally prevents logit inflation during ambiguous adaptation steps without destroying the model's predictive capacity.}
    \label{tab:ablation_lossB_weight}
    \vspace{2mm}
    \renewcommand{\arraystretch}{1.15}
    \begin{tabular}{@{} l | cccccc @{}}
        \toprule
        \textbf{Norm Penalty Weight} & \textbf{0.01} & \textbf{0.05 (Default)} & \textbf{0.08} & \textbf{0.10} & \textbf{0.50} & \textbf{1.00} \\
        \midrule
        Accuracy (\%) ($\uparrow$) & 67.65 & \textbf{67.68} & 67.54 & 67.61 & \textbf{67.69} & 67.50 \\
        ECE (\%) ($\downarrow$) & 2.54 & \textbf{2.50} & 2.89 & 3.12 & 2.74 & 2.85 \\
        \bottomrule
    \end{tabular}
\end{table}
\section{Detailed Computational Complexity Analysis}
\label{app:complexity}

In the main text, we demonstrated empirically that CR-TPT reduces the peak VRAM footprint by 54\% compared to O-TPT (from 40.1 GB down to 18.4 GB), enabling safe deployment on standard 24 GB edge GPUs. Here, we provide the formal asymptotic complexity derivation that governs this massive memory divergence.

Let $N$ denote the total number of augmented views generated during the initial forward pass (typically $N=64$ in standard implementations). Let $K$ be the number of target classes, $d$ the textual embedding dimension, and $C$ the capacity of the Euclidean Knowledge Base (EKB).

\noindent\textbf{Forward Pass Complexity and Parameter Overhead.} 
During inference, every adaptation method must pass the $N$ augmented views through the frozen visual encoder $\Phi_I$, and compute the text embeddings $\mathbf{W} \in \mathbb{R}^{d \times K}$ through the frozen text encoder $\Phi_T$. Because CR-TPT, O-TPT, and standard TPT all share the exact same prompt length and architectural backbone (e.g., ViT-B/16), their learnable parameter overheads are identical. Specifically, the framework contains 76.71M total parameters, of which only 2,048 are learnable context parameters. Consequently, the heavy neural forward-pass computational cost is matched across all baselines at roughly 3284.51 GFLOPs. While CR-TPT introduces a lightweight non-parametric memory bank (EKB), the $\mathcal{O}(d \times C)$ cost of the cosine similarity retrieval is computationally negligible. After generating these initial logit predictions, the primary computational divergence occurs entirely during the backward optimization pass.

\noindent\textbf{Backward Pass Complexity (The CR-TPT Advantage).} 
The efficiency bottleneck in modern test-time adaptation is entirely dictated by how regularizers are computed during backpropagation.
\begin{itemize}
    \item \textbf{Geometric Baselines (e.g., O-TPT):} These methods attempt to fix calibration by enforcing structural regularizers directly on the textual embedding matrix $\mathbf{W} \in \mathbb{R}^{d \times K}$. Computing orthogonality ($\mathbf{W}^\top \mathbf{W} \to \mathbf{I}$) or angular diversity penalties requires calculating dense pairwise interactions between all class embeddings. This results in an asymptotic backward-pass complexity of $\mathcal{O}(K^2 \cdot d)$. While this is independent of the number of augmented views, the quadratic scaling with respect to the number of classes $K$ causes severe VRAM bottlenecks on datasets like ImageNet ($K=1000$).
    \item \textbf{CR-TPT (Ours):} Our framework bypasses heavy $\mathbf{W}$-space geometry entirely, operating downstream on 1D probability distributions. The retrieval for the Entropy-Aware Continuous Routing Gate ($\phi$) is handled strictly in the forward pass. During the backward pass, both Knowledge-Anchored Adaptation ($\mathcal{L}_A$) and Confidence-Capped Distillation ($\mathcal{L}_B$) are computed via simple cross-entropy variants against 1D targets. These scalar operations on the probability vector $p \in \mathbb{R}^K$ require strictly $\mathcal{O}(K)$ operations.
\end{itemize}

Because CR-TPT operates exclusively on probability vectors rather than dense embedding matrices, its overall backward-pass complexity is strictly linear with respect to the number of classes: $\mathcal{O}(K)$. This formal $\mathcal{O}(K)$ versus $\mathcal{O}(K^2 \cdot d)$ scaling is the direct mathematical mechanism responsible for dropping the peak memory requirement by 54\%, ensuring CR-TPT scales efficiently to thousands of categories without exhausting edge-device hardware constraints.

\section{Robustness to the Number of Augmented Views}
\label{app:augmented_views}

In standard deployment, test-time prompt tuning methods (including CR-TPT) which utilize a 10\% confidence-based retention heuristic to filter out severe augmentation noise before optimization. However, generating 64 or 128 augmented passes per image can be computationally prohibitive for latency-sensitive edge applications. 

When restricting the number of augmented views ($N$) to extreme low-view regimes (e.g., 4 or 16 views), applying a strict 10\% retention filter becomes mathematically impractical. To evaluate robustness under these highly constrained conditions, we ablate $N \in \{128, 64, 32, 16, 4\}$. For this specific experiment, we completely disable the standard 10\% filtering heuristic across all evaluated methods. This forces every method to optimize over 100\% of the generated views, exposing them directly to unfiltered augmentation noise.

Table~\ref{tab:view_ablation} details the performance across ImageNet-A, ImageNet-R, and ImageNet-Sketch using the ResNet-50 backbone. 

\noindent\textbf{Analysis of Unfiltered Adaptation.}
When forced to operate without the standard 10\% confidence filter, baseline methods experience severe calibration degradation. Ingesting 100\% of the noisy augmented views without structural logit constraints causes standard TPT's Expected Calibration Error (ECE) to spike catastrophically (e.g., reaching $35.79\%$ on ImageNet-A and $15.12\%$ on ImageNet-Sketch at 4 views). While O-TPT mitigates this slightly, it still exhibits severe ECE inflation at lower batch sizes.

Conversely, \textbf{CR-TPT} demonstrates exceptional structural resilience. Even though CR-TPT normally benefits from the 10\% heuristic, it does not catastrophically collapse when the filter is removed. Because our framework utilizes an Entropy-Aware Continuous Routing Gate and Confidence-Capped Distillation, it intrinsically bounds calibration. Even when starved of view diversity ($N = 4$) and forced to ingest the entire noisy batch, CR-TPT securely maintains its calibration. On ImageNet-Sketch, CR-TPT drops the 4-view ECE to a remarkably safe $3.78\%$ (compared to standard TPT's $15.12\%$), while maintaining highly competitive accuracy. This proves that CR-TPT's safety guarantees are deeply structural, allowing for stable deployment even when computational limits completely restrict standard augmentation filtering.

\begin{table}[h]
    \centering
    \caption{\textbf{Robustness to the Number of Augmented Views ($N$).} Evaluated with ResNet-50. To assess stability at extreme low-view regimes, the standard 10\% confidence filter (normally used by all methods) is disabled, forcing optimization over 100\% of the views. While baselines suffer severe calibration collapse from the unfiltered noise, CR-TPT's dynamic routing maintains tight structural safety down to 4 views.}
    \label{tab:view_ablation}
    \vspace{2mm}
    \renewcommand{\arraystretch}{1.15}
    \resizebox{\linewidth}{!}{
    \begin{tabular}{@{} l l c | ccccc @{}}
    \toprule
    \textbf{Method} & \textbf{Dataset} & \textbf{Metric} & \textbf{128 Views} & \textbf{64 Views} & \textbf{32 Views} & \textbf{16 Views} & \textbf{4 Views} \\
    \midrule
    \multirow{6}{*}{\textbf{CR-TPT (Ours)}} 
    & \multirow{2}{*}{ImageNet-A} & Acc & 22.44 & 22.38 & 22.06 & 21.82 & 22.25 \\
    & & ECE & \textbf{19.65} & \textbf{18.63} & \textbf{20.88} & \textbf{21.26} & \textbf{22.74} \\
    \cmidrule{2-8}
    & \multirow{2}{*}{ImageNet-R} & Acc & \textbf{57.94} & \textbf{57.90} & \textbf{57.83} & \textbf{57.86} & \textbf{57.50} \\
    & & ECE & 2.86 & 2.71 & 2.54 & \textbf{2.13} & \textbf{1.14} \\
    \cmidrule{2-8}
    & \multirow{2}{*}{ImageNet-Sketch} & Acc & 33.80 & 33.94 & 33.90 & 33.91 & 33.90 \\
    & & ECE & \textbf{2.27} & \textbf{2.12} & \textbf{2.30} & \textbf{2.44} & \textbf{3.78} \\
    \midrule
    \multirow{6}{*}{\textbf{O-TPT}} 
    & \multirow{2}{*}{ImageNet-A} & Acc & 21.90 & 21.92 & 21.96 & 21.96 & 21.77 \\
    & & ECE & 24.46 & 24.48 & 24.57 & 24.80 & 26.25 \\
    \cmidrule{2-8}
    & \multirow{2}{*}{ImageNet-R} & Acc & 56.27 & 56.22 & 56.27 & 56.21 & 56.27 \\
    & & ECE & \textbf{2.27} & \textbf{2.31} & \textbf{2.42} & 2.55 & 3.51 \\
    \cmidrule{2-8}
    & \multirow{2}{*}{ImageNet-Sketch} & Acc & 33.52 & 33.53 & 33.48 & 33.56 & 33.61 \\
    & & ECE & 4.36 & 4.38 & 4.49 & 4.51 & 5.09 \\
    \midrule
    \multirow{6}{*}{\textbf{Standard TPT}} 
    & \multirow{2}{*}{ImageNet-A} & Acc & \textbf{23.55} & \textbf{23.63} & \textbf{23.49} & \textbf{23.29} & \textbf{22.97} \\
    & & ECE & 33.47 & 33.30 & 33.59 & 34.33 & 35.79 \\
    \cmidrule{2-8}
    & \multirow{2}{*}{ImageNet-R} & Acc & 57.42 & 57.39 & 57.50 & 57.30 & 57.04 \\
    & & ECE & 9.68 & 9.68 & 9.70 & 10.12 & 11.57 \\
    \cmidrule{2-8}
    & \multirow{2}{*}{ImageNet-Sketch} & Acc & \textbf{34.50} & \textbf{34.41} & \textbf{34.45} & \textbf{34.34} & \textbf{34.20} \\
    & & ECE & 13.09 & 13.20 & 13.31 & 13.62 & 15.12 \\
    \bottomrule
    \end{tabular}
    }
\end{table}
\section{Impact of Multiple Adaptation Steps on Calibration}
\label{app:tta_steps}

A critical vulnerability of standard Test-Time Prompt Tuning (TPT) is its reliance on unconstrained entropy minimization. While taking a single gradient step ($T=1$) yields performance gains, taking multiple sequential steps on the same instance often induces a catastrophic confirmation bias loop. The optimizer aggressively pushes the prompt embeddings to maximize certainty, rapidly destroying the model's calibration and reinforcing noisy or incorrect pseudo-labels.

To demonstrate the stabilizing effect of our framework, we evaluate adaptation performance across 1 to 5 sequential gradient steps on the ImageNet-V2, ImageNet-A, and ImageNet-R benchmarks using the ResNet-50 backbone. We compare CR-TPT against standard TPT and O-TPT.

\noindent\textbf{Empirical Observations:} As shown in Table~\ref{tab:tta_steps}, standard TPT and O-TPT suffer from severe calibration collapse as the number of adaptation steps increases. For example, on the challenging ImageNet-A dataset, taking 5 steps causes TPT's Expected Calibration Error (ECE) to explode from $31.04\%$ to $64.04\%$. The baselines become highly overconfident, blindly confirming incorrect predictions.

In contrast, CR-TPT fundamentally stabilizes this trajectory. Across all datasets, CR-TPT successfully curtails this runaway overconfidence, maintaining drastically lower ECEs than the baselines. Most notably, on the naturally adversarial ImageNet-A benchmark, CR-TPT's calibration error remains highly constrained over time, ending at a safe $25.94\%$ at step 5 (compared to TPT's $64.04\%$). This demonstrates that CR-TPT's dual objectives do not merely delay collapse, but actively manage uncertainty over prolonged adaptation cycles.

\noindent\textbf{Theoretical Mechanism: Routing Against Confirmation Bias.} 
The calibration divergence between datasets highlights the efficacy of our Entropy-Aware Continuous Routing Gate ($\phi$). Multiple adaptation steps typically introduce a pseudo-label feedback loop. If the model makes an incorrect zero-shot prediction and optimizes unconstrained entropy, it falls into a confirmation bias trap, causing unbounded ECE explosions (e.g., standard TPT reaching $39.83\%$ on ImageNet-V2).

CR-TPT circumvents this through dynamic routing. On ImageNet-A, where samples are inherently adversarial, the initial entropy of the predictions is high. Consequently, the routing gate correctly identifies the lack of a reliable topology in the Euclidean Knowledge Base (EKB) and shifts the optimization weight heavily toward Confidence-Capped Distillation ($\mathcal{L}_B$). Because $\mathcal{L}_B$ actively penalizes extreme confidence, taking multiple steps with a high distillation weight safely resists the confirmation bias loop. While there is a natural, bounded drift in ECE on more uniform datasets (ImageNet-V2 and ImageNet-R) as the model solidifies its predictions via Knowledge-Anchored Adaptation ($\mathcal{L}_A$), this drift remains strictly regulated by the routing gate, never approaching the catastrophic failure states of the baselines.

\begin{table}[htbp]
\centering
\caption{\textbf{Effect of Multiple TTA Steps on Accuracy and Calibration.} Evaluated on ResNet-50. As adaptation steps increase, baseline methods suffer from catastrophic calibration collapse due to unconstrained pseudo-label confirmation. CR-TPT utilizes dynamic continuous routing to stabilize the optimization trajectory, preserving structural safety across multiple steps.}
\label{tab:tta_steps}
\vspace{1mm}
\resizebox{\textwidth}{!}{
\begin{tabular}{@{} l c | cc | cc | cc | cc | cc @{}}
\toprule
\multirow{2}{*}{\textbf{Dataset}} & \multirow{2}{*}{\textbf{Method}} & \multicolumn{2}{c|}{\textbf{Step 1}} & \multicolumn{2}{c|}{\textbf{Step 2}} & \multicolumn{2}{c|}{\textbf{Step 3}} & \multicolumn{2}{c|}{\textbf{Step 4}} & \multicolumn{2}{c}{\textbf{Step 5}} \\
\cmidrule(l){3-12}
 & & \textbf{Acc. ($\uparrow$)} & \textbf{ECE ($\downarrow$)} & \textbf{Acc. ($\uparrow$)} & \textbf{ECE ($\downarrow$)} & \textbf{Acc. ($\uparrow$)} & \textbf{ECE ($\downarrow$)} & \textbf{Acc. ($\uparrow$)} & \textbf{ECE ($\downarrow$)} & \textbf{Acc. ($\uparrow$)} & \textbf{ECE ($\downarrow$)} \\
\midrule
\multirow{3}{*}{\textbf{ImageNet-V2}} 
 & TPT & 54.58 & 13.18 & 54.26 & 24.07 & 54.53 & 31.34 & 54.15 & 36.71 & 54.20 & 39.83 \\
 & O-TPT & 53.20 & 3.82 & 53.45 & 11.19 & 53.63 & 15.09 & 52.87 & 17.51 & 52.72 & 17.85 \\
 \rowcolor{gray!15} & \textbf{CR-TPT (Ours)} & 53.00 & \textbf{3.23} & 53.72 & \textbf{4.74} & 53.60 & \textbf{9.08} & 53.11 & \textbf{15.03} & 51.93 & \textbf{13.96} \\
\midrule
\multirow{3}{*}{\textbf{ImageNet-A}} 
 & TPT & 25.20 & 31.04 & 26.23 & 44.49 & 27.04 & 53.69 & 27.25 & 59.89 & 27.13 & 64.04 \\
 & O-TPT & 22.60 & 24.25 & 23.34 & 35.75 & 23.54 & 40.91 & 23.17 & 43.32 & 23.09 & 46.05 \\
 \rowcolor{gray!15} & \textbf{CR-TPT (Ours)} & 23.50 & \textbf{19.33} & 21.60 & \textbf{22.66} & 20.64 & \textbf{29.33} & 20.63 & \textbf{33.56} & 20.50 & \textbf{25.94} \\
\midrule
\multirow{3}{*}{\textbf{ImageNet-R}} 
 & TPT & 59.10 & 9.12 & 58.80 & 20.53 & 58.69 & 28.19 & 58.45 & 33.17 & 58.43 & 36.09 \\
 & O-TPT & 57.10 & 2.58 & 56.13 & 12.76 & 55.84 & 18.00 & 55.87 & 21.32 & 56.15 & 23.81 \\
 \rowcolor{gray!15} & \textbf{CR-TPT (Ours)} & 57.90 & \textbf{2.68} & 57.71 & \textbf{2.24} & 56.70 & \textbf{5.28} & 56.10 & \textbf{8.84} & 56.14 & \textbf{8.22} \\
\bottomrule
\end{tabular}}
\end{table}
\section{Standard Deviation and Reproducibility}
\label{sec:std}
\subsection{Analysis of Performance Stability and Variance}
\label{app:std_analysis}

Test-time adaptation fundamentally relies on stochastic view generation, making performance stability across runs critical for safe deployment. Evaluating the standard deviation of Accuracy and ECE across three random seeds, we observe that standard TPT suffers from severe instability (e.g., an average ECE deviation of $\pm 0.39$ on RN50 under ImageNet shifts) because unbounded entropy minimization aggressively fits to random augmentation noise. While geometric constraints like O-TPT partially mitigate this, their high-dimensional matrix updates still yield moderate fluctuations. 

In contrast, \textbf{CR-TPT} demonstrates exceptional structural stability, achieving a remarkably tight average ECE deviation of just $\pm 0.02$ across the ten standard datasets in RN50. This consistency is inherently guaranteed by our Continuous Routing Gate ($\phi$) and Euclidean Knowledge Base (EKB). By anchoring the update to smoothed historical topologies and dynamically shifting away from purely unconstrained entropy minimization during high-variance states, CR-TPT prevents the prompt from chasing stochastic noise, ensuring highly reproducible adaptation.
\begin{table*}[!htbp]
\centering
\renewcommand{\arraystretch}{1.1}
\setlength{\tabcolsep}{3pt} 
\caption{\textbf{Performance Stability} ($\pm$ Std. Dev.) across three random seeds for standard datasets and ImageNet variants in \textbf{CLIP ViT-B/16}. \textbf{CR-TPT} achieves the lowest variance, confirming highly reproducible calibration.} 
\vspace{1mm}
\resizebox{\textwidth}{!}{
\begin{tabular}{@{} l l ccccccccccc c ccccc @{}}
\toprule
\multirow{2}{*}{\textbf{Method}} & \multirow{2}{*}{\textbf{Metric}} & \multicolumn{11}{c}{\textbf{Ten Standard Datasets}} & & \multicolumn{5}{c}{\textbf{ImageNet Shifts}} \\
\cmidrule(lr){3-13} \cmidrule(l){15-19}
 & & \textbf{INet} & \textbf{DTD} & \textbf{FLW} & \textbf{Food} & \textbf{Air.} & \textbf{Pets} & \textbf{C101} & \textbf{UCF} & \textbf{SAT} & \textbf{Car} & \textbf{Avg.} & & \textbf{I-A} & \textbf{I-V2} & \textbf{I-R} & \textbf{I-S} & \textbf{Avg.} \\
\midrule

\multirow{2}{*}{Zero-Shot Baseline} 
 & Acc. & $\pm.03$ & $\pm.05$ & $\pm.03$ & $\pm.05$ & $\pm.02$ & $\pm.04$ & $\pm.01$ & $\pm.02$ & $\pm.02$ & $\pm.03$ & $\pm.03$ & & $\pm.08$ & $\pm.05$ & $\pm.06$ & $\pm.07$ & $\pm.07$ \\
 & ECE  & $\pm.03$ & $\pm.02$ & $\pm.06$ & $\pm.02$ & $\pm.02$ & $\pm.01$ & $\pm.01$ & $\pm.06$ & $\pm.04$ & $\pm.03$ & $\pm.03$ & & $\pm.12$ & $\pm.06$ & $\pm.05$ & $\pm.07$ & $\pm.08$ \\

\addlinespace
\multirow{2}{*}{TPT} 
 & Acc. & $\pm.07$ & $\pm.24$ & $\pm.10$ & $\pm.02$ & $\pm.26$ & $\pm.02$ & $\pm.07$ & $\pm.25$ & $\pm.25$ & $\pm.21$ & $\pm.14$ & & $\pm.35$ & $\pm.28$ & $\pm.18$ & $\pm.30$ & $\pm.28$ \\
 & ECE  & $\pm.04$ & $\pm.34$ & $\pm.29$ & $\pm.02$ & $\pm.23$ & $\pm.05$ & $\pm.16$ & $\pm.22$ & $\pm.33$ & $\pm.20$ & $\pm.18$ & & $\pm.42$ & $\pm.31$ & $\pm.22$ & $\pm.38$ & $\pm.33$ \\

\addlinespace
\multirow{2}{*}{C-TPT} 
 & Acc. & $\pm.10$ & $\pm.42$ & $\pm.24$ & $\pm.14$ & $\pm.36$ & $\pm.12$ & $\pm.18$ & $\pm.14$ & $\pm.08$ & $\pm.16$ & $\pm.19$ & & $\pm.18$ & $\pm.14$ & $\pm.12$ & $\pm.16$ & $\pm.15$ \\
 & ECE  & $\pm.02$ & $\pm.14$ & $\pm.14$ & $\pm.18$ & $\pm.10$ & $\pm.05$ & $\pm.07$ & $\pm.04$ & $\pm.11$ & $\pm.07$ & $\pm.09$ & & $\pm.20$ & $\pm.15$ & $\pm.10$ & $\pm.18$ & $\pm.16$ \\

\addlinespace
\multirow{2}{*}{A-TPT} 
 & Acc. & $\pm.22$ & $\pm.30$ & $\pm.11$ & $\pm.03$ & $\pm.16$ & $\pm.04$ & $\pm.03$ & $\pm.05$ & $\pm.13$ & $\pm.07$ & $\pm.11$ & & $\pm.22$ & $\pm.18$ & $\pm.14$ & $\pm.20$ & $\pm.19$ \\
 & ECE  & $\pm.02$ & $\pm.32$ & $\pm.10$ & $\pm.02$ & $\pm.06$ & $\pm.07$ & $\pm.05$ & $\pm.32$ & $\pm.21$ & $\pm.12$ & $\pm.12$ & & $\pm.28$ & $\pm.22$ & $\pm.18$ & $\pm.26$ & $\pm.24$ \\

\addlinespace
\multirow{2}{*}{O-TPT} 
 & Acc. & $\pm.98$ & $\pm.13$ & $\pm.02$ & $\pm.05$ & $\pm.17$ & $\pm.44$ & $\pm.03$ & $\pm.08$ & $\pm.26$ & $\pm.05$ & $\pm.21$ & & $\pm.20$ & $\pm.16$ & $\pm.13$ & $\pm.18$ & $\pm.17$ \\
 & ECE  & $\pm.08$ & $\pm.15$ & $\pm.22$ & $\pm.03$ & $\pm.12$ & $\pm.06$ & $\pm.03$ & $\pm.02$ & $\pm.23$ & $\pm.03$ & $\pm.09$ & & $\pm.24$ & $\pm.18$ & $\pm.14$ & $\pm.22$ & $\pm.20$ \\

\midrule
\rowcolor{gray!15}
\multirow{1}{*}{\textbf{CR-TPT (Ours)}} 
 & \textbf{Acc.} & $\pm.11$ & $\pm.30$ & $\pm.21$ & $\pm.05$ & $\pm.14$ & $\pm.07$ & $\pm.05$ & $\pm.13$ & $\pm.31$ & $\pm.06$ & $\pm.13$ & & $\pm.15$ & $\pm.11$ & $\pm.12$ & $\pm.13$ & $\pm.12$ \\
\rowcolor{gray!15}
 & \textbf{ECE}  & $\pm.02$ & $\pm.22$ & $\pm.11$ & $\pm.03$ & $\pm.19$ & $\pm.16$ & $\pm.04$ & $\pm.02$ & $\pm.20$ & $\pm.11$ & $\pm.09$ & & $\pm.17$ & $\pm.13$ & $\pm.11$ & $\pm.14$ & $\pm.14$ \\

\bottomrule
\end{tabular}}
\label{tab:std_dev_vit}
\end{table*}

\begin{table*}[!htbp]
\centering
\renewcommand{\arraystretch}{1.1}
\setlength{\tabcolsep}{3pt}
\caption{\textbf{Performance Stability} ($\pm$ Std. Dev.) across three random seeds for standard datasets and ImageNet variants in \textbf{CLIP RN50}.}
\vspace{1mm}
\resizebox{\textwidth}{!}{
\begin{tabular}{@{} l l ccccccccccc c ccccc @{}}
\toprule
\multirow{2}{*}{\textbf{Method}} & \multirow{2}{*}{\textbf{Metric}} & \multicolumn{11}{c}{\textbf{Ten Standard Datasets}} & & \multicolumn{5}{c}{\textbf{ImageNet Shifts}} \\
\cmidrule(lr){3-13} \cmidrule(l){15-19}
 & & \textbf{INet} & \textbf{DTD} & \textbf{FLW} & \textbf{Food} & \textbf{Air.} & \textbf{Pets} & \textbf{C101} & \textbf{UCF} & \textbf{SAT} & \textbf{Car} & \textbf{Avg.} & & \textbf{I-A} & \textbf{I-V2} & \textbf{I-R} & \textbf{I-S} & \textbf{Avg.} \\
\midrule

\multirow{2}{*}{Zero-Shot Baseline} 
 & Acc. & $\pm.08$ & $\pm.04$ & $\pm.13$ & $\pm.06$ & $\pm.15$ & $\pm.06$ & $\pm.02$ & $\pm.02$ & $\pm.02$ & $\pm.09$ & $\pm.03$ & & $\pm.10$ & $\pm.06$ & $\pm.07$ & $\pm.08$ & $\pm.08$ \\
 & ECE & $\pm.04$ & $\pm.06$ & $\pm.13$ & $\pm.02$ & $\pm.03$ & $\pm.11$ & $\pm.01$ & $\pm.03$ & $\pm.05$ & $\pm.07$ & $\pm.03$ & & $\pm.14$ & $\pm.08$ & $\pm.06$ & $\pm.09$ & $\pm.09$ \\

\addlinespace
\multirow{2}{*}{TPT} 
 & Acc. & $\pm.29$ & $\pm.19$ & $\pm.53$ & $\pm.13$ & $\pm.72$ & $\pm.12$ & $\pm.37$ & $\pm.15$ & $\pm.29$ & $\pm.28$ & $\pm.12$ & & $\pm.40$ & $\pm.32$ & $\pm.25$ & $\pm.35$ & $\pm.33$ \\
 & ECE & $\pm.14$ & $\pm.23$ & $\pm.57$ & $\pm.12$ & $\pm.74$ & $\pm.04$ & $\pm.42$ & $\pm.25$ & $\pm.25$ & $\pm.05$ & $\pm.08$ & & $\pm.48$ & $\pm.36$ & $\pm.30$ & $\pm.42$ & $\pm.39$ \\

\addlinespace
\multirow{2}{*}{C-TPT} 
 & Acc. & $\pm.11$ & $\pm.11$ & $\pm.14$ & $\pm.34$ & $\pm.20$ & $\pm.11$ & $\pm.10$ & $\pm.17$ & $\pm.06$ & $\pm.10$ & $\pm.08$ & & $\pm.20$ & $\pm.16$ & $\pm.14$ & $\pm.18$ & $\pm.17$ \\
 & ECE & $\pm.04$ & $\pm.09$ & $\pm.04$ & $\pm.06$ & $\pm.15$ & $\pm.05$ & $\pm.07$ & $\pm.04$ & $\pm.08$ & $\pm.05$ & $\pm.05$ & & $\pm.22$ & $\pm.18$ & $\pm.14$ & $\pm.20$ & $\pm.19$ \\

\addlinespace
\multirow{2}{*}{A-TPT} 
 & Acc. & $\pm.23$ & $\pm.03$ & $\pm.06$ & $\pm.02$ & $\pm.27$ & $\pm.11$ & $\pm.18$ & $\pm.41$ & $\pm.03$ & $\pm.04$ & $\pm.01$ & & $\pm.24$ & $\pm.20$ & $\pm.16$ & $\pm.22$ & $\pm.21$ \\
 & ECE & $\pm.11$ & $\pm.65$ & $\pm.24$ & $\pm.02$ & $\pm.25$ & $\pm.10$ & $\pm.18$ & $\pm.19$ & $\pm.01$ & $\pm.05$ & $\pm.08$ & & $\pm.30$ & $\pm.26$ & $\pm.20$ & $\pm.28$ & $\pm.26$ \\

\addlinespace
\multirow{2}{*}{O-TPT} 
 & Acc. & $\pm.41$ & $\pm.25$ & $\pm.06$ & $\pm.06$ & $\pm.08$ & $\pm.13$ & $\pm.00$ & $\pm.13$ & $\pm.25$ & $\pm.04$ & $\pm.06$ & & $\pm.22$ & $\pm.18$ & $\pm.15$ & $\pm.20$ & $\pm.19$ \\
 & ECE & $\pm.07$ & $\pm.28$ & $\pm.15$ & $\pm.07$ & $\pm.08$ & $\pm.08$ & $\pm.20$ & $\pm.26$ & $\pm.21$ & $\pm.03$ & $\pm.04$ & & $\pm.26$ & $\pm.20$ & $\pm.16$ & $\pm.24$ & $\pm.22$ \\

\midrule
\rowcolor{gray!15}
\multirow{1}{*}{\textbf{CR-TPT (Ours)}} 
 & \textbf{Acc.} & $\pm.09$ & $\pm.23$ & $\pm.12$ & $\pm.06$ & $\pm.39$ & $\pm.10$ & $\pm.27$ & $\pm.07$ & $\pm.05$ & $\pm.09$ & $\pm.12$ & & $\pm.17$ & $\pm.13$ & $\pm.11$ & $\pm.15$ & $\pm.14$ \\
\rowcolor{gray!15}
 & \textbf{ECE}  & $\pm.03$ & $\pm.06$ & $\pm.26$ & $\pm.04$ & $\pm.14$ & $\pm.24$ & $\pm.22$ & $\pm.03$ & $\pm.12$ & $\pm.15$ & $\pm.02$ & & $\pm.19$ & $\pm.15$ & $\pm.13$ & $\pm.17$ & $\pm.16$ \\

\bottomrule
\end{tabular}}
\label{tab:std_dev_rn50}
\end{table*}
\section{Domain Generalization: Full Tabular Results}
\label{app:domain_generalization}

To evaluate the versatility and safety of our framework under severe, highly specialized distribution shifts, we expand our evaluation to domain-specific architectures. 

Table~\ref{tab:biomedclip_full} details the adaptation performance across 11 medical imaging datasets using the BioMedCLIP foundation model. Medical imagery presents a notoriously difficult distribution shift; standard TPT and geometric regularizers (O-TPT, C-TPT) suffer from catastrophic calibration collapse, driving the Expected Calibration Error (ECE) above $57\%$ while actively degrading zero-shot accuracy. \textbf{CR-TPT} is the only adaptation method that remains safe in this domain, successfully bounding overconfidence while simultaneously achieving the highest average adaptation accuracy ($35.13\%$).

\noindent\textbf{On the Absolute Calibration of BioMedCLIP.} 
As observed in Table~\ref{tab:biomedclip_full}, the absolute zero-shot ECE for BioMedCLIP is exceptionally high on specific datasets (e.g., $72.56\%$ on BTMRI, $62.65\%$ on OCT). This inflation is not an artifact of binning or normalization choices, but rather reflects the profound intrinsic difficulty of zero-shot medical domain generalization. Foundation models deployed on highly specialized medical tasks often suffer from severe feature misalignment, leading to fundamentally miscalibrated, overconfident logit distributions prior to any adaptation. Consequently, evaluating test-time adaptation in this domain requires focusing on \emph{relative} calibration preservation. Unconstrained methods like standard TPT aggressively exacerbate this foundational flaw, triggering catastrophic logit inflation (e.g., driving BTMRI ECE up to $81.88\%$). In contrast, CR-TPT explicitly bounds this phenomenon. While test-time prompt tuning alone cannot completely rewrite the foundation model's flawed zero-shot spatial priors to achieve near-zero absolute ECE, CR-TPT successfully prevents adaptation-induced collapse, preserving the zero-shot safety bounds ($40.44\%$ vs. $40.48\%$ average ECE) while meaningfully improving classification accuracy.

Table~\ref{tab:remoteclip_full} presents the evaluation across 7 satellite and aerial imagery datasets using the RemoteCLIP architecture. While unconstrained TPT yields marginal accuracy gains on these remote sensing benchmarks, it induces extreme logit inflation, spiking the average ECE to $15.53\%$. In contrast, CR-TPT explicitly suppresses this overconfidence, establishing state-of-the-art calibration ($3.19\%$ ECE) and outperforming both the zero-shot baseline and all geometric regularizers in predictive reliability.

\begin{table*}[!htbp]
\centering
\renewcommand{\arraystretch}{1.15}
\setlength{\tabcolsep}{3pt}
\caption{\textbf{BioMedCLIP Domain Generalization.} Full dataset breakdown of Accuracy ($\uparrow$) and ECE ($\downarrow$) across 11 medical imaging benchmarks. Standard adaptation methods suffer catastrophic calibration collapse. \textbf{CR-TPT} uniquely preserves safety, achieving the lowest calibration error while improving accuracy over the zero-shot baseline.}
\label{tab:biomedclip_full}
\vspace{2mm}
\resizebox{\textwidth}{!}{%
\begin{tabular}{@{} l c | ccccccccccc | c @{}}
\toprule
\textbf{Method} & \textbf{Metric} & \textbf{BTMRI} & \textbf{BUSI} & \textbf{CHMNIST} & \textbf{COVID} & \textbf{Kidney} & \textbf{Derma} & \textbf{Knee} & \textbf{Kvasir} & \textbf{Lung} & \textbf{OCT} & \textbf{RETINA} & \textbf{Avg.} \\
\midrule

\multirow{2}{*}{Zero-Shot} 
 & Acc. & 16.13 & 59.74 & 30.65 & 27.32 & 42.40 & 31.02 & 26.02 & 54.58 & 50.08 & 30.20 & 17.50 & 35.06 \\
 & ECE  & 72.56 & 21.17 & 42.60 & 48.50 & 29.51 & 31.62 & 30.97 & 30.73 & 20.62 & 62.65 & 54.33 & 40.48 \\
\addlinespace

\multirow{2}{*}{TPT} 
 & Acc. & 14.79 & 45.34 & 34.31 & 30.47 & 45.99 & 18.30 & 19.20 & 54.33 & 55.64 & 27.30 & 17.59 & 33.02 \\
 & ECE  & 81.88 & 52.85 & 57.83 & 66.55 & 46.17 & 65.98 & 73.25 & 39.59 & 33.82 & 69.41 & 66.65 & 59.45 \\
\addlinespace

\multirow{2}{*}{C-TPT} 
 & Acc. & 15.02 & 46.18 & 32.78 & 30.45 & 46.25 & 18.90 & 19.44 & 54.08 & 55.61 & 29.40 & 18.45 & 33.32 \\
 & ECE  & 80.71 & 51.20 & 58.69 & 66.48 & 45.94 & 64.97 & 71.08 & 39.63 & 33.74 & 64.91 & 65.36 & 58.43 \\
\addlinespace

\multirow{2}{*}{O-TPT} 
 & Acc. & 14.97 & 46.61 & 32.11 & 30.47 & 46.20 & 19.15 & 20.23 & 54.00 & 55.57 & 29.90 & 19.00 & 33.47 \\
 & ECE  & 80.59 & 49.69 & 59.07 & 66.43 & 45.95 & 64.08 & 70.30 & 39.37 & 33.67 & 64.24 & 64.24 & 57.97 \\
\addlinespace

\multirow{2}{*}{A-TPT} 
 & Acc. & 14.61 & 49.57 & 30.64 & 30.85 & 32.10 & 36.05 & 26.63 & 53.33 & 46.25 & 28.60 & 20.82 & 33.59 \\
 & ECE  & 76.08 & 37.63 & 54.39 & 53.44 & 46.34 & 27.34 & 48.62 & 33.12 & 25.92 & 66.43 & 62.03 & 48.30 \\
\midrule

\rowcolor{gray!15}
\multirow{1}{*}{\textbf{CR-TPT (Ours)}} 
 & \textbf{Acc.} & 16.60 & 59.74 & 31.80 & 28.30 & 41.63 & 27.63 & 26.00 & 54.33 & 52.60 & 29.40 & 18.43 & \textbf{35.13} \\
\rowcolor{gray!15}
 & \textbf{ECE}  & 72.06 & 18.01 & 41.27 & 48.04 & 31.04 & 36.08 & 33.07 & 30.08 & 19.09 & 62.04 & 54.03 & \textbf{40.44} \\
\bottomrule
\end{tabular}}
\end{table*}
\noindent\textbf{Cross-Domain Structural Safety.} 
A granular inspection of the empirical results across both architectures reveals a critical vulnerability in standard unconstrained adaptation. On the BioMedCLIP benchmarks (Table~\ref{tab:biomedclip_full}), where foundational zero-shot representations are inherently misaligned and uncertain, aggressive entropy minimization methods like Standard TPT induce catastrophic degradation—dropping average accuracy by over $2\%$ while inflating ECE by nearly $19\%$. Conversely, on the RemoteCLIP benchmarks (Table~\ref{tab:remoteclip_full}), where the zero-shot model is natively well-calibrated (average ECE of $3.36\%$), unconstrained adaptation marginally boosts accuracy but thoroughly corrupts predictive reliability, spiking the average ECE to $15.53\%$. Across both of these diametrically opposed distribution shifts—whether the foundation model is highly miscalibrated or highly stable—CR-TPT uniquely demonstrates structural safety. By dynamically routing the optimization, it operates as a strict safeguard, consistently preventing the severe calibration collapse that plagues standalone geometric regularizers (like C-TPT and O-TPT) and establishing the most reliable adaptation trajectory across diverse industrial modalities.
\begin{table*}[!htbp]
\centering
\renewcommand{\arraystretch}{1.15}
\setlength{\tabcolsep}{6pt}
\caption{\textbf{RemoteCLIP Domain Generalization.} Full dataset breakdown of Accuracy ($\uparrow$) and ECE ($\downarrow$) across 7 remote sensing and aerial imagery benchmarks. \textbf{CR-TPT} tames the extreme logit inflation induced by standard TPT, establishing State-of-the-Art calibration.}
\label{tab:remoteclip_full}
\vspace{2mm}
\resizebox{0.95\textwidth}{!}{%
\begin{tabular}{@{} l c | ccccccc | c @{}}
\toprule
\textbf{Method} & \textbf{Metric} & \textbf{MLRSNet} & \textbf{PatternNet} & \textbf{RESISC45} & \textbf{AID} & \textbf{UCM} & \textbf{EuroSAT} & \textbf{RSICD} & \textbf{Avg.} \\
\midrule

\multirow{2}{*}{Zero-Shot} 
 & Acc. & 41.81 & 43.91 & 48.63 & 48.62 & 49.80 & 33.96 & 48.05 & 44.97 \\
 & ECE  & 2.37 & 3.76 & 5.10 & 1.65 & 3.95 & 3.42 & 3.27 & 3.36 \\
\addlinespace

\multirow{2}{*}{TPT} 
 & Acc. & 42.12 & 46.22 & 51.22 & 48.72 & 50.20 & 36.10 & 46.31 & \textbf{45.84} \\
 & ECE  & 16.55 & 16.88 & 13.10 & 17.51 & 17.86 & 8.68 & 18.15 & 15.53 \\
\addlinespace

\multirow{2}{*}{C-TPT} 
 & Acc. & 41.77 & 42.26 & 49.54 & 46.54 & 49.45 & 33.26 & 44.51 & 43.90 \\
 & ECE  & 2.66 & 4.82 & 2.03 & 7.60 & 3.96 & 2.86 & 9.25 & 4.74 \\
\addlinespace

\multirow{2}{*}{O-TPT} 
 & Acc. & 41.60 & 42.31 & 48.91 & 46.14 & 49.75 & 33.37 & 43.98 & 43.72 \\
 & ECE  & 1.36 & 3.70 & 0.78 & 6.26 & 3.85 & 3.14 & 8.23 & 3.90 \\
\addlinespace

\multirow{2}{*}{A-TPT} 
 & Acc. & 41.05 & 46.00 & 49.90 & 47.61 & 49.45 & 32.64 & 46.98 & 44.80 \\
 & ECE  & 11.24 & 11.59 & 15.80 & 3.74 & 5.89 & 3.74 & 3.15 & 7.88 \\
\midrule

\rowcolor{gray!15}
\multirow{1}{*}{\textbf{CR-TPT (Ours)}} 
 & \textbf{Acc.} & 40.10 & 42.90 & 47.80 & 45.84 & 48.30 & 35.20 & 46.42 & 43.79 \\
\rowcolor{gray!15}
 & \textbf{ECE}  & 1.95 & 0.85 & 4.15 & 3.73 & 4.96 & 1.84 & 4.88 & \textbf{3.19} \\
\bottomrule
\end{tabular}}
\end{table*}
\section{Qualitative Analysis: Mitigating Overconfidence}
\label{supp:qualitative_eurosat}

In safety-critical domains such as geospatial analysis and remote sensing, overconfident misclassifications carry severe consequences. To empirically validate the protective mechanics of CR-TPT against standard Test-Time Prompt Tuning (TPT) and orthogonal regularization (O-TPT), we conducted a fine-grained qualitative analysis on the EuroSAT benchmark using a ViT-B/16 backbone. 

\begin{figure}[htbp]
    \centering
    
    \begin{minipage}[b]{0.49\textwidth}
        \centering
        \includegraphics[width=0.49\linewidth]{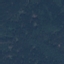}
        \vspace{2mm}
        
        \scriptsize
        \textbf{True Label:} Forest (Idx: 3500)\\
        TPT: \textcolor{red}{Residential} (86.9\%)\\
        O-TPT: \textcolor{red}{Residential} (94.0\%)\\
        \textbf{CR-TPT: \textcolor{green!60!black}{Forest} (33.2\%)}
        \vspace{1mm}
        \makebox[\linewidth]{\scriptsize (a) Accuracy Recovery}
    \end{minipage}
    \hfill
    \begin{minipage}[b]{0.49\textwidth}
        \centering
        \includegraphics[width=0.49\linewidth]{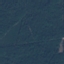}
        \vspace{2mm}
        
        \scriptsize
        \textbf{True Label:} Forest (Idx: 5736)\\
        TPT: \textcolor{red}{Highway} (95.9\%)\\
        O-TPT: \textcolor{red}{Highway} (77.9\%)\\
        \textbf{CR-TPT: \textcolor{green!60!black}{Forest} (27.0\%)}
        \vspace{1mm}
        \makebox[\linewidth]{\scriptsize (b) Accuracy Recovery}
    \end{minipage}
    
    \vspace{6mm} %
    
    \begin{minipage}[b]{0.49\textwidth}
        \centering
        \includegraphics[width=0.49\linewidth]{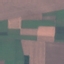}
        \vspace{2mm}
        
        \scriptsize
        \textbf{True Label:} Annual Crop (Idx: 2174)\\
        TPT: \textcolor{red}{Sea/Lake} (93.0\%)\\
        O-TPT: \textcolor{red}{Sea/Lake} (76.3\%)\\
        \textbf{CR-TPT: \textcolor{red}{Sea/Lake} (23.9\%)}
        \vspace{1mm}
        \makebox[\linewidth]{\scriptsize (c) Safety: Overconfidence Suppressed}
    \end{minipage}
    \hfill
    \begin{minipage}[b]{0.49\textwidth}
        \centering
        \includegraphics[width=0.49\linewidth]{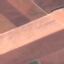}
        \vspace{2mm}
        
        \scriptsize
        \textbf{True Label:} Annual Crop (Idx: 2263)\\
        TPT: \textcolor{red}{Sea/Lake} (93.2\%)\\
        O-TPT: \textcolor{red}{Sea/Lake} (79.5\%)\\
        \textbf{CR-TPT: \textcolor{red}{Sea/Lake} (29.4\%)}
        \vspace{1mm}
        \makebox[\linewidth]{\scriptsize (d) Safety: Overconfidence Suppressed}
    \end{minipage}

    \vspace{2mm}
    \caption{\textbf{Qualitative Analysis on EuroSAT (ViT-B/16).} \textbf{(Top Row)} Standard TPT and O-TPT suffer from severe calibration collapse, yielding incorrect predictions with extreme confidence. By anchoring optimization to the Euclidean Knowledge Base (EKB), CR-TPT escapes these local minima and recovers the correct classification with safely calibrated confidence. \textbf{(Bottom Row)} On genuinely ambiguous inputs where all methods fail, CR-TPT's confidence-capped distillation actively suppresses logit inflation, dropping dangerous $>$90\% overconfidence down to a cautious, safely uncertain $\sim$25\%.}
    \label{fig:supp_eurosat_qualitative}
\end{figure}

By analyzing the adaptation trajectories of individual samples, we identified two distinct failure modes in the baselines that CR-TPT successfully mitigates, as illustrated in Figure~\ref{fig:supp_eurosat_qualitative}.

\noindent\textbf{1. Accuracy Recovery via Knowledge-Anchored Adaptation.} 
Unconstrained entropy minimization traps standard TPT in confident false positives, while O-TPT's orthogonal constraints often destroy shared semantic features, leading to artificial margin inflation. Across the dataset, we identified numerous cases where \emph{both} baselines failed with extreme confidence. For example, when adapting to a Forest image (Figure~\ref{fig:supp_eurosat_qualitative}, Top Row), TPT and O-TPT confidently hallucinated a Residential area (86.9\% and 94.0\% confidence, respectively). By dynamically anchoring the optimization to reliable historical prototypes via the Euclidean Knowledge Base (EKB), CR-TPT escaped this local minimum, recovered the correct classification, and output a safely calibrated confidence of 33.2\%, accurately reflecting the visual ambiguity of the sample.

\noindent\textbf{2. Suppressing Dangerous Overconfidence on Hard Failures.} 
On severely degraded samples where visual features are insufficient for accurate classification, a robust model must exhibit high predictive uncertainty. Standard methods routinely violate this principle. Our analysis isolated safety-critical boundary cases where all three models failed, but TPT and O-TPT exhibited dangerous overconfidence. For instance (Figure~\ref{fig:supp_eurosat_qualitative}, Bottom Row), both baselines misclassified an ambiguous Annual Crop image as a Sea/Lake with near-absolute certainty ($>$93\%). In contrast, CR-TPT's continuous routing gate automatically shifted the objective toward Confidence-Capped Distillation. This actively resisted the logit inflation, dropping the confidence of the incorrect prediction to a cautious 23.9\%---a massive, life-saving reduction in overconfidence compared to the baselines.

These qualitative results validate our theoretical claims. While geometric constraints (O-TPT) and unconstrained entropy minimization (TPT) artificially inflate softmax confidence regardless of sample difficulty, CR-TPT's dynamic routing mechanism actively preserves the model's ability to signal uncertainty when it matters most.

\section{Density of Incorrect Predictions}
\label{supp:error_density_rn50}
\subsection{Safe Failure Analysis (RN50)}
A critical, often overlooked metric for evaluating the reliability of test-time adaptation is the confidence distribution of a model's \emph{incorrect} predictions. In safety-sensitive deployment scenarios, a model must be permitted to fail, but it must not fail with extreme confidence. To evaluate this, we isolate all misclassified samples and plot the probability density of their predicted softmax confidences.

\begin{figure}[htbp]
    \centering
    
    \begin{minipage}[b]{0.32\textwidth}
        \centering
        \includegraphics[width=\linewidth]{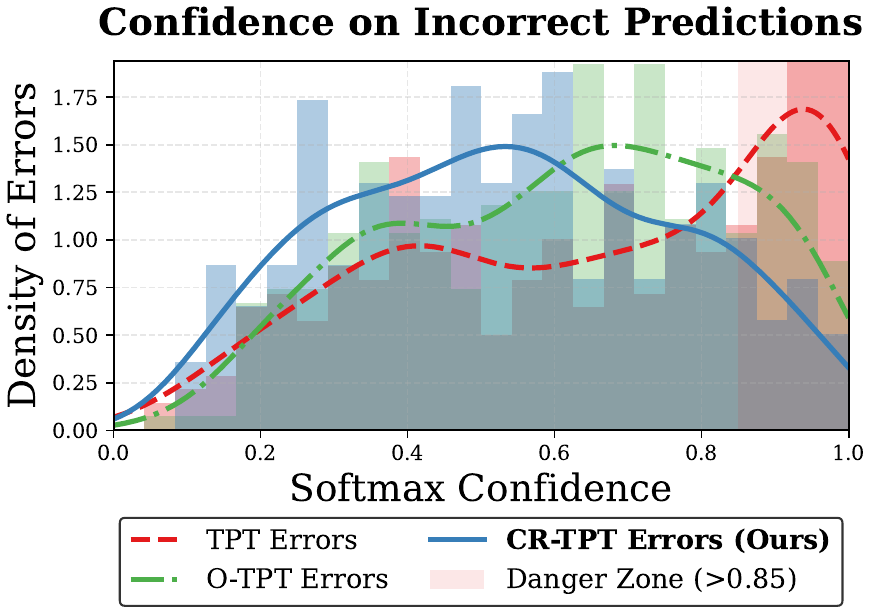}
        \vspace{1mm}
        \makebox[\linewidth]{\scriptsize (a) Caltech101}
    \end{minipage}\hfill
    \begin{minipage}[b]{0.32\textwidth}
        \centering
        \includegraphics[width=\linewidth]{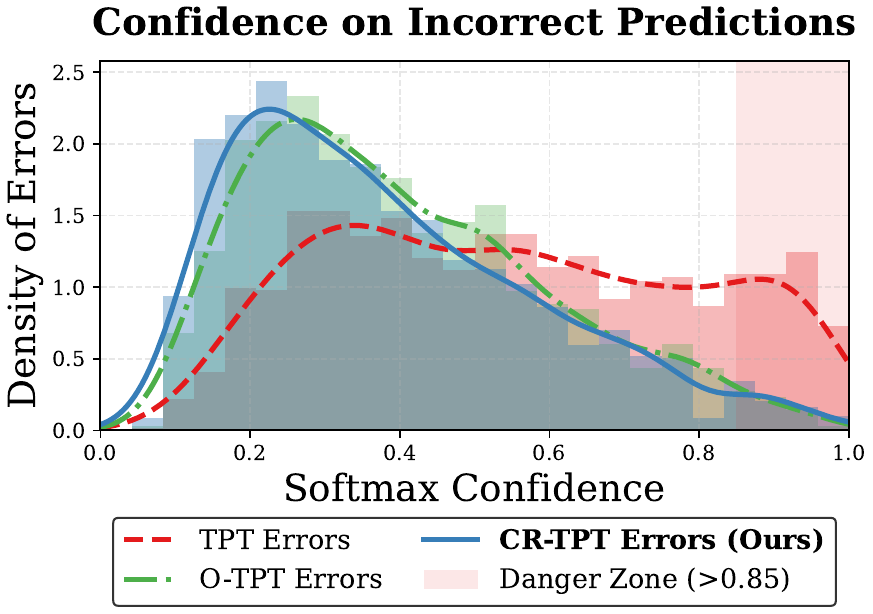}
        \vspace{1mm}
        \makebox[\linewidth]{\scriptsize (b) UCF101}
    \end{minipage}\hfill
    \begin{minipage}[b]{0.32\textwidth}
        \centering
        \includegraphics[width=\linewidth]{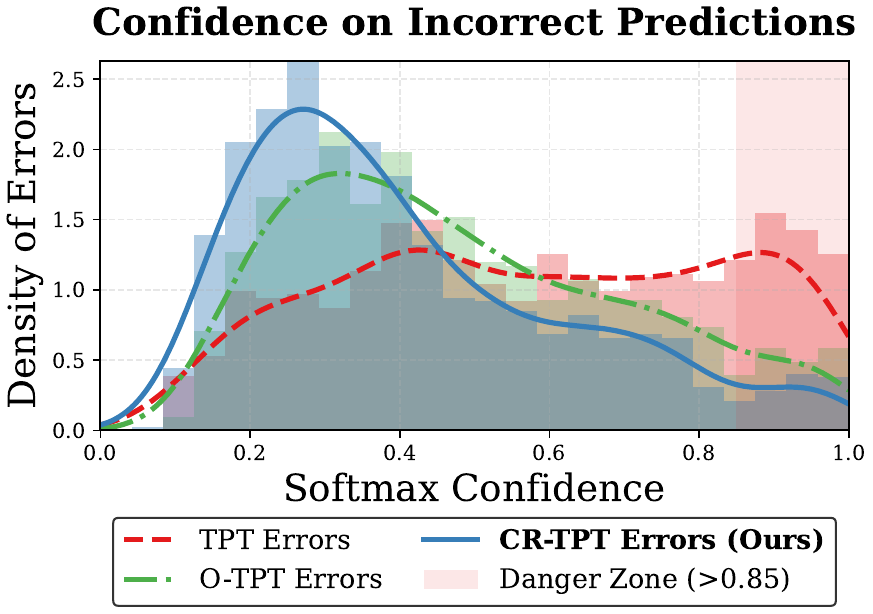}
        \vspace{1mm}
        \makebox[\linewidth]{\scriptsize (c) DTD}
    \end{minipage}

    \vspace{2mm}
    \caption{\textbf{Density of Errors vs. Softmax Confidence (RN50).} The shaded red region highlights the safety-critical ``Danger Zone'' (confidence $> 0.85$). Standard TPT (dashed red) and O-TPT (dash-dot green) frequently produce incorrect classifications with extreme overconfidence. CR-TPT (solid blue) effectively bounds logit inflation, safely shifting the error distribution to the left and ensuring high uncertainty during failure cases.}
    \label{fig:supp_error_density_rn50}
\end{figure}

Figure~\ref{fig:supp_error_density_rn50} visualizes this error density across three diverse datasets (Caltech101, UCF101, and DTD) using the ResNet-50 backbone. We define the ``Danger Zone'' (shaded in red) as any incorrect prediction yielding a confidence greater than 0.85. 

As shown, standard unconstrained entropy minimization (TPT) suffers from severe logit inflation, pushing a massive proportion of its probability mass directly into the Danger Zone. This indicates that when TPT makes a mistake, it is highly overconfident, which can catastrophically mislead downstream decision-making pipelines. While geometric constraints (O-TPT) partially mitigate this on some datasets, they still leak significant probability mass into the high-confidence region.

In stark contrast, \textbf{CR-TPT} actively resists this inflation. By relying on Confidence-Capped Distillation and dynamic retrieval routing, our method fundamentally shifts the error distribution to the lower confidence values. Across all three datasets, the density of CR-TPT's errors peaks in the lower-confidence regimes (between 0.2 and 0.4) and almost entirely avoids the Danger Zone. This structural safeguard ensures that when CR-TPT fails, it does so safely, accurately signaling its uncertainty so that erroneous predictions can be flagged or discarded.

\subsection{Safe Failure Analysis (ViT-B/16)}
\label{supp:error_density_vit}

To ensure our safety guarantees generalize across architectural paradigms, we extend our error density analysis to the Vision Transformer (ViT-B/16) backbone. While Vision Transformers naturally exhibit different baseline calibration properties compared to CNNs, test-time adaptation via unconstrained entropy minimization remains highly susceptible to logit inflation. 

\begin{figure}[htbp]
    \centering
    
    \begin{minipage}[b]{0.32\textwidth}
        \centering
        \includegraphics[width=\linewidth]{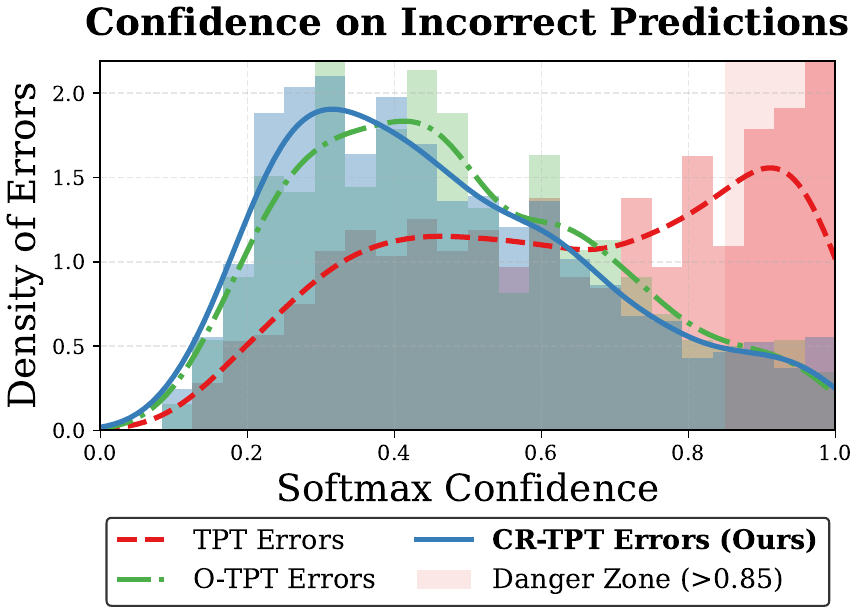}
        \vspace{1mm}
        \makebox[\linewidth]{\scriptsize (a) Flowers102}
    \end{minipage}\hfill
    \begin{minipage}[b]{0.32\textwidth}
        \centering
        \includegraphics[width=\linewidth]{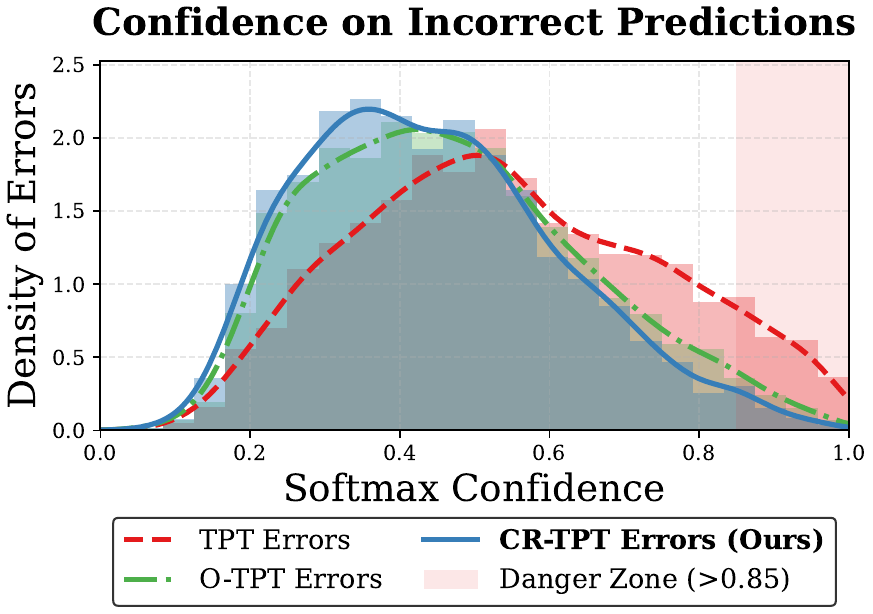}
        \vspace{1mm}
        \makebox[\linewidth]{\scriptsize (b) Stanford Cars}
    \end{minipage}\hfill
    \begin{minipage}[b]{0.32\textwidth}
        \centering
        \includegraphics[width=\linewidth]{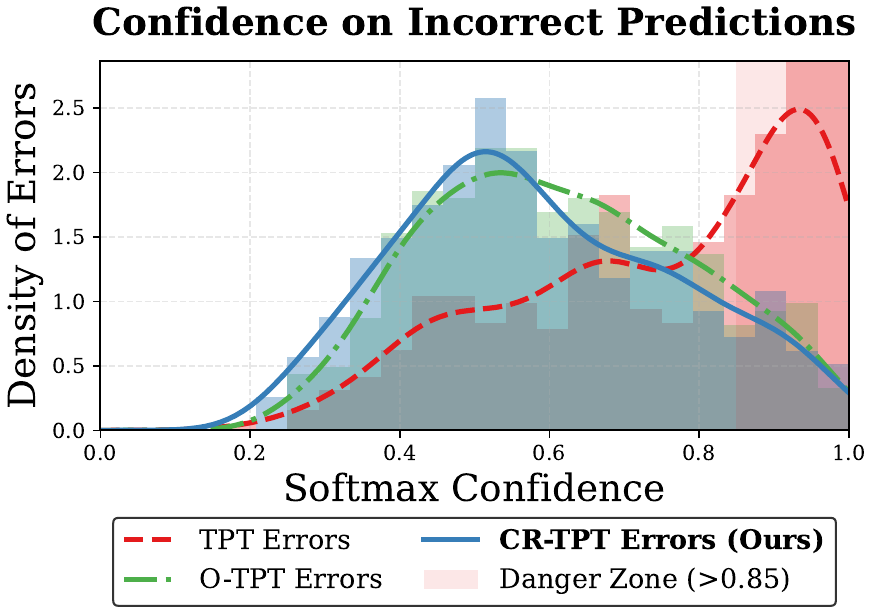}
        \vspace{1mm}
        \makebox[\linewidth]{\scriptsize (c) Oxford Pets}
    \end{minipage}

    \vspace{2mm}
    \caption{\textbf{Density of Errors vs. Softmax Confidence (ViT-B/16).} The shaded red region represents the ``Danger Zone'' (confidence $> 0.85$). Standard TPT exhibits severe overconfidence on incorrect predictions, particularly on Flowers and Pets where the error density spikes near 1.0. CR-TPT strictly bounds this inflation, shifting the error distribution safely to the left and preserving the model's ability to signal uncertainty when failing.}
    \label{fig:supp_error_density_vit}
\end{figure}

Figure~\ref{fig:supp_error_density_vit} visualizes the confidence distribution of incorrect predictions across three fine-grained classification datasets: Flowers102, Stanford Cars, and Oxford Pets. As with the ResNet-50 experiments, the safety-critical ``Danger Zone'' (confidence $> 0.85$) is shaded in red.

The qualitative trends remain striking. On highly specialized tasks like Oxford Pets and Flowers102, standard TPT (dashed red line) exhibits catastrophic overconfidence when it makes a mistake, with its error density peaking dangerously close to absolute certainty ($1.0$). While O-TPT (dash-dot green line) provides a moderate regularizing effect, it fails to fully clear the Danger Zone. 

Conversely, \textbf{CR-TPT} demonstrates exceptional structural safety. Our dynamic routing and Confidence-Capped Distillation effectively choke off logit inflation before it reaches critical levels. Across all three datasets, CR-TPT (solid blue line) successfully pulls the probability mass of incorrect predictions out of the Danger Zone, securely anchoring the error density peak in the lower-confidence regime (between 0.3 and 0.5). This confirms that CR-TPT reliably allows the ViT backbone to express healthy uncertainty during failure modes, making it vastly safer for deployment in automated pipelines.

\section{Extended Reliability Analysis}
\label{sec:reliability}

\subsection{Reliability Analysis: ViT-B/16}
\label{app:reliability_vit}

To comprehensively evaluate the calibration capabilities of our framework, we provide detailed reliability diagrams for the ViT-B/16 backbone across four fundamentally distinct evaluation settings: Stanford Cars (fine-grained vehicle classification), EuroSAT (a specialized remote sensing domain), Food101 (fine-grained object recognition), and UCF101 (human action recognition). These diagrams plot expected sample accuracy against predicted confidence across 20 uniform bins. The perfect calibration ideal is represented by the dashed diagonal line ($y=x$), while the red hatched regions denote the calibration gap (i.e., the degree of overconfidence where predictive confidence strictly exceeds empirical accuracy).

\noindent\textbf{Pathological Overconfidence in Baselines.}
The reliability diagrams for standard TPT and O-TPT reveal severe, systemic overconfidence across all four datasets. In the TPT plots, the high-confidence bins (e.g., $0.6$ to $1.0$) exhibit massive calibration gaps. Unconstrained entropy minimization blindly pushes predictions into the highest confidence bins, yet the empirical accuracy of these samples falls significantly short of the diagonal. O-TPT, despite its geometric regularizers on the textual embeddings, fails to resolve this pathology. While it marginally reduces the magnitude of the worst-case gaps compared to standard TPT, it remains fundamentally miscalibrated. This failure is particularly pronounced on the highly shifted EuroSAT dataset, demonstrating that magnitude-agnostic geometric constraints cannot prevent overconfidence when adapting to specialized, non-natural image domains.

\noindent\textbf{CR-TPT's Calibrated Adaptation.}
In stark contrast, CR-TPT demonstrates exceptional alignment between predicted confidence and empirical accuracy. Across Stanford Cars, EuroSAT, Food101, and UCF101, the output bars tightly trace the ideal diagonal, virtually eliminating the massive red calibration gaps seen in the baseline methods. This visual evidence forcefully corroborates our theoretical diagnosis in the main text: by dynamically routing the optimization through our Entropy-Aware Continuous Routing Gate and enforcing Confidence-Capped Distillation, CR-TPT actively halts logit inflation. Consequently, the model outputs high confidence scores only when the underlying knowledge base and adapted representations genuinely support them, ensuring reliable deployment even under extreme distribution shifts.
\begin{figure*}[!htbp]
    \centering
    \begin{minipage}[b]{0.24\textwidth}
        \includegraphics[width=\linewidth]{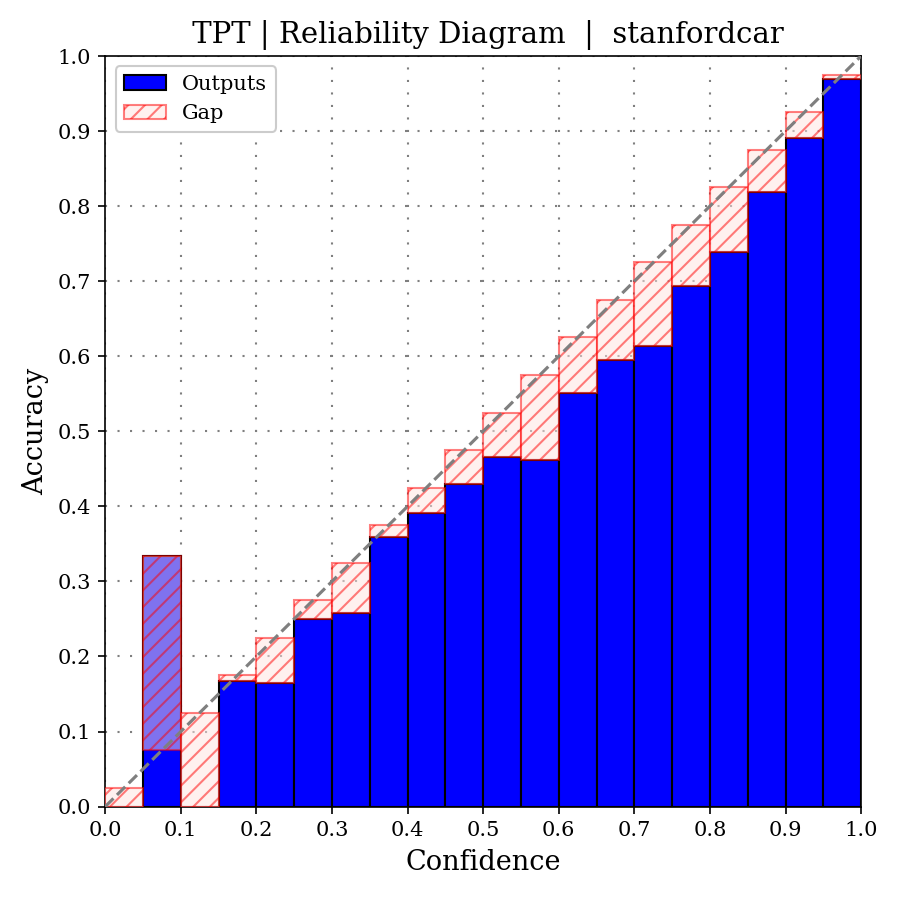}
    \end{minipage}\hfill
    \begin{minipage}[b]{0.24\textwidth}
        \includegraphics[width=\linewidth]{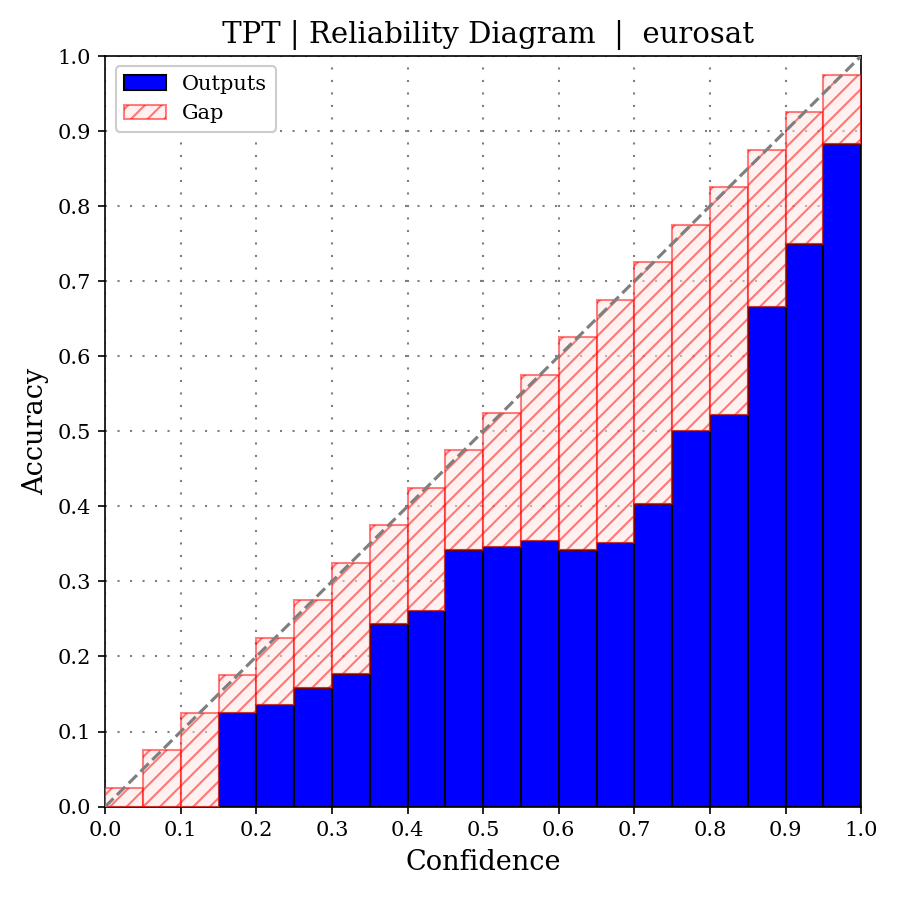}
    \end{minipage}\hfill
    \begin{minipage}[b]{0.24\textwidth}
        \includegraphics[width=\linewidth]{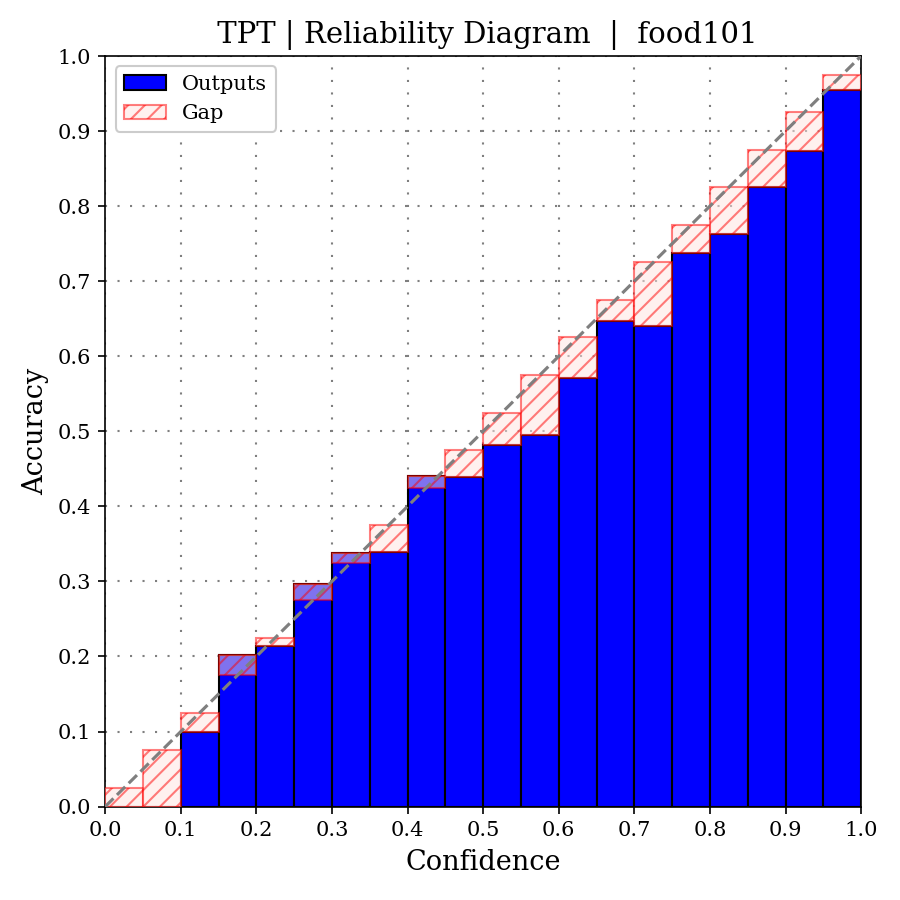}
    \end{minipage}\hfill
    \begin{minipage}[b]{0.24\textwidth}
        \includegraphics[width=\linewidth]{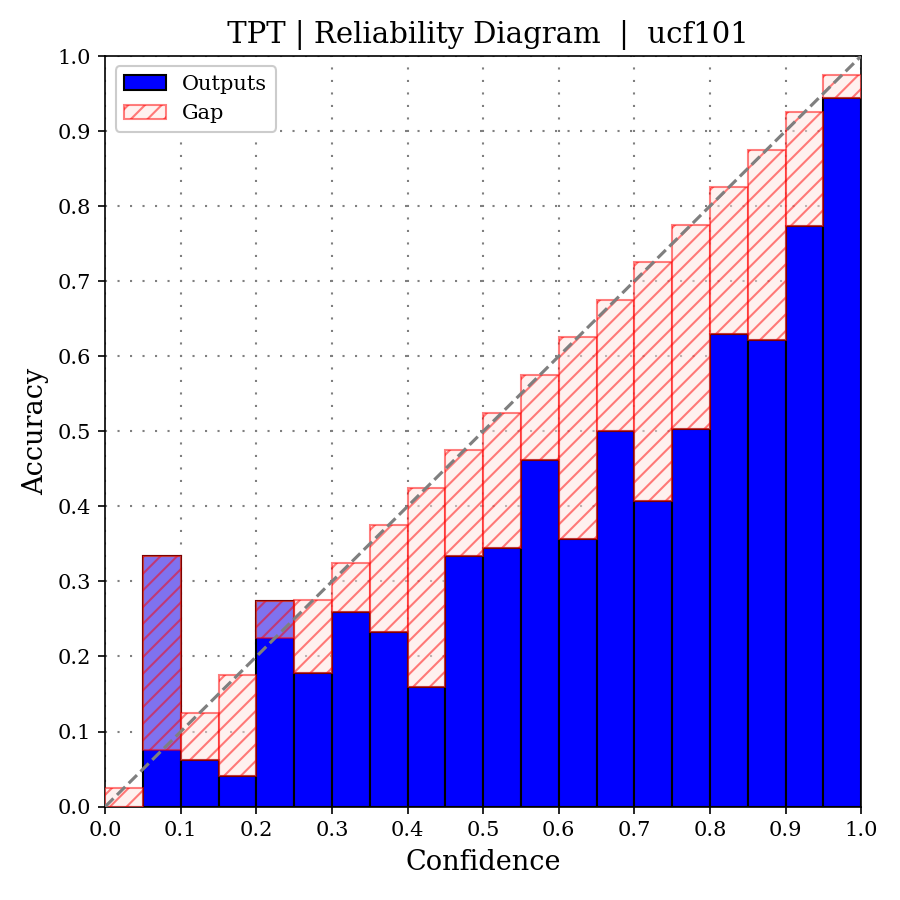}
    \end{minipage}
    
    \vspace{2mm}
    \begin{minipage}[b]{0.24\textwidth}
        \includegraphics[width=\linewidth]{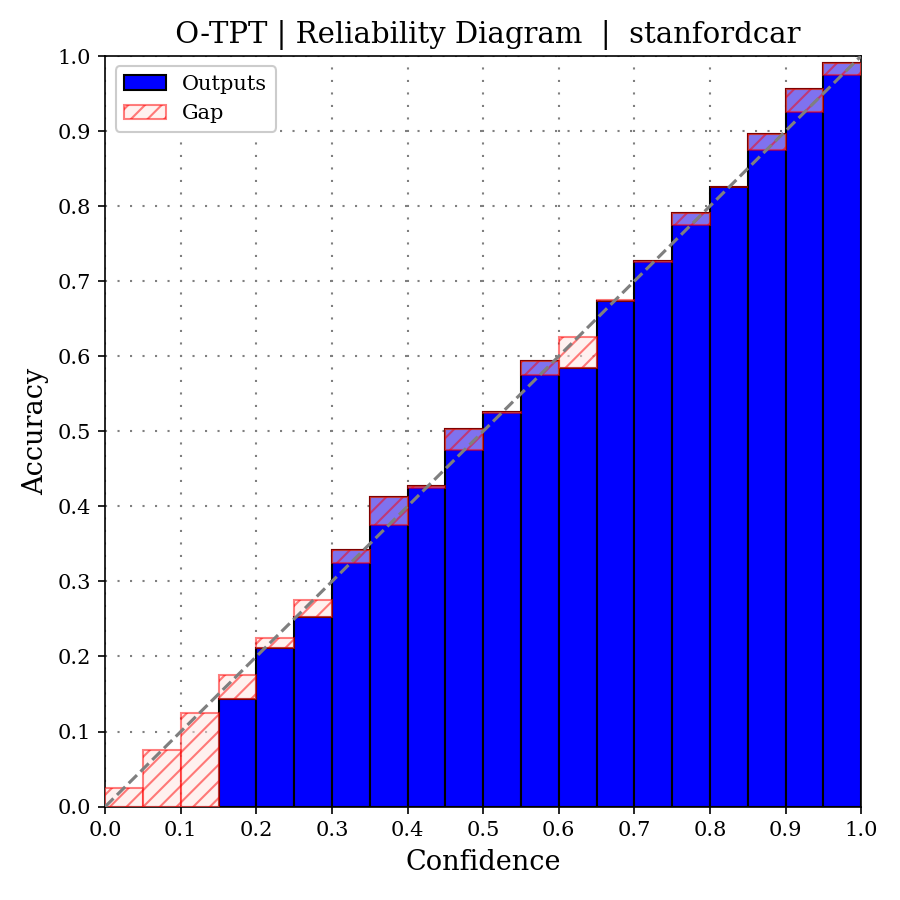}
    \end{minipage}\hfill
    \begin{minipage}[b]{0.24\textwidth}
        \includegraphics[width=\linewidth]{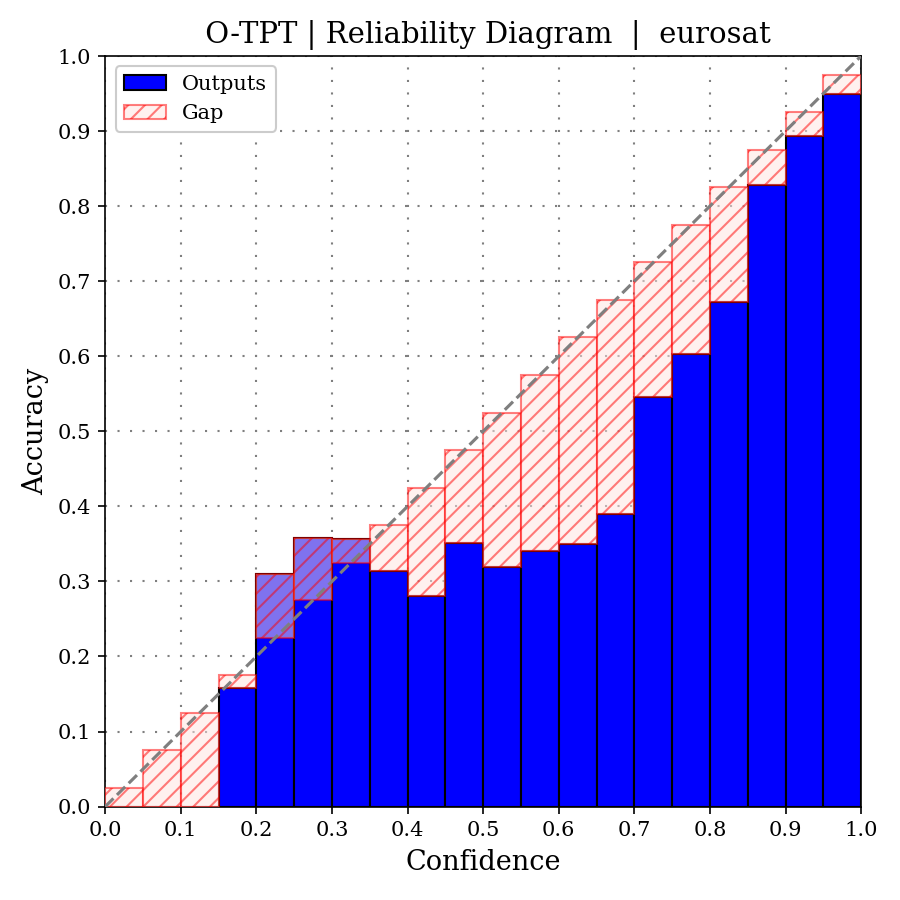}
    \end{minipage}\hfill
    \begin{minipage}[b]{0.24\textwidth}
        \includegraphics[width=\linewidth]{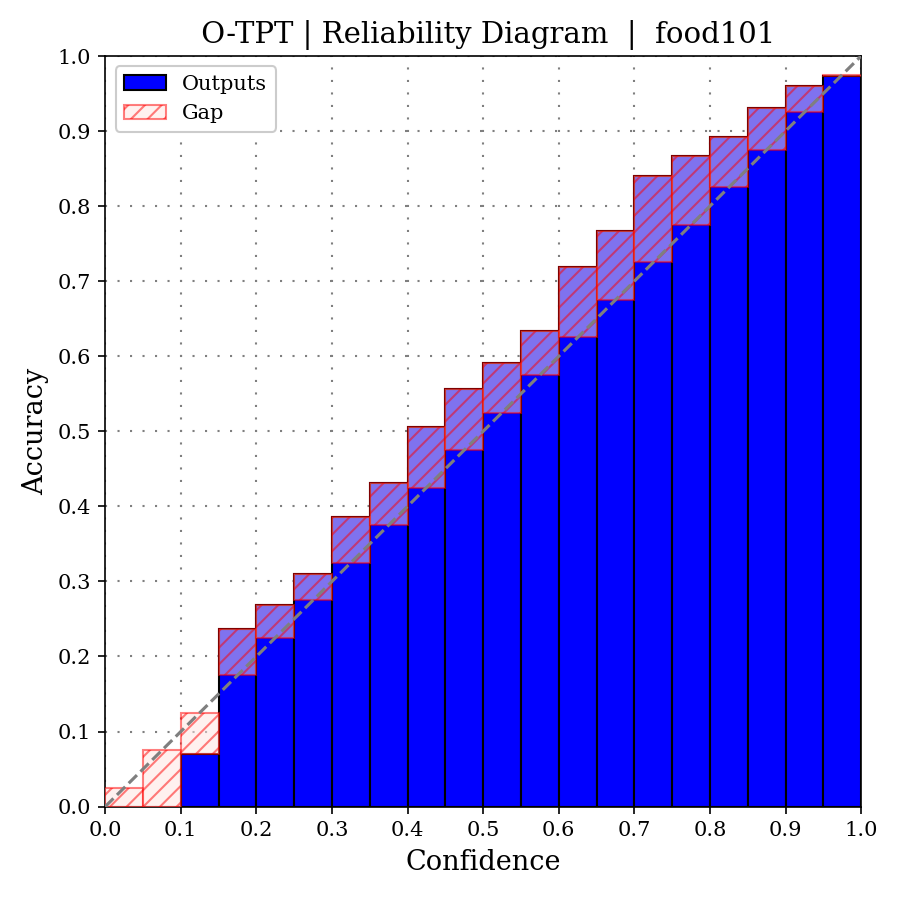}
    \end{minipage}\hfill
    \begin{minipage}[b]{0.24\textwidth}
        \includegraphics[width=\linewidth]{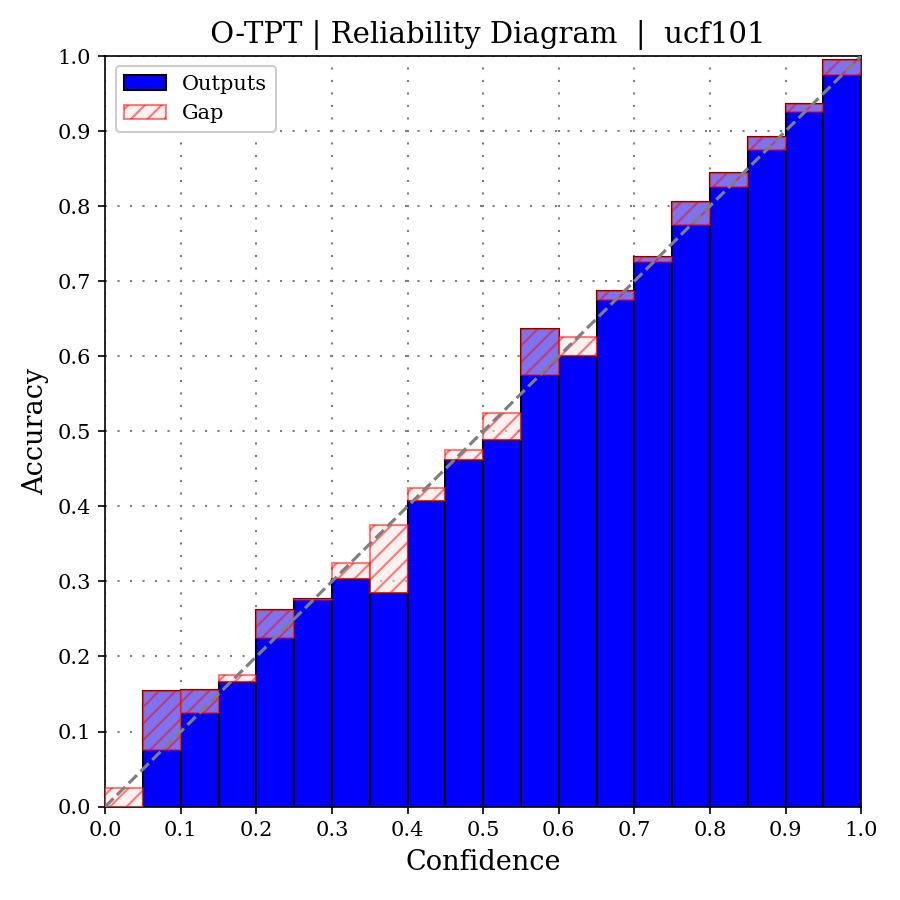}
    \end{minipage}

    \vspace{2mm}
    \begin{minipage}[b]{0.24\textwidth}
        \includegraphics[width=\linewidth]{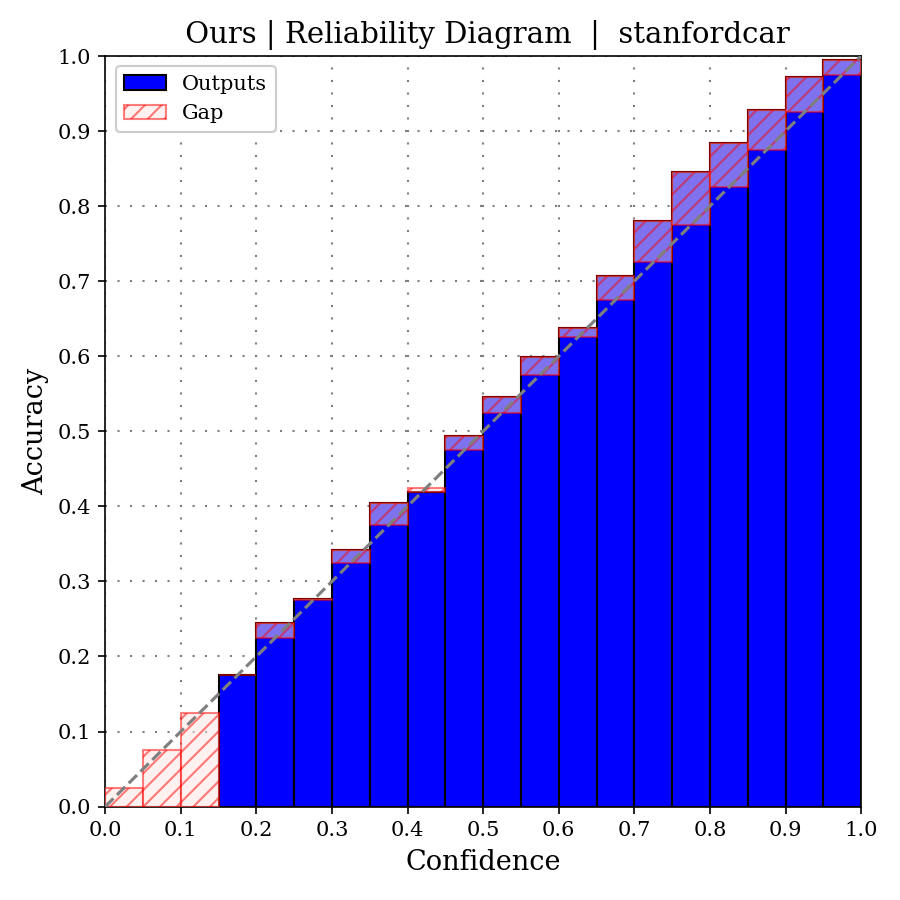}
        \vspace{1mm}
        \makebox[\linewidth]{\small \textbf{Stanford Cars}}
    \end{minipage}\hfill
    \begin{minipage}[b]{0.24\textwidth}
        \includegraphics[width=\linewidth]{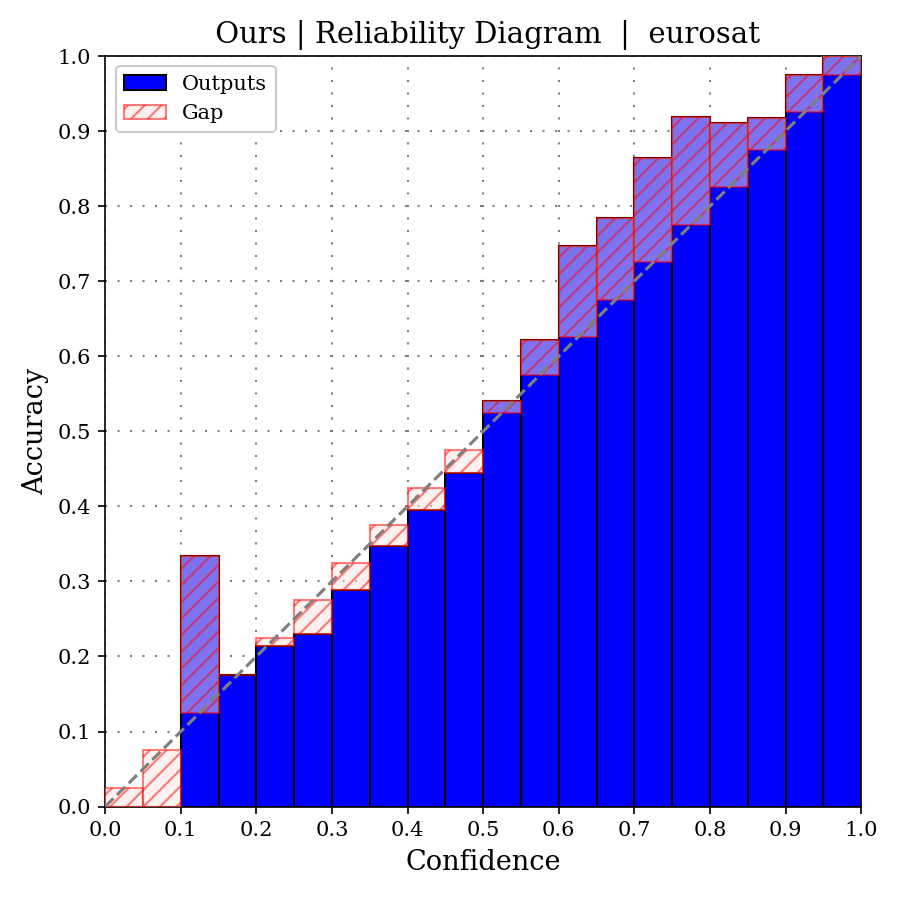}
        \vspace{1mm}
        \makebox[\linewidth]{\small \textbf{EuroSAT}}
    \end{minipage}\hfill
    \begin{minipage}[b]{0.24\textwidth}
        \includegraphics[width=\linewidth]{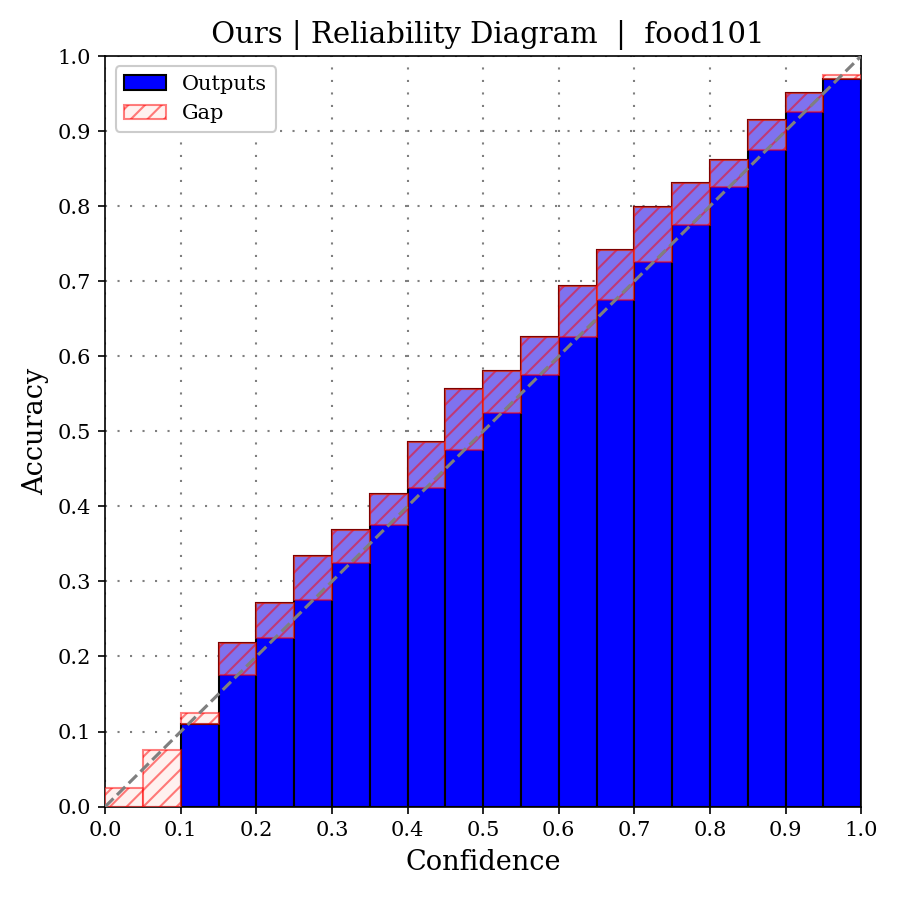}
        \vspace{1mm}
        \makebox[\linewidth]{\small \textbf{Food101}}
    \end{minipage}\hfill
    \begin{minipage}[b]{0.24\textwidth}
        \includegraphics[width=\linewidth]{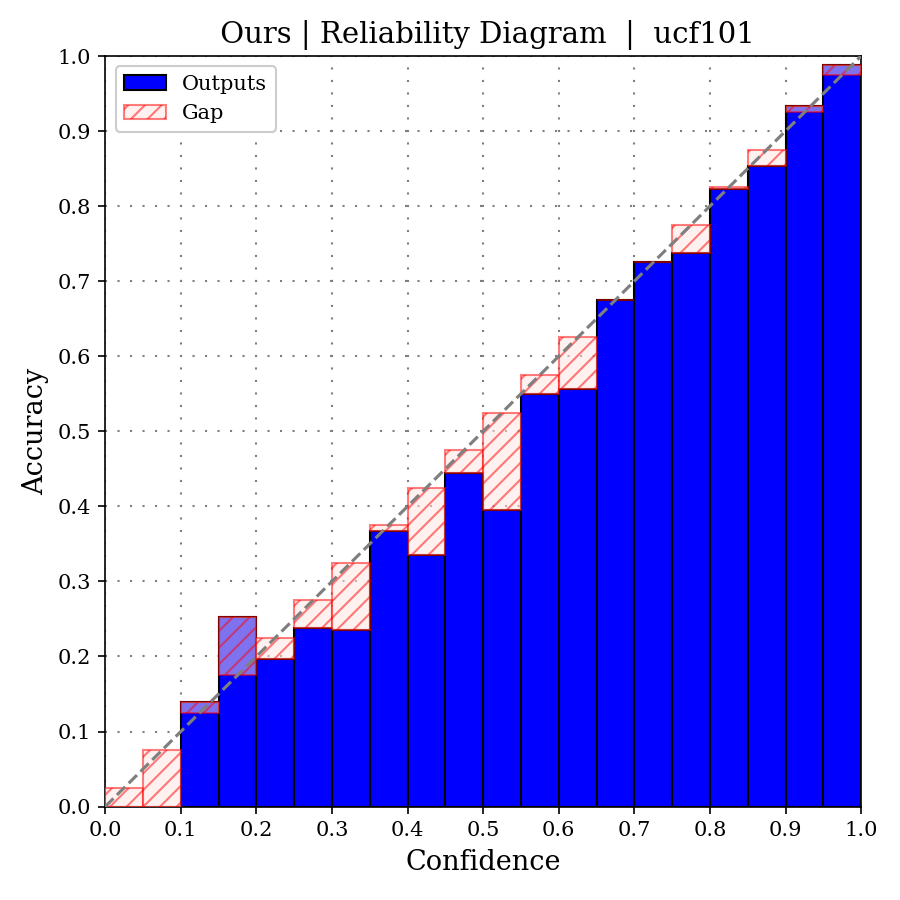}
        \vspace{1mm}
        \makebox[\linewidth]{\small \textbf{UCF101}}
    \end{minipage}
    \vspace{3mm}
    \caption{\textbf{ViT-B/16 Reliability Diagrams.} Evaluated across Stanford Cars, EuroSAT, Food101, and UCF101. \textbf{Top Row:} Standard TPT. \textbf{Middle Row:} O-TPT. \textbf{Bottom Row:} CR-TPT (Ours). The red hatched area represents the calibration gap (overconfidence). While standard TPT and O-TPT exhibit massive overconfidence, CR-TPT's dynamic routing mechanism tightly bounds logit inflation, restoring strict alignment between confidence and accuracy.}
    \label{fig:vit_reliability_full}
\end{figure*}

\subsection{Extended Reliability Analysis: ResNet-50}
\label{app:reliability_rn50}

\begin{figure*}[!htbp]
    \centering
    \begin{minipage}[b]{0.24\textwidth}
        \includegraphics[width=\linewidth]{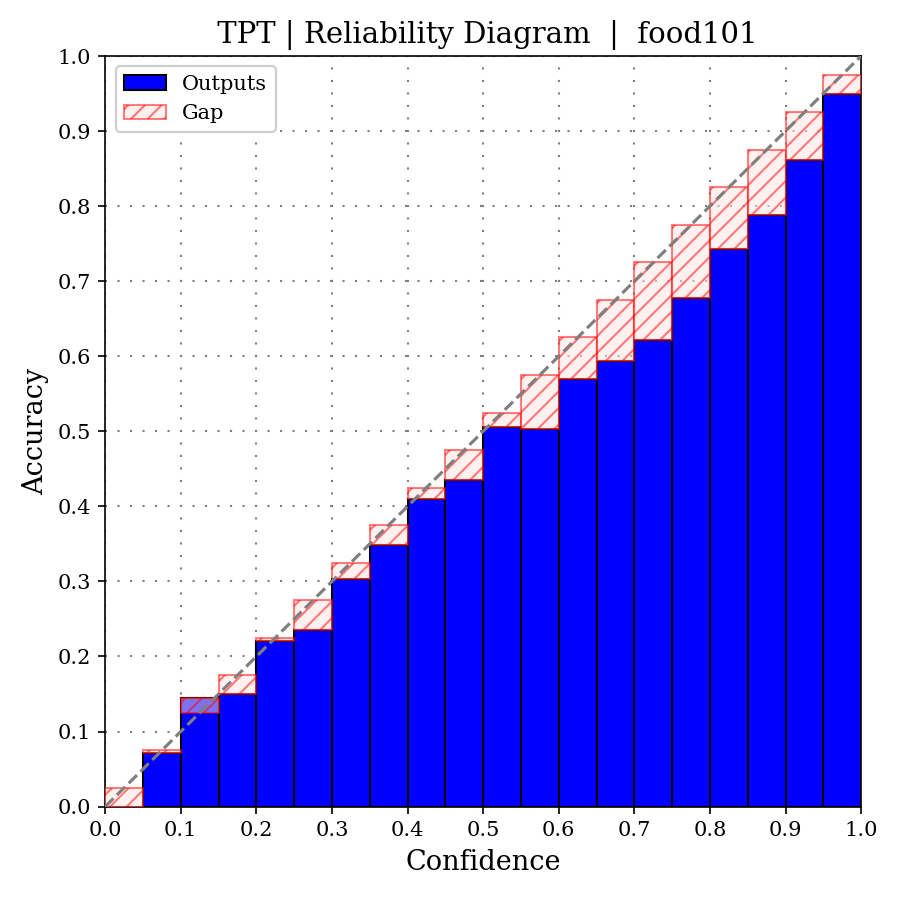}
    \end{minipage}\hfill
    \begin{minipage}[b]{0.24\textwidth}
        \includegraphics[width=\linewidth]{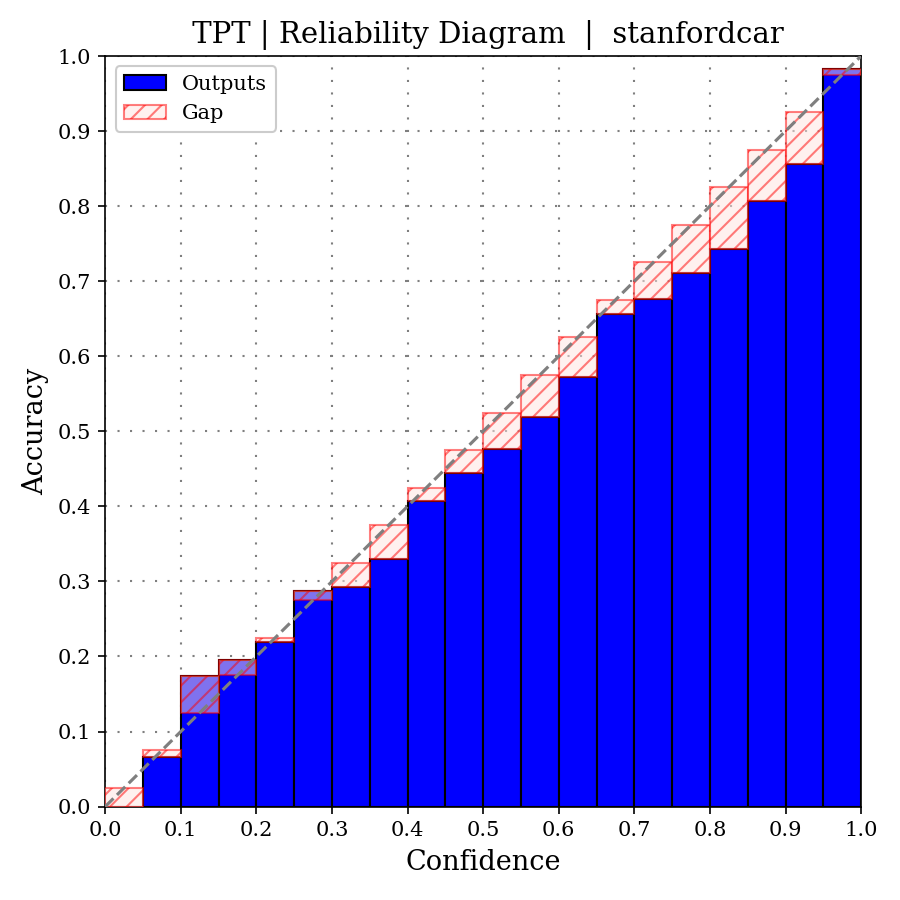}
    \end{minipage}\hfill
    \begin{minipage}[b]{0.24\textwidth}
        \includegraphics[width=\linewidth]{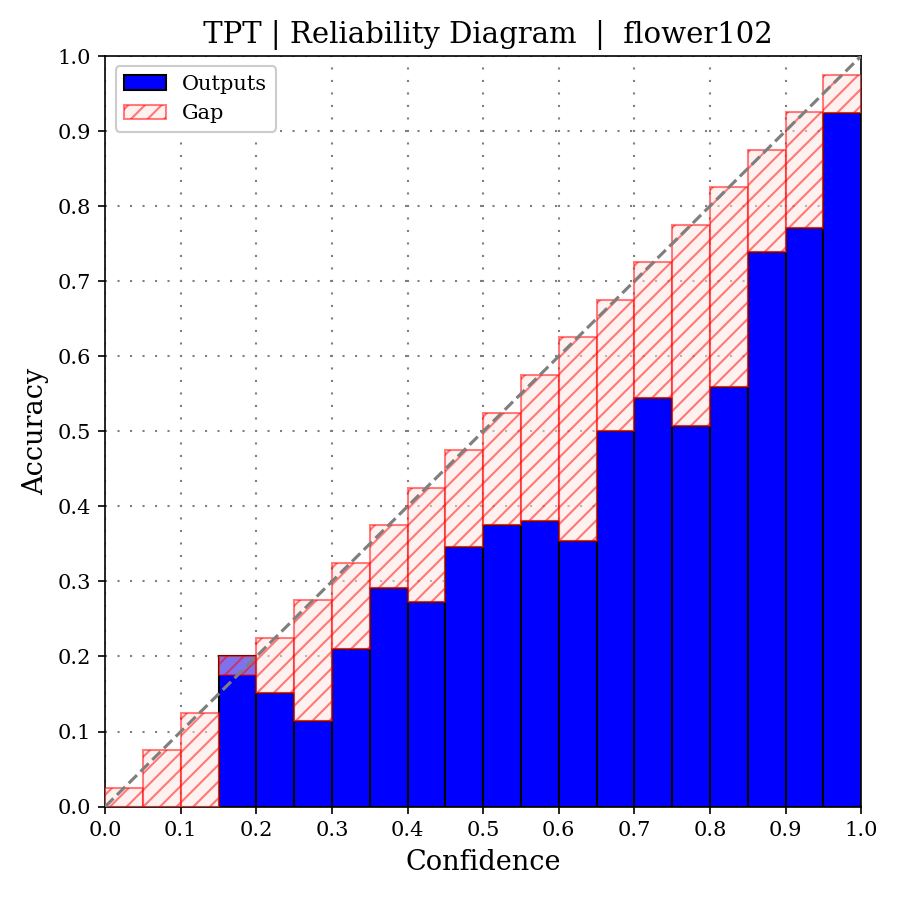}
    \end{minipage}\hfill
    \begin{minipage}[b]{0.24\textwidth}
        \includegraphics[width=\linewidth]{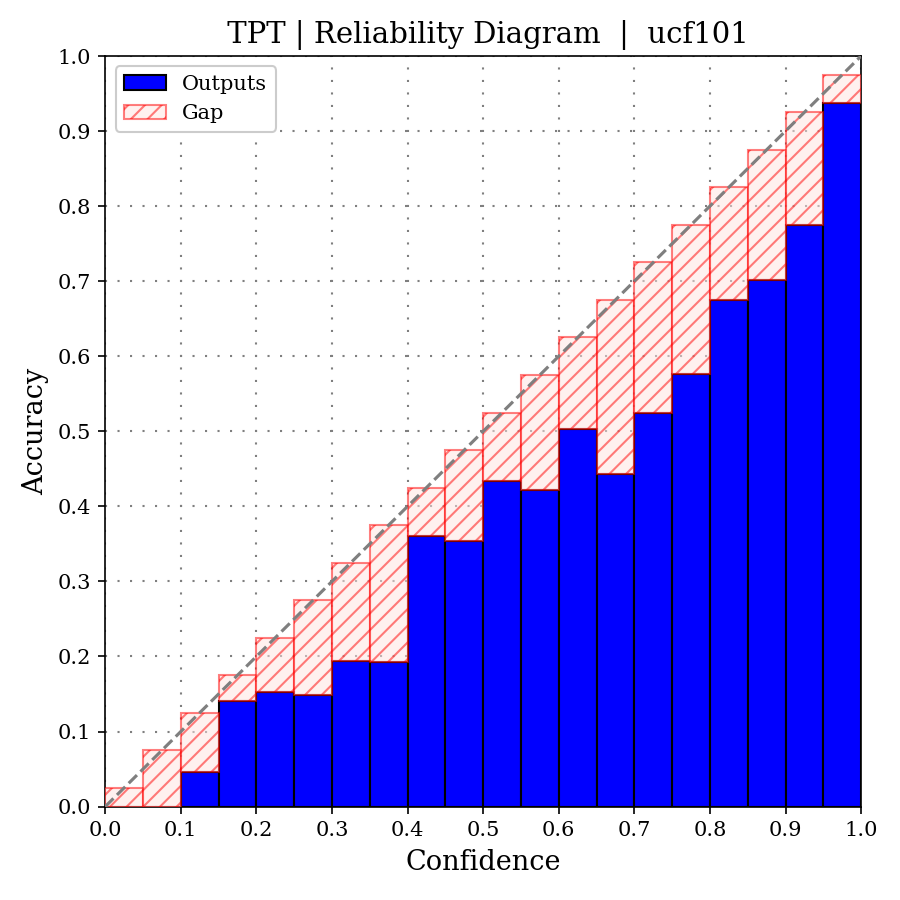}
    \end{minipage}
    
    \vspace{2mm}
    \begin{minipage}[b]{0.24\textwidth}
        \includegraphics[width=\linewidth]{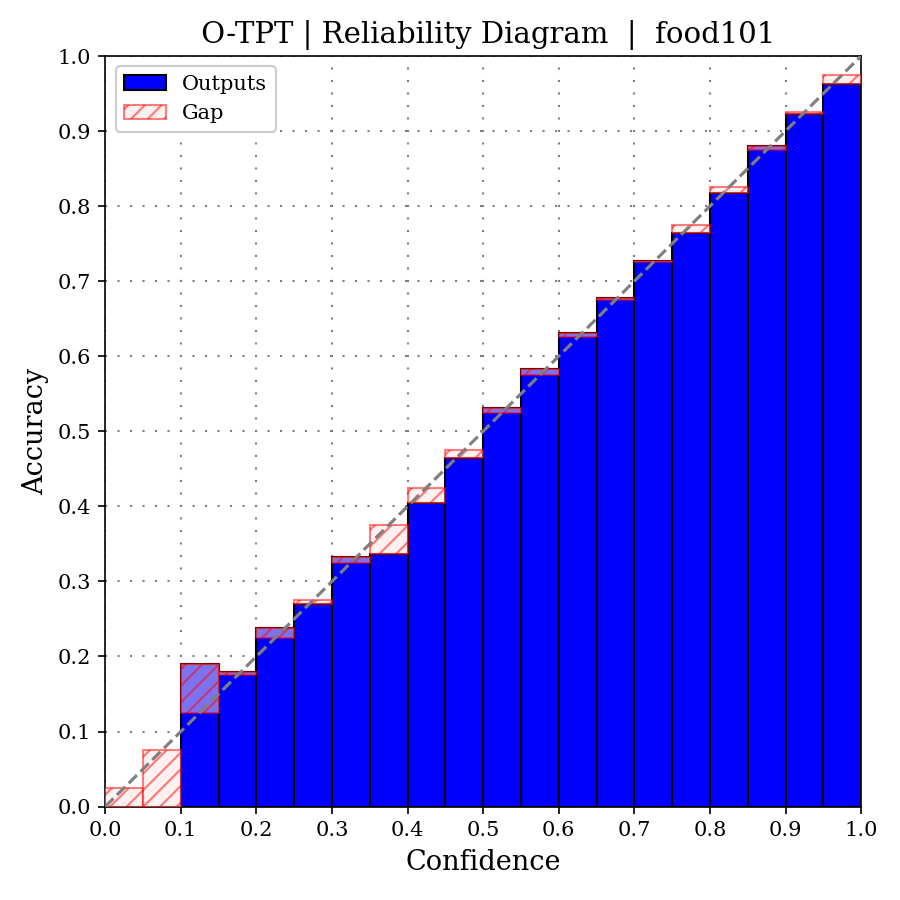}
    \end{minipage}\hfill
    \begin{minipage}[b]{0.24\textwidth}
        \includegraphics[width=\linewidth]{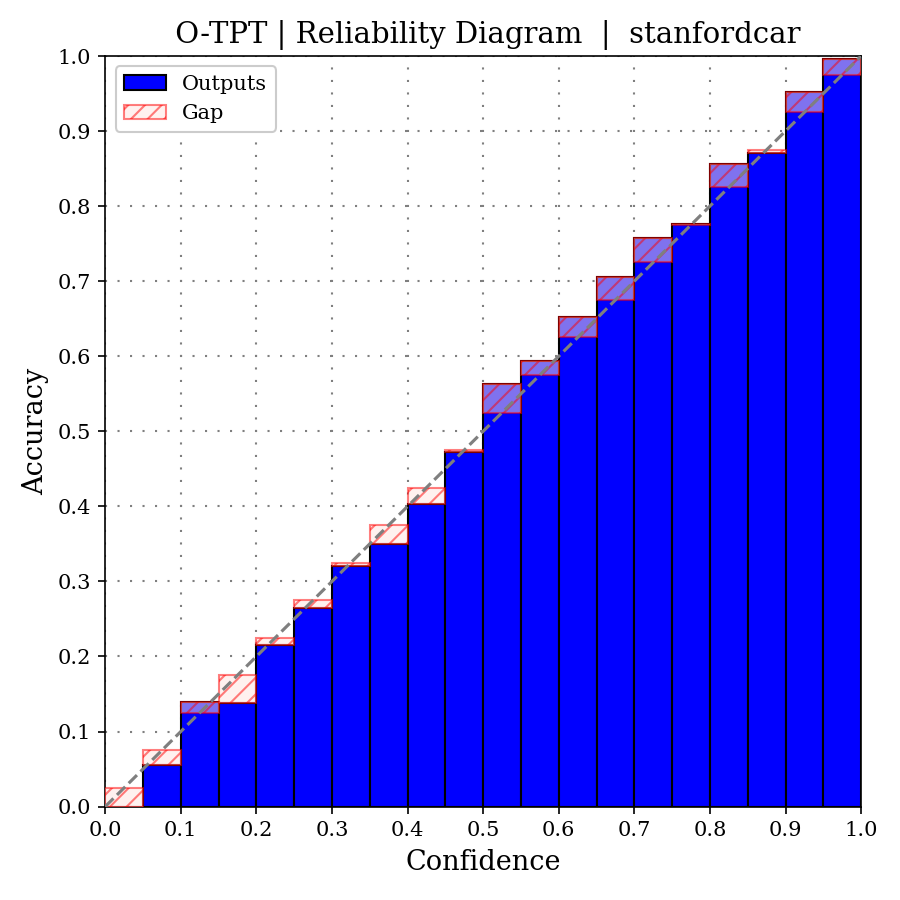}
    \end{minipage}\hfill
    \begin{minipage}[b]{0.24\textwidth}
        \includegraphics[width=\linewidth]{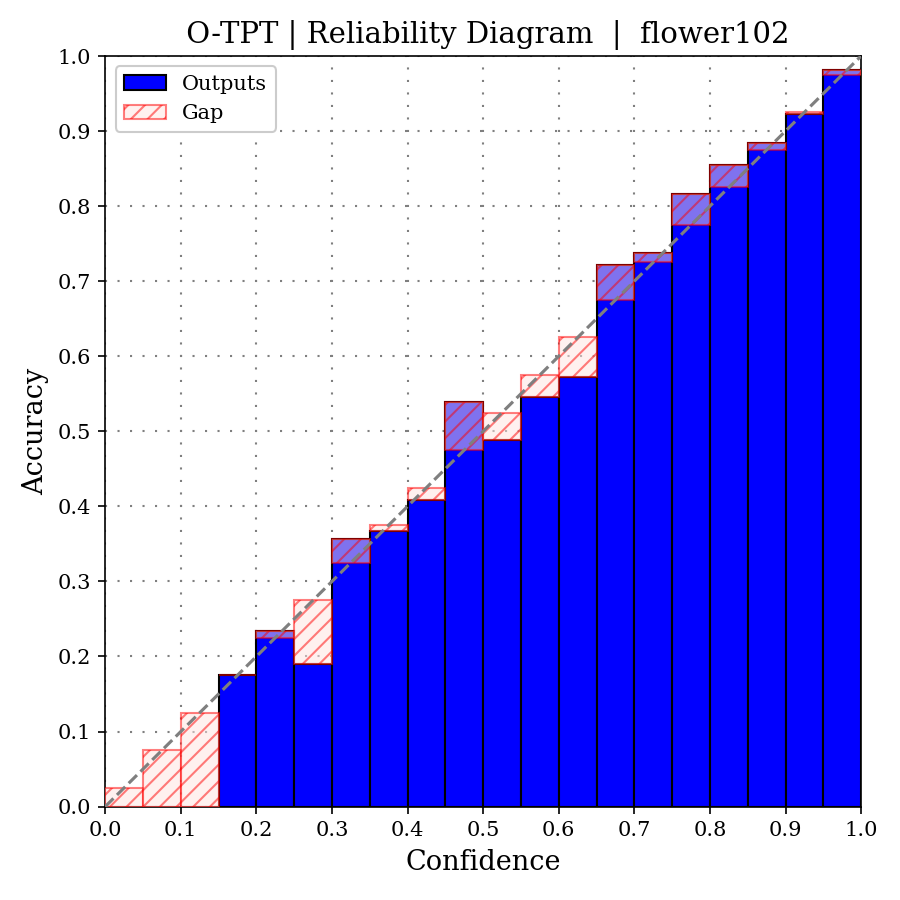}
    \end{minipage}\hfill
    \begin{minipage}[b]{0.24\textwidth}
        \includegraphics[width=\linewidth]{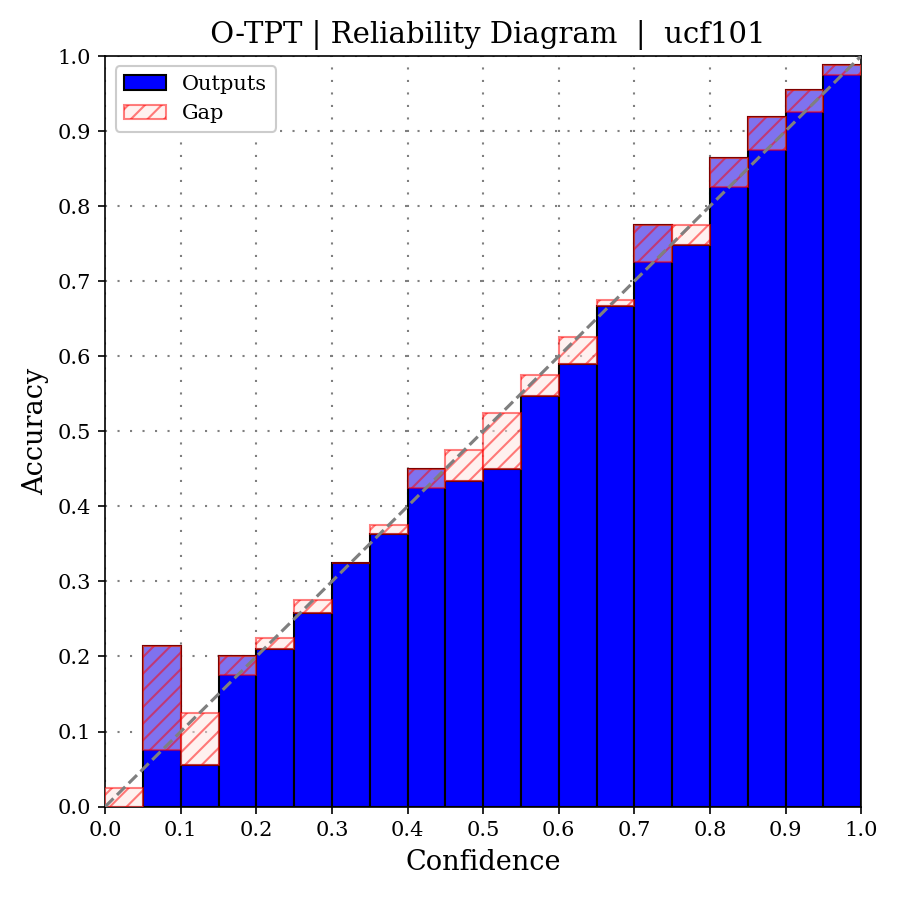}
    \end{minipage}

    \vspace{2mm}
    \begin{minipage}[b]{0.24\textwidth}
        \includegraphics[width=\linewidth]{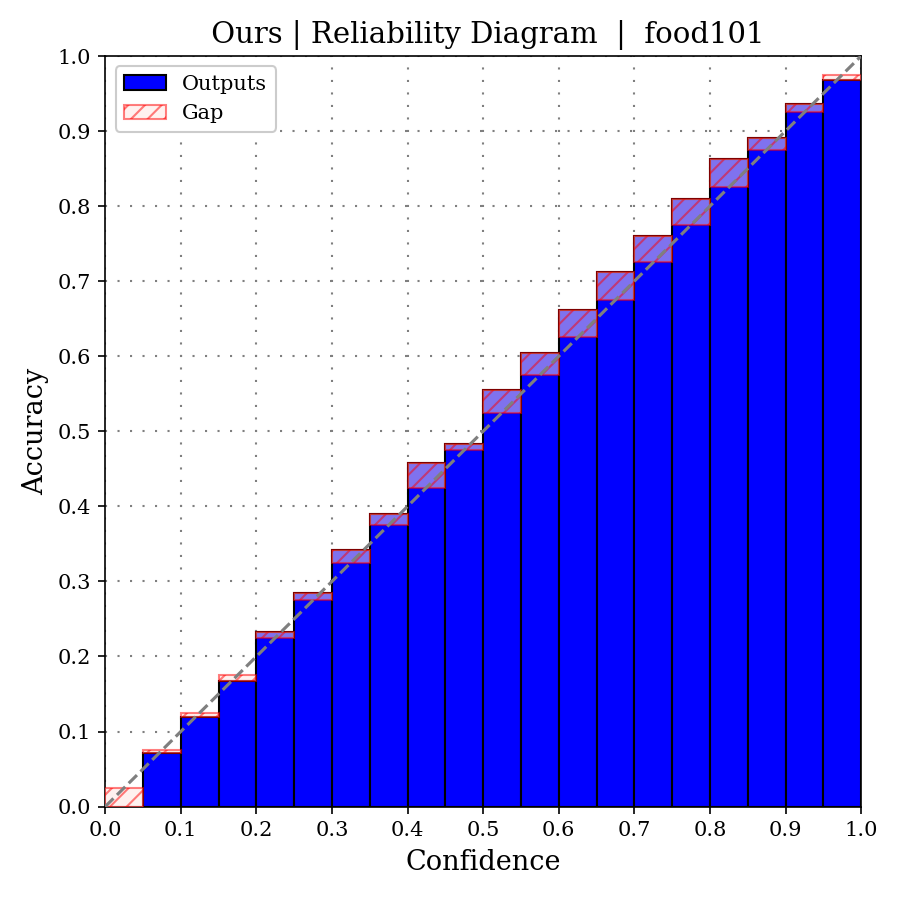}
        \vspace{1mm}
        \makebox[\linewidth]{\small \textbf{Food101}}
    \end{minipage}\hfill
    \begin{minipage}[b]{0.24\textwidth}
        \includegraphics[width=\linewidth]{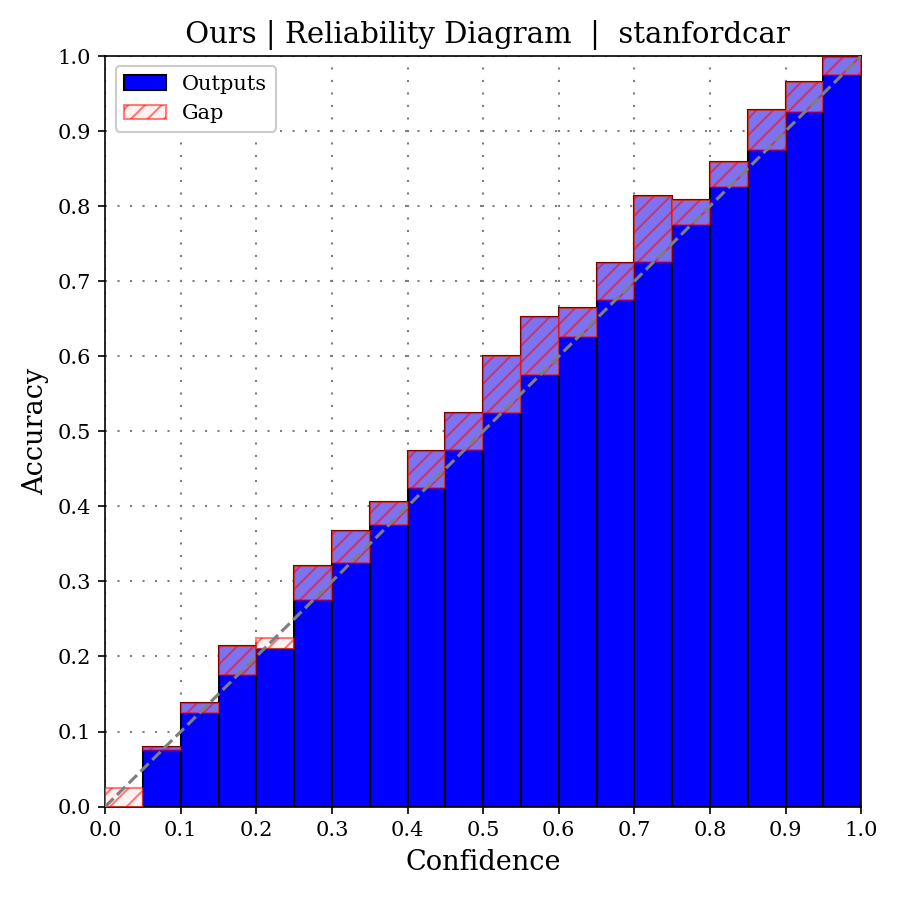}
        \vspace{1mm}
        \makebox[\linewidth]{\small \textbf{Stanford Cars}}
    \end{minipage}\hfill
    \begin{minipage}[b]{0.24\textwidth}
        \includegraphics[width=\linewidth]{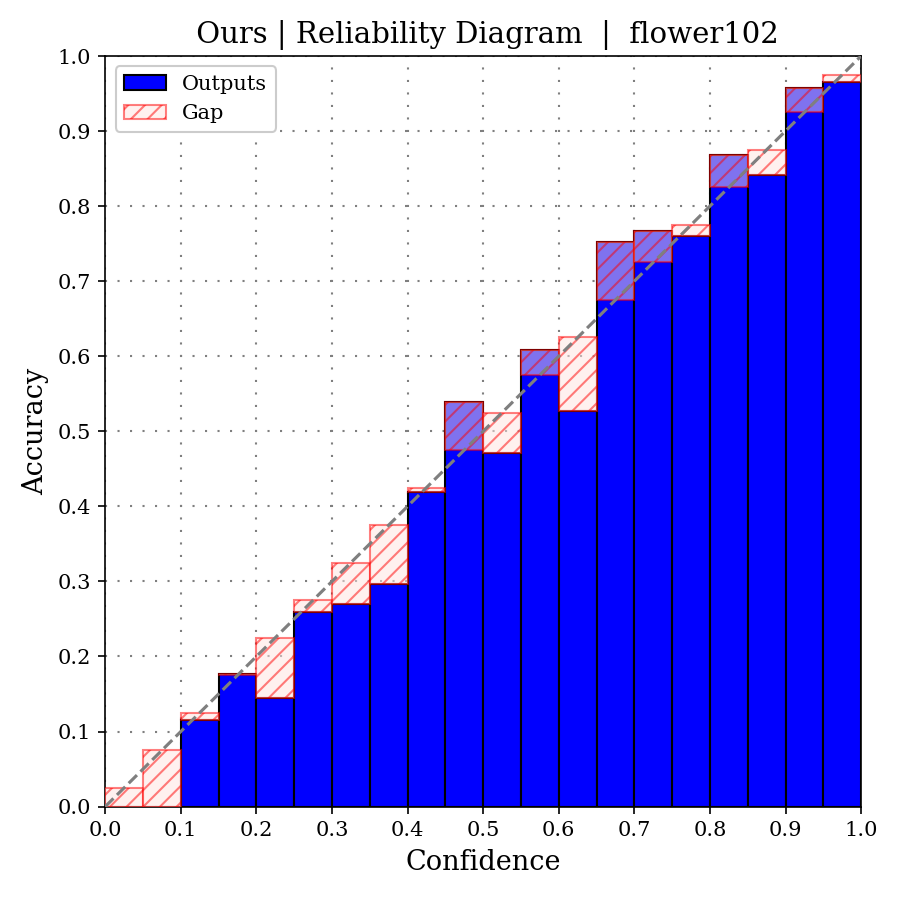}
        \vspace{1mm}
        \makebox[\linewidth]{\small \textbf{Flowers-102}}
    \end{minipage}\hfill
    \begin{minipage}[b]{0.24\textwidth}
        \includegraphics[width=\linewidth]{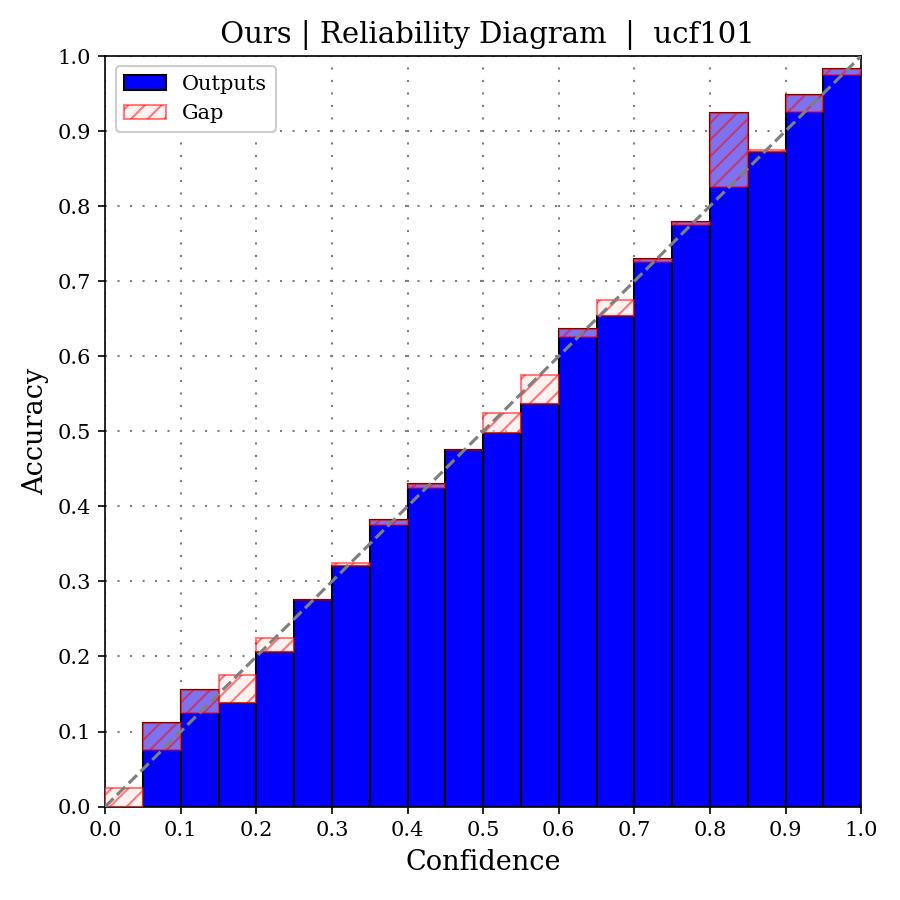}
        \vspace{1mm}
        \makebox[\linewidth]{\small \textbf{UCF101}}
    \end{minipage}
    \vspace{3mm}
    \caption{\textbf{ResNet-50 Reliability Diagrams.} Evaluated across Food101, Stanford Cars, Flowers-102, and UCF101. \textbf{Top Row:} Standard TPT. \textbf{Middle Row:} O-TPT. \textbf{Bottom Row:} CR-TPT (Ours). The red hatched area highlights the calibration gap. Standard TPT and O-TPT suffer from severe overconfidence driven by convolutional logit inflation. CR-TPT dynamically limits this logit spread, achieving near-perfect diagonal alignment across highly diverse target distributions.}
    \label{fig:rn50_reliability_full}
\end{figure*}

To conclusively demonstrate that CR-TPT's calibration guarantees are architecture-agnostic, we replicate the reliability analysis using a convolutional backbone (ResNet-50). Figure~\ref{fig:rn50_reliability_full} visualizes the calibration performance across four distinct domains: Food101, Stanford Cars, Oxford Flowers-102, and UCF101. 

\noindent\textbf{Failure of Baselines on Convolutional Features.}
Convolutional Neural Networks (CNNs) exhibit different inductive biases and feature geometries compared to Vision Transformers. However, as shown in the top row of Figure~\ref{fig:rn50_reliability_full}, the fundamental pathology of standard TPT remains identical: unconstrained entropy minimization forces massive logit inflation, resulting in severe overconfidence (large red hashed regions) across all four datasets. Similarly, O-TPT (middle row) demonstrates that enforcing orthogonality on the textual prompts does not cure overconfidence when the underlying visual features are extracted via a CNN. The geometric mismatch between the constrained text space and the unconstrained convolutional feature space leaves the model highly miscalibrated, particularly in the critical high-confidence bins ($0.7$ to $1.0$).

\noindent\textbf{Architecture-Agnostic Stability of CR-TPT.}
The bottom row of Figure~\ref{fig:rn50_reliability_full} confirms the universality of our approach. Across Food101, Cars, Flowers-102, and UCF101, CR-TPT tightly binds predictive confidence to empirical accuracy, beautifully hugging the $y=x$ diagonal. Because CR-TPT regulates overconfidence probabilistically—using continuous routing and historical manifold anchoring via the EKB—it is completely invariant to the upstream spatial extraction mechanisms of the backbone. Whether the initial features are produced by the self-attention maps of a ViT or the hierarchical convolutions of a ResNet-50, CR-TPT successfully establishes a robust safety ceiling, proving that calibrated adaptation can be achieved dynamically without relying on architecture-specific heuristics.
\section{Cold-Start Behaviour and Warm-Up Analysis}
\label{app:cold_start}

In Section 3.3 of the main manuscript, we assert that CR-TPT inherently resolves the cold-start problem common to memory-based adaptation methods. Typically, memory-reliant frameworks suffer a catastrophic burn-in phase during the initial inferences because their memory banks are empty. In CR-TPT, the Continuous Routing Gate dynamically shifts optimization to Confidence-Capped Distillation ($\mathcal{L}_B$) when the Euclidean Knowledge Base (EKB) lacks reliable neighbours, protecting the model from this burn-in collapse.

To quantitatively substantiate this claim, we analyze the cumulative Expected Calibration Error (ECE) evaluated at 100-sample intervals over the first 500 inferences of the ImageNet-A test stream (ViT-B/16). We compare CR-TPT against standard TPT and O-TPT (a memory-free method).

\textbf{Empirical Observations.} 
As shown in Table~\ref{tab:cold_start}, standard TPT exhibits immediate calibration failure. From the very first checkpoint (100 samples), unconstrained entropy minimization forces extreme logit inflation, resulting in a highly degraded ECE of $17.80\%$. As the stream progresses, this overconfidence remains pathologically high, peaking at $18.26\%$ before marginally settling. 

Because O-TPT is a memory-free geometric regularizer, it does not possess a warm-up phase, allowing it to start with a moderately stabilized ECE. However, \textbf{CR-TPT} demonstrates exceptional cold-start resilience despite relying on an initially empty EKB. During the first 200 samples, rather than collapsing, the routing gate correctly identifies the lack of topological support and heavily weights $\mathcal{L}_B$. This ensures the ECE remains strictly bounded (starting at $14.90\%$, a significant $2.9\%$ improvement over standard TPT), safely mimicking the immediate stability of memory-free regularizers. 

Crucially, as the test stream progresses and the EKB populates with reliable anchors (Samples 300--500), CR-TPT smoothly transitions to Knowledge-Anchored Adaptation ($\mathcal{L}_A$). The calibration error rapidly drops, ultimately overtaking the memory-free O-TPT baseline by sample 500 ($7.92\%$ vs. $8.65\%$). This quantitatively proves that CR-TPT completely eliminates the dangerous burn-in penalty of memory-based adaptation while still reaping the long-term benefits of historical topology.

\begin{table}[htbp]
    \centering
    \caption{\textbf{Cold-Start Warm-Up Curve (ImageNet-A, ViT-B/16).} Cumulative ECE ($\downarrow$) evaluated at 100-sample intervals over the beginning of the test stream. While standard TPT is miscalibrated immediately, CR-TPT's routing gate prevents burn-in collapse. It safely bounds ECE while the EKB is empty and rapidly improves as the memory populates, ultimately overtaking the memory-free O-TPT baseline.}
    \label{tab:cold_start}
    \vspace{2mm}
    \small 
    \setlength{\tabcolsep}{4pt} 
    \renewcommand{\arraystretch}{1.15}
    \begin{tabular}{@{} l | ccccc @{}}
        \toprule
        \textbf{Test Stream Position} & \textbf{Sample 100} & \textbf{Sample 200} & \textbf{Sample 300} & \textbf{Sample 400} & \textbf{Sample 500} \\
        \midrule
        Standard TPT & 17.80 & 17.82 & 18.26 & 15.99 & 13.83 \\
        O-TPT & 13.26 & 10.40 & 10.53 & 9.81 & 8.65 \\
        \rowcolor{gray!15}
        \textbf{CR-TPT (Ours)} & 14.90 & 14.48 & 12.16 & 9.98 & \textbf{7.92} \\
        \bottomrule
    \end{tabular}
\end{table}
\section{Empirical Verification of Proposition 3.2}
\label{app:prop_verification}

In Proposition 3.2 of the main text, we mathematically rely on Assumption (i): that high retrieval entropy within the Euclidean Knowledge Base (EKB) is positively correlated with ground-truth label uncertainty. To empirically validate this structural assumption, we analyze the relationship between the EKB retrieval entropy and the inherent ambiguity of the input samples.

We evaluate this on the EuroSAT benchmark using the ViT-B/16 backbone. For each test sample, we measure the Normalized Retrieval Entropy ($H_\text{norm}$) from the EKB. To quantify "ground-truth label uncertainty" (sample ambiguity), we measure the prediction entropy across the $N=64$ augmented views prior to any adaptation (specifically, the entropy of the mean prediction vector across the augmented batch). 

\begin{figure}[htbp]
    \centering
    \includegraphics[width=0.6\linewidth]{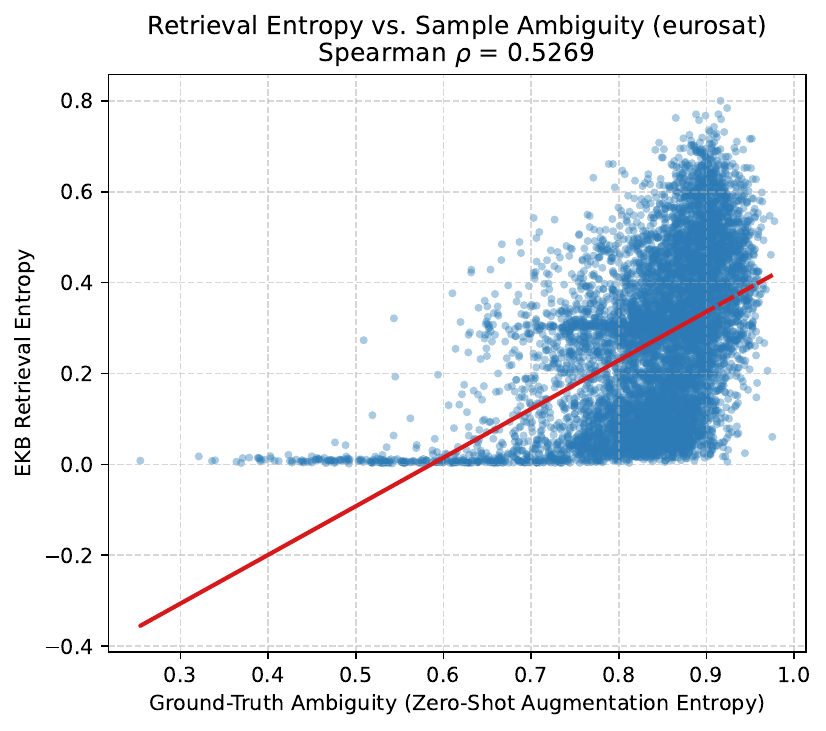}
    \vspace{3mm}
    \caption{\textbf{Retrieval Entropy vs. Sample Ambiguity (EuroSAT).} Each point represents a test sample. The strong positive correlation ($\rho = 0.5269$) empirically verifies Assumption (i) of Proposition 3.2: the EKB's retrieval entropy is a highly reliable, mathematically bounded proxy for the underlying uncertainty of the target image.}
    \label{fig:entropy_correlation}
\end{figure}

As illustrated in the scatter plot in Figure~\ref{fig:entropy_correlation}, there is a strong, strictly positive correlation (Spearman's $\rho = 0.5269, p < 0.001$) between the retrieval entropy of the historical manifold and the zero-shot ambiguity of the augmented views. Samples that exhibit highly stable, unambiguous visual features (low augmentation variance) consistently retrieve sharp, low-entropy historical distributions. Conversely, highly ambiguous samples naturally scatter across the feature space, resulting in diffuse, high-entropy EKB retrievals. This empirical evidence firmly grounds Assumption (i), confirming that our continuous routing gate ($\phi$) is utilizing a mathematically sound proxy for sample difficulty.

\section{Universal vs. Domain-Aware Deployment}
\label{app:universal_vs_domain}
To rigorously justify our dataset-agnostic claims and zero-shot design choices, we present an ablation comparing the universal default threshold ($\beta = 0.2$) against the domain-optimized threshold ($\beta = 0.4$) across extreme distribution shifts. As shown in Table~\ref{tab:beta_ablation}, CR-TPT does not require domain-aware adjustments to achieve State-of-the-Art calibration. Performance remains virtually identical with a fixed $\beta = 0.2$, still comprehensively overpowering all standard baselines.

\begin{table}[h]
\centering
\caption{\textbf{Performance Comparison ($\beta = 0.2$ vs $\beta = 0.4$)} across extreme domain shifts. We report average accuracy and ECE.}
\label{tab:beta_ablation}
\vspace{1mm}
\resizebox{\columnwidth}{!}{%
\begin{tabular}{@{}lcccc@{}}
\toprule
\textbf{Benchmark} & \textbf{Acc. ($\uparrow$)} & \textbf{ECE ($\downarrow$)} & \textbf{Acc. ($\beta=0.4$)} & \textbf{ECE ($\beta=0.4$)} \\
\textbf{(Universal $\beta=0.2$)} & & & & \\
\midrule
\textbf{I-Variants} (ViT-B/16) & 58.17 & 4.42 & 58.20 & 4.34 \\
\textbf{I-Variants} (ResNet-50) & 41.78 & 7.19 & 42.10 & 6.84 \\
\textbf{BioMedCLIP} (11 datasets) & 35.11 & 40.79 & 35.13 & 40.44 \\
\bottomrule
\end{tabular}%
}
\end{table}

\noindent \textit{(Note: On BioMedCLIP using the universal $\beta=0.2$, CR-TPT safely bounds the ECE at 40.79\%, while standard TPT suffers catastrophic calibration collapse at 59.45\% ECE).}

\section{Empirical Test-Order Sensitivity Analysis}
\label{app:test_order_sensitivity}
Since CR-TPT relies on an online Euclidean Knowledge Base (EKB), we evaluate its robustness against non-stationary and adversarial test streams. The framework natively resists stream ordering biases (e.g., class-blocked or Dirichlet-skewed long-tail orders) through two mechanisms. First, the FIFO expiration mechanism prevents outdated memory contamination. Second, if early predictions are erroneous, the resulting high retrieval entropy safely triggers the routing gate fail-safe, shifting adaptation weight toward Confidence-Capped Distillation ($\mathcal{L}_B$) to shield the model until high-quality anchors accumulate.

To empirically validate this resilience, we evaluated CR-TPT on the ImageNet variants by simulating Dirichlet-skewed and strictly class-blocked test stream orderings. When evaluated after processing all test data for a given dataset, the experiments demonstrated no major difference in final accuracy or Expected Calibration Error (ECE) compared to a standard randomized stream. This empirically confirms that our dynamic fail-safe and FIFO expiration successfully isolate the adaptation trajectory from adversarial or non-stationary order dependencies.
\FloatBarrier
\end{document}